# Training Thermodynamic Language Models for Code by Semantic Mutational Learning

**Sai T. Reddy[1,2*], Evangelos Stamkopoulos[1], Théo Schifferli[2], Thomas Bikias[2]**

[1]Department of Biosystems Science and Engineering, ETH Zurich, Basel, Switzerland
[2]Botnar Institute of Immune Engineering (BIIE), Basel, Switzerland
[*]Correspondence: sai.reddy@ethz.ch

## Abstract

Code large language models (LLMs) learn single-sequence (one-body) distributions of syntactic plausibility, yet token likelihood cannot separate specification-satisfying programs from fluent hallucinations, just as protein language models score immunoglobulin foldability without predicting whether an antibody clone binds a target antigen. Transformer softmax attention is isomorphic to the Boltzmann distribution at thermal equilibrium, while sequence negative log-probability has the form of a free energy: a convergence defining computational thermodynamics[1,2], prescribing Specificity Foundation Models (SFMs) for molecular recognition[3,4] and Thermodynamic Language Models (TLMs) for pairwise (two-body) semantic specificity[2]. Rather than replacing LLMs, this hybrid toolbox couples a frozen one-body LLM (germline syntax and candidate proposals) with a lightweight verifier-trained two-body TLM for selection, mutational screening, and synthesis. Because executable test suites define a deterministic, stationary ground-truth landscape, here we report codeTLM, trained by semantic mutational learning: mapping program-problem passing-to-failing to antibody-antigen binding-to-non-binding, negative selection to same-problem failing programs, and deep mutational scanning (DMS) to token-level code edits. Training data consisted of 11,065 Python problems (verifier false-pass error <1% on strengthened suites), 1.24M LLM-sampled candidate (repertoire) programs, 78.2M single-token DMS variants, and 12.9M combinatorial variants under cluster-disjoint splits. Using a frozen LLM (Qwen2.5-Coder-7B) as the one-body energy-landscape generator, codeTLM trains 40.2M parameters in 99.8 GPU-hours: a 6.3M Global Pair Head (symmetric InfoNCE), a 6.3M Per-Test Head, and a randomly initialized 27.6M Cross-Attention Decoder. On held-out problems, codeTLM lifts same-generator (lineage-matched) pass-versus-fail accuracy from 56.8% (untrained frozen-LLM cosine) and 50.3% (LLM 1-body log-likelihood ratio; 61.7% target-blind conditional likelihood) to 65.2%, outperforming CLIP-like (55.0%), CLM-like (54.2%), JEPA-like (53.1%), and EBT-like (51.4%) objectives while scaling with distinct problems across epochs and saturating beyond ~4 passing programs (binders) per problem or 7B encoder size (1.5B to 32B). Without execution (0.019 GPU-s/program), codeTLM lifts first-call solving from 20.0% to 56.2% (15.5 to 4.8 test runs), compounds top-5% enrichment 24.0-fold with two sample tests, and prunes 43% of frontier LLM-judge calls without accuracy loss (71% within ~2 points). Without task-specific retraining, the pair head predicts held-out single-token (AUROC 0.896) and multi-token (0.806) edit survival (LLM 1-body log-likelihood ratio 0.508, 0.498), while the Per-Test Head localizes broken tests (0.773). Trained on 6,222 problems, the decoder synthesizes 95.1% non-copied solutions (0/100,000 unrelated-problem control hits) at 8.9-fold higher verified hits/GPU-s than Qwen-7B (1.23 vs. 0.139) and scales without saturation (0.13% to 8.43% pass@100), yet at current scale solves unseen easy (17.6% pass@16) and medium (1.2%) problems while failing on hard and unsolved strata (0.0%, vs. 7.0% and 0.4% for Qwen-7B and 87.5% to 89.2% and 55.0% to 59.2% for Claude Sonnet 5.5 and Opus 5.5). Pretraining large open-source LLMs requires ~$3 \times 10^6$ to $30 \times 10^6$ GPU-hours (DeepSeek-V3 and Llama 3.1 405B)[5,6], while the most recent frontier LLMs require an estimated $1 \times 10^8$ GPU-hours (GPT-6)[7,8]. Although preliminary, the current TLM scaling trajectory suggests that coupling an existing frozen LLM with TLM training and verification across ~100,000 diverse problems-programs (1M to 3M verified pairs) could approach frontier-level coding performance within a budget of $5 \times 10^4$ GPU-hours.

### Data and code availability

All problem records were curated from permissively licensed public benchmarks (CodeContests, TACO, and APPS). codeTLM comprises 40.2 million trainable parameters across its Global Pair Head, Per-Test Head, and Cross-Attention Decoder above frozen Qwen2.5-Coder-7B, with all training, ablation, screening, and decoder-scaling workflows completing in 99.8 billed GPU-hours (and binding- and mutagenesis-table construction in 1,954.8 GPU-hours). Trained Safetensors checkpoints across all random seeds are publicly hosted under the MIT license on the Hugging Face Hub at https://huggingface.co/SFM-BIIE-ETHZ/codeTLM-v1, and the complete generated binding and mutagenesis tables in Apache Parquet format (11,065 strengthened problems, 1.24M repertoire programs, 78.2M single-token DMS variants, 12.9M combinatorial variants, held-out evaluation slices, locked split v2, split v3, and evaluation set E manifests, and all 40 figure source-data CSV files; including 91.1M newly executed minimal-pair mutational variants absent from prior web pretraining corpora as a reusable community benchmark) are hosted at https://huggingface.co/datasets/SFM-BIIE-ETHZ/codeTLM-binding-table-v1. Source code, training and evaluation pipelines, figure scripts, public-release verification scripts, orthogonal AI audit records, and the customizable 'Build Your Own TLM' specification (Supplementary File S2) are available under the MIT license on GitHub at https://github.com/Reddy-BIIE-

ETHZ/codeTLM (release v1.0.0). Supplementary File S1 (Supplementary Figures S1 to S8 and Supplementary Tables S1 to S7) and Supplementary File S2 (the 'Build Your Own TLM' specification, scaling playbook, and starter prompt) are included in the Supplementary Information of this preprint, and Supplementary File S3 (the complete 1-to-1 bilingual code-and-molecular recognition manuscript) is hosted on GitHub at https://github.com/Reddy-BIIE-ETHZ/codeTLM.

# 1 Introduction

Large language models (LLMs) pretrained on trillions of tokens of source code generate syntactically fluent programs across programming tasks, yet on multi-constraint algorithmic problems frequently produce plausible implementations (single-sequence hallucinations) that misread constraints, fail boundary cases, or crash at runtime[9–12]. Scaling autoregressive pretraining sharpens surface fluency and expands algorithmic recall, but leaves a fundamental selection bottleneck unresolved: token likelihood under a pretrained LLM does not reliably separate programs that satisfy an explicit specification from fluent wrong-answer candidates generated for the very same problem, forcing synthesis pipelines to rely on test-suite execution, consensus heuristics, or multi-thousand-token reasoning judges. Prior code-generation studies have mitigated parts of this selection gap through fine-tuned solution verifiers[13], execution-free fault-aware neural rerankers (CodeRanker)[14], dual execution-agreement test generation (CodeT)[15], execution-trace verifiers (LEVER)[16], and bidirectional prompt-program likelihood reranking (Coder-Reviewer)[17], yet each treats candidate ranking, test execution, or generation as separate heuristics rather than through a unified framework connecting frozen LLM representations, mutational supervision, per-test fault localization, and target-conditioned synthesis. An identical selection bottleneck governs biomolecular engineering, where protein language models (PLMs) pretrained on natural sequences generate well-folded, germline-plausible proteins, such as antibodies, yet single-sequence likelihood cannot separate antibodies that are antigen binders from closely related non-binding clones in the same repertoire without physical library screening[18,19].

In a companion theoretical study (Reddy, *Boltzmann Is All You Need*, arXiv, 2026)[2], we formalize this gap through computational thermodynamics, in which thermodynamics and statistical mechanics provide the mathematical framework and neural networks estimate its parameters. Deep learning implements the mathematical convergence of statistical physics and information theory: transformer softmax attention is the Boltzmann distribution, and the negative log-probability of a sequence minimized during training has the form of a free energy[1,2]. Models trained to predict tokens, including PLMs and LLMs (both masked and autoregressive), learn single-sequence (one-body) energy landscapes from sequence frequencies and act as proposal generators of plausible candidates, yet evaluate each sequence in isolation without a partner[2]. Determining whether two entities belong together requires pairwise (two-body) interaction free energy and competition. When two molecules bind, the pair moves to lower free energy, and equilibrium selection under competition and thermal fluctuations follows the Boltzmann distribution over binding free energies, defining molecular specificity; applying computational thermodynamics to adaptive immunity and biomolecular recognition previously yielded the Specificity Foundation Model (SFM), a sequence-native architecture that predicts and designs binding specificity across antibody-antigen, small-molecule drug-target, and other molecular interactions[1,3,4,20]. Because lower free energy corresponds to higher probability, the same principle governs meaning without requiring physical properties of molecules: a matching problem and candidate solution move to higher probability and lower semantic free energy, and selection under competition and uncertainty follows the Boltzmann distribution across competing candidates, defining semantic specificity[2].

Applying thermodynamic selection to semantic specificity prescribes the Thermodynamic Language Model (TLM) for domains where an external verifier determines ground-truth correctness[2]. Pretrained LLMs remain frozen to supply single-sequence energy landscapes; a trainable contrastive encoder computes pairwise interaction energies by scaled dot-product attention under symmetric contrastive learning (InfoNCE) with a learned temperature, aggregating equivalent verified solutions into a semantic macrostate (equivalence basin) while screening proposals with an external verifier to convert fluent same-problem LLM hallucinations into informative hard negatives; and a cross-attentive generative decoder synthesizes novel candidates conditioned on the target representation[2]. Together with a proposal generator and an external verifier, thermodynamic selection requires uniting all of these components in one system, whereas existing contrastive encoders (CLIP[21] and CLM[22]), joint-embedding predictors (JEPA)[23], energy-based models and transformers (EBT)[24,25], and cross-chain protein models trained without non-cognate InfoNCE competition or verified non-binders (MINT)[26] each implement only subsets.

Program code synthesis offers a uniquely rigorous, noise-controlled proving ground to test computational thermodynamics end to end. Sandboxed execution of a problem's test suite provides a fast, deterministic external verifier that evaluates every input-output test case individually, resolving candidates into binders (passing every test), partial binders (passing a subset of tests), and non-binders (failing every test), while input perturbation allows the verifier's own false-pass error ceiling to be directly measured and reduced. Equally important, discrete token edits allow us to translate the experimental workflow of protein and antibody engineering directly into source code at scales rarely attainable in wet-lab biology, an approach we term semantic mutational learning. Specifically, we adapt three experimental strategies: (i) high-throughput repertoire screening across diverse candidate libraries[27,28]; (ii) single-site deep mutational scanning (DMS)[29–31], mutating every token of verified passing programs one position at a time to distinguish essential positions, mutable specification-interface positions, and neutral positions (analogous to conserved variable-domain residues, antigen-contacting complementarity-determining region (CDR) paratope residues, and neutral framework positions in antibodies); and (iii) DMS-guided combinatorial mutagenesis analogous to our previous work on deep mutational learning (DML) of antibodies and antigens, combining tolerated single-token edits to sustain high pass rates across large edit distances under homology-cluster split hygiene[32–34].

Here we introduce codeTLM, a two-body Thermodynamic Language Model (TLM) for Python program synthesis and verification built above a completely frozen LLM encoder (Qwen2.5-Coder-7B; **Figures 1 and 2** and **Tables 1 and 2**), instantiating in source code the exact modular architecture of molecular SFMs, including the scaled-up small-molecule drug-target Specificity Foundation Model (dtSFM[3,4]; full 1-to-1 molecular correspondence in **Table 1** and **Supplementary File S3**). To ground training and evaluation on audited ground truth, we curated 11,065 deduplicated competitive-programming challenge problems from public benchmark databases (APPS[35], CodeContests[11], and TACO[36]), strengthened their test suites to bound false-pass error below 1%, generated and verified a polyclonal repertoire of 1.24 million candidate programs across seven open-weight LLM lineages, and executed 78.2 million single-token DMS variants and 12.9 million combinatorial multi-token variants across 30,294 reference binders under cluster-disjoint, cross-binding-audited splits (**Table 3**). Reading fixed layer-18 representations from frozen Qwen2.5-Coder-7B, codeTLM trains three lightweight two-body modules in 99.8 GPU-hours across all workflows: a 6.3M-parameter Global Pair Head for partner ranking, virtual screening, and mutational tolerance; a 6.3M-parameter Per-Test Head for localizing which individual test case an edit breaks; and a 27.6M-parameter Cross-Attention Decoder trained from random decoder initialization exclusively on verified passing programs.

Across nine experimental benchmarks (**Figures 2 to 9**), we show that verified labels and same-problem failing negatives drive local within-problem specificity where frozen encoders and unverified objectives (CLIP, CLM, JEPA, EBT) fail, while positive equivalence basins, softmax competition, and bidirectional normalization sharpen global target deconvolution and mutational calibration; that generalization scales with distinct verified problems across epochs rather than redundant binders per problem or raw one-body LLM encoder size; that millisecond codeTLM virtual screening compounds enrichment 24-fold with visible examples and cuts frontier LLM-judge API calls by 43% without accuracy loss (and 71% within ~2 percentage points); and that the pair and per-test heads predict single-token survival (AUROC 0.896), multi-token survival (0.806), and per-test failure (0.773) without task-specific retraining where the Qwen-7B LLM 1-body log-likelihood ratio sits at 0.50 chance, mirroring the empirical behavior of dtSFM across molecular screening and design[4]. Designed as an empirical proof of concept for computational thermodynamics and TLMs, our generative experiments also motivate a concrete scaling hypothesis (**Figure 9b-d**). Trained on only 6,222 problems (153,551 passing pairs; $3.6 \times 10^{16}$ FLOPs), the 27.6M codeTLM decoder synthesizes 95.1% non-copied solutions at 8.9-fold higher verified solutions per GPU-second than matched Qwen-7B and scales steeply without saturation across verified problems. Although five rungs are too preliminary for assertive extrapolation, continuing the observed scaling trajectory suggests that coupling a frozen LLM with ~$5 \times 10^4$ to $1.2 \times 10^5$ diverse training problems (1M to 3M verified problem-program pairs) could approach frontier solve rates within an incremental budget of ~$5 \times 10^4$ end-to-end GPU-hours, orders of magnitude below foundation LLM pretraining.

# 2 Results

## 2.1 Architecture of a two-body thermodynamic language model for code

In computational thermodynamics[2], a sequence language model (LLM) trained to predict tokens learns a single-sequence (one-body) energy landscape of surface plausibility, whereas selecting a candidate that satisfies an explicit specification requires evaluating pairwise (two-body) interaction free energy across competing candidates (**Figure 1a, b** and **Table 1**). In program code synthesis, a target problem consists of a natural-language specification paired with an executable test suite, and each candidate Python program is a discrete sequence microstate. A pretrained code LLM used as a one-body scorer, here frozen Qwen2.5-Coder-7B (7.6B parameters, hidden dimension $d = 3{,}584$; denoted Qwen-7B (1-body)), evaluates a candidate program by its LLM 1-body log-likelihood ratio, subtracting unconditional program log-probability from conditional log-probability when the problem text is prepended as a prompt (**Figure 1a**). Just as a single-chain PLM scores whether an antibody resembles expressible germline sequences without predicting antigen binding[1,3], the problem enters Qwen-7B (1-body) only as an uncalibrated prefix: no parameters are trained to separate passing programs from fluent hallucinations proposed for the same problem, and probabilities are normalized token by token over the vocabulary rather than across competing complete programs.

To model two-body semantic specificity without relearning code syntax, codeTLM keeps Qwen2.5-Coder-7B completely frozen as a shared sequence backbone and extracts intermediate representations from layer 18 (of 28 transformer blocks; $d = 3{,}584$, truncated at 1,024 tokens) to drive three lightweight trainable modules mirroring the contrastive pair encoder, epitope-level head, and cross-attentive decoder of molecular SFMs and dtSFM[3,4,20] (**Figure 1b** and **Table 2**). First, the **Global Pair Head** (6.3M parameters across two projection towers, 3,584 to 768 to 512 with GELU, dropout 0.1, and L2 normalization, plus a learned log-temperature $\tau$) encodes the problem text and each candidate program independently from standardized mean-pooled layer-18 token states (excluding the first token). Scoring pairs by cosine similarity in 0.019 GPU-s per program, it is trained with symmetric macrostate InfoNCE over verified passing programs and surviving mutational variants against same-problem failing candidates and in-batch negatives, and is reused zero-shot to score mutational tolerance on edited programs. Second, the **Per-Test Head** (6.3M parameters across two separate towers plus temperature scale and bias) pairs mean-pooled layer-18 features of an edited program and a single test case, trained by binary cross-entropy to predict which individual test case an edit breaks. Third, the **Cross-Attention Decoder** (27.6M parameters: 4 layers, 8 heads, $d = 512$, feed-forward width 2,048, tied 16,000-token byte-level BPE embeddings) trains from random initialization exclusively on verified passing programs while cross-attending at every layer to unpooled layer-18 problem token states (0.0044 GPU-s per generated sample).

Training and auditing these two-body modules requires curated libraries that probe both global diversity across distinct algorithmic solutions and local mutational neighborhoods around verified binders (passing programs; **Figure 1c** and **Table 1**). Distinct programs that pass every test of a problem occupy a shared verified binding macrostate (equivalence basin), whereas individual passing programs are microstates within that basin. Adapting the three-tier library hierarchy of experimental antibody engineering and DML[31–33] (**Figure 1c**), we construct candidate libraries at three scales: (i) a global repertoire sampling 112 candidate programs per problem across seven code LLM lineages and two temperatures to capture diverse algorithmic clonotypes alongside same-problem failing negatives; (ii) single-site DMS substituting every non-whitespace token of verified reference binders with its 20 most probable compilable alternatives to partition tokens into essential, mutable interface, and neutral sites; and (iii) combinatorial libraries combining tolerated interface substitutions across large edit distances alongside lethal-spiked and random-position controls.

Every candidate across all three library scales is evaluated by an orthogonal external verifier, a sandboxed Python execution harness running the problem's test suite without short-circuiting (**Figure 1d**). Because a test suite evaluates each input-output test case individually, verification resolves three outcome classes rather than a single binary threshold: a **binder** passes every test of the suite, a **partial binder** passes at least one test while failing at least one edge or boundary case, and a **non-binder** fails every test. Recording full test-suite verdicts across problems and candidate programs populates an audited problem-by-program binding table (**Figure 1d**) that anchors positive basins, certified failing competitors, per-test failure labels, and cross-problem specificity controls throughout the remainder of this work.

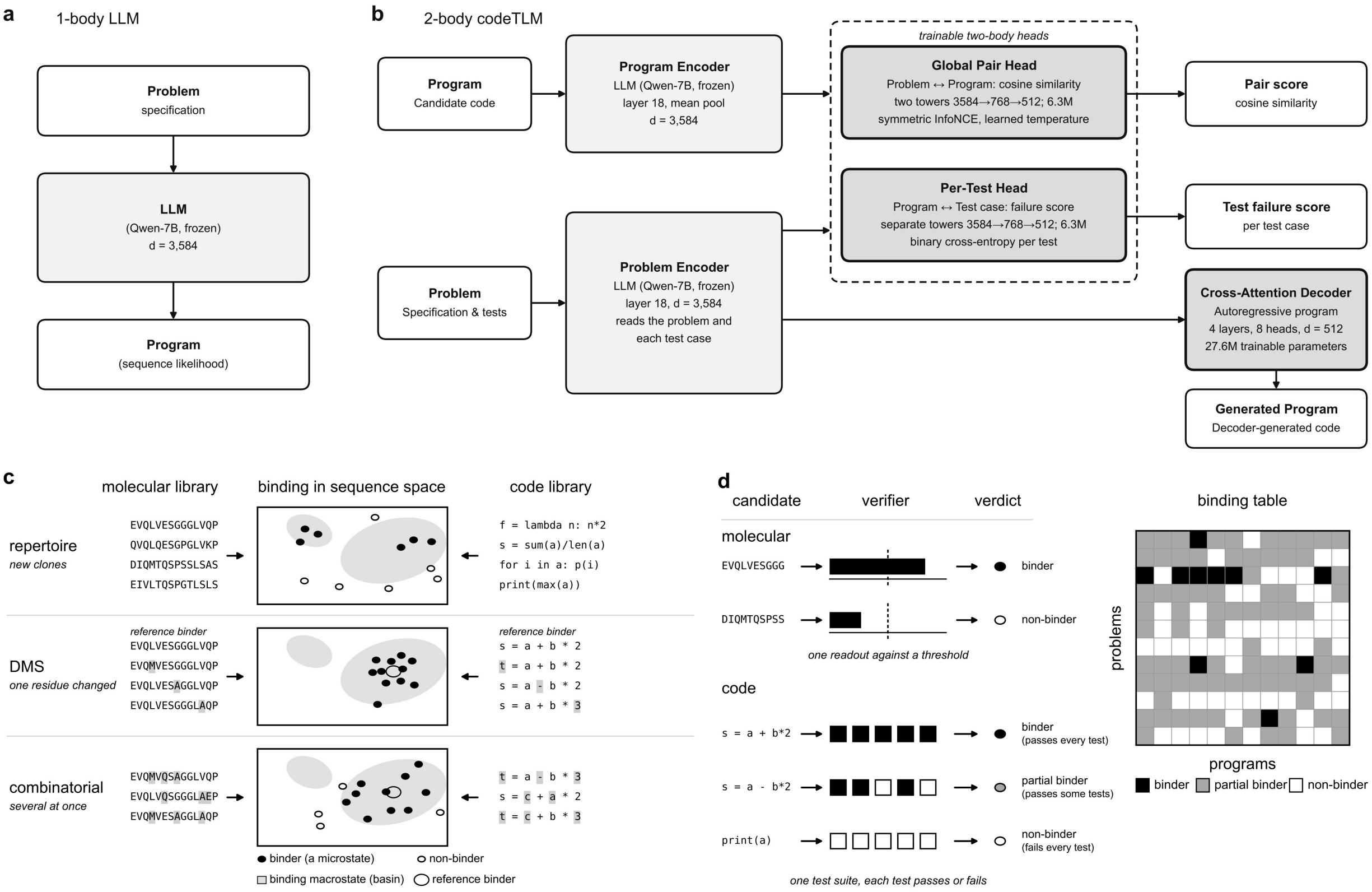

**Figure 1 | One-body LLM scoring versus two-body codeTLM architecture, mutational libraries, and multi-test binding tables.** (**a**) One-body LLM scoring: frozen Qwen2.5-Coder-7B ($d = 3{,}584$) scores a candidate program by sequence log-likelihood with the problem text as a prompt prefix, without a learned pairwise interaction. (**b**) Two-body codeTLM architecture: frozen Qwen2.5-Coder-7B layer-18 representations feed three lightweight trainable modules (**Table 2**): a Global Pair Head (two projection towers 3,584 to 768 to 512; 6.3M parameters plus learned temperature, symmetric InfoNCE) outputting problem-program cosine similarity; a Per-Test Head (separate 6.3M towers, binary cross-entropy) predicting per-test failure on edited programs; and a Cross-Attention Decoder (4 layers, 8 heads, $d = 512$; 27.6M parameters) generating candidate programs conditioned on unpooled layer-18 problem representations. (**c**) Correspondence between molecular and code libraries in sequence space (**Table 1**): polyclonal repertoire sampling of new clones, single-site deep mutational scanning (DMS) around a reference binder, and DMS-guided combinatorial multi-site libraries mapping binding macrostate basins. (**d**) External verification and the binding table: whereas a single-readout molecular assay separates binders from non-binders at a threshold, a multi-test code suite evaluates every test case to resolve binders (pass every test), partial binders (pass some tests), and non-binders (fail every test) across problems and programs.

**Table 1 | Correspondence between molecular recognition and program synthesis.** Terms match **Figures 1 and 2**; full 1-to-1 bilingual text is provided in **Supplementary File S3**. Binder, partial binder, and non-binder are defined by full test-suite verdicts; partial binders arise specifically from multi-test suites.

| Molecular recognition (antibody-antigen / SFM) | Program synthesis and verification (codeTLM) |
| --- | --- |
| Antigen | Problem: the specification, with its test cases |
| Epitope | One test case of the problem |
| Antibody clone (a candidate binder) | Program: a candidate answer |
| Repertoire: clones from an immunized repertoire or display library | Candidate programs: samples from code LLMs at stated temperatures (1.24 million programs, 112 per problem) |
| Pretrained 1-body sequence encoder (PLM trained on natural repertoires; germline prior) | Frozen LLM encoder (Qwen2.5-Coder-7B) |
| Binding assay: one readout against a threshold | Test suite: each test case passes or fails |
| Binder and non-binder | Binder: passes every test. Partial binder: passes some tests. Non-binder: fails every test |

| Molecular recognition (antibody-antigen / SFM) | Program synthesis and verification (codeTLM) |
| --- | --- |
| Binding macrostate (basin) and microstate | Set of passing programs of a problem (basin); one passing program (binder, a microstate) |
| Binding table: antigens by clones, with a verdict for each pair | Binding table: problems by programs, with a verdict for each pair (11,065 problems by 112 programs) |
| Counter-selection: negative panning | Failing programs of the same problem as negatives |
| Decoys: binders of an unrelated antigen; scrambled sequences | Unrelated problem: program written for another problem; shuffled program: program tokens in random order |
| Deep mutational scanning (DMS): one residue changed at every position | DMS: one token changed at every position (20 most likely compilable alternatives each), every variant run through the suite |
| Essential core, neutral framework, and mutable paratope positions | Essential positions (no alternative passes every test), neutral positions (all pass), mutable interface positions (some pass) |
| DMS-guided combinatorial library (DML): several interface residues changed at once | Combinatorial library: several mutable interface positions edited at once with individually tolerated alternatives across edit distances, plus control arms |
| Mutational robustness (proxy for binding affinity) | Share of edits that still pass every test |
| Clonotype (e.g., CDR3 similarity of antibodies) | Program cluster at a locked token-Jaccard threshold |
| Verifier: yeast/phage display, ELISA, SPR, or AlphaFold 3, each with an error rate | Verifier: test suite, execution agreement, formal checker, LLM judge, or hidden tests, each with an error rate and cost |
| Orthogonal confirmatory assay (higher-stringency screen) | Strengthened test suite: extra tests from perturbed inputs with reference-program expected outputs that reject false-pass programs (Figure 2a) |
| Off-target effects: cross-reactivity with related antigens and disruption of an epitope by mutation | Cross-binding: a program passing a neighbor problem's tests (Figure 8d); regression: a test case broken by an edit (Figure 8c) |
| 1-body PLM (sequence plausibility) versus 2-body SFM (e.g., dtSFM) | 1-body LLM (Qwen-7B (1-body), sequence likelihood) versus 2-body codeTLM (scores a program together with its problem) |

**Table 2 |** Modules of the two-body codeTLM and the one-body Qwen-7B reference. Every row uses frozen Qwen2.5-Coder-7B (7.62B parameters; $d = 3{,}584$). The Global Pair Head and Per-Test Head use separate weights; random initialization in the Cross-Attention Decoder refers strictly to the 27.6M decoder weights conditioned on frozen Qwen-7B problem features. Intervals are 95% bootstrap intervals over held-out problems.

| Module | Thermodynamic / screening role | Inputs from frozen Qwen-7B | Trainable parameters | Training objective | Inference cost | Headline audited task |
| --- | --- | --- | --- | --- | --- | --- |
| Qwen-7B (1-body) reference | Landscape model: single-sequence plausibility via $\log P(\text{program} \mid \text{problem}) - \log P(\text{program} \mid \text{EOT})$; problem enters only as a prompt prefix | Program tokens with problem as prompt (token log-probabilities, no pooling) | Frozen only (0 trainable) | None (pretrained) | One 7B forward pass per program (twice for ratio) | Single-token edit survival AUC 0.508 (0.503 to 0.513); multi-token edits 0.498 (Figure 8a, b) |
| Global Pair Head (codeTLM ranker) | Pair model: ranks candidate programs for a problem (virtual screen) and retrieves partners; learned temperature $\tau$ acts as kBT | Problem and program: layer-18 mean-pooled features (≤1,024 tokens each) | 6,294,016 (two towers 3,584→768→512, GELU, dropout 0.1) + 1 temperature | Symmetric InfoNCE, cosine score | 0.0186 GPU-s per program | Held-out R@1 (512 problems): 0.730 (problem→program) and 0.854 (program→problem), chance 0.002 (Figure 3a); lineage-matched pass-vs-fail 0.652 (Figure 3d); first binder in 4.8 vs. 15.5 calls, first-call hit 0.562 vs. 0.200 (Figure 6a, b) |

| Module | Thermodynamic / screening role | Inputs from frozen Qwen-7B | Trainable parameters | Training objective | Inference cost | Headline audited task |
|---|---|---|---|---|---|---|
| Global Pair Head (tolerance readout) | Mutational robustness: predicts whether an edited program still passes every test using the Global Pair Head weights | Edited program and its problem: layer-18 mean-pooled features | None (reuses Global Pair Head towers) | None | 0.0186 GPU-s per program | Single-token edit survival AUC 0.896 (0.892 to 0.900), 0.879 on unrelated problem; multi-token edits 0.806 (Figure 8a, b) |
| Per-Test Head (codeTLM per-test head) | Epitope-level pair model: predicts which individual test case of the suite an edit breaks | Edited program and single test case (input/output text): layer-18 mean-pooled features | 6,294,018 (two separate towers 3,584→768→512 + temperature scale + bias) | Binary cross-entropy per (variant, test) pair | 0.83 GPU-h total (data, training, scoring) | Per-test failure AUC 0.773 (0.758 to 0.787), 0.797 with history and structure baselines, 0.499 on unrelated tests (Figure 8c) |
| Cross-Attention Decoder (codeTLM decoder) | Target-conditioned generator: synthesizes candidate programs for a problem prior to verifier screening | Problem: unpooled per-token layer-18 features projected 3,584→512 as cross-attention memory | 27,631,104 (4 layers, 8 heads, d = 512, FFN 2,048; random initialization) | Autoregressive token cross-entropy on verified passing programs | 0.00437 GPU-s per sample | 108 of 1,861 unseen problems solved at 1,000 samples (5.8%); 355 target hits vs. 0 unrelated-problem hits; 1.23 verified solutions per GPU-s (Figure 9a, d) |

## 2.2 Building an audited binding and semantic mutagenesis table

To ground training and evaluation on stationary, executable ground truth, we curated a deduplicated benchmark corpus and measured the false-pass ceiling of its test suites before training any model (**Figure 2a**; **Figure S1** and **Table S1** in **Supplementary File S1**). Filtering 50,053 raw records from APPS[35], CodeContests[11], and TACO[36] for deterministic standard input-output execution and ≥3 tests retained 25,130 problems; word 5-gram Jaccard ≥0.80 deduplication left 12,208 problems; and reference determinism controls plus multi-reference recovery yielded 11,065 problems for repertoire generation (7,510 pre-certified by reference programs and 1,351 subsequently certified by generated binders; **Figure S1a**). Across pre-certification controls, positive reference solutions passed every test at 79.5% (with the remaining 20.5% failing primarily due to legacy Python 2 syntax, non-unique valid outputs, or clamped 1 to 4 s time limits, all excluded prior to certifying the 7,510 reference-verified problems so uncertified reference artifacts could not enter negative training pools), whereas token-shuffled references passed at 0.00% (0 of 8,635; **Figure 2a**). Adapting classical software mutation testing[37,38] and input-perturbation benchmark strengthening (EvalPlus)[39], adjudicating suite-passing declared-break operator mutants against up to 20 fresh perturbed inputs revealed substantial false-pass rates in published suites (30.5% on public-only, 28.0% on unlabelled, 15.0% on public+private, and 11.6% on generated suites; **Figure 2a**). Appending 122,148 consensus-verified perturbed-input tests (bringing the corpus mean to 46.3 tests per problem) lowered adjudicated survivor false-pass rates to 7.9% to 10.0% and bounded overall estimated suite error at 0.70% to 0.93% across strengthened strata (**Table S1**). Sampling seven open-weight code LLMs (1.5B to 32B parameters; temperatures 0.6 and 1.0, 16 draws per model) across all 11,065 problems produced 1.24 million candidate programs containing 172,619 verified binders (13.9%; mean 13.2 passing token clonotypes per problem at Jaccard 0.80) and 1.07 million failing programs (68.5% wrong output, 26.9% runtime/syntax error, 4.6% timeout, of which 49.7% were partial binders; **Figure S1b-d**).

To map local mutational tolerance at single-token resolution, we selected up to five passing clonotype leaders per problem (30,294 reference binders across 7,028 problems) and performed exhaustive single-token DMS across all 4.97 million non-whitespace token positions (mean 164.0 sites per program; **Figure 2b** and **Figure S2a-c**). Substituting up to 20 highest-logit compilable token alternatives from frozen Qwen2.5-Coder-7B at each site generated 78.2 million single-token variants, each executed across its full strengthened test suite: 24.9% remained binders passing every test, 21.7% became partial binders, and 53.4% collapsed into non-binders (**Figure 2b**, left; **Figure S2a**). Across the 4.17 million positions with at least five compilable alternatives (83.9% of sites; **Figure 2b**, right, and **Figure S2b**), 59.1% were essential positions where no substitution among the top-20 high-likelihood compilable LLM proposals passed every test (analogous to PLM-guided rather than exhaustive 19-amino-acid saturation mutagenesis libraries), 21.2% were mutable interface positions where a subset preserved full test passage (median 23 sites per binder; **Figure S2c**), and 19.7% were neutral positions where all tested substitutions passed.

Because multi-site epistasis and exponential sequence space prevent random mutagenesis from sampling distant valid programs, we used these single-token DMS maps to design a combinatorial library of 12.9 million multi-token variants across 30,248 reference binders spanning 2 to 24 simultaneous token edits up to the full mutable interface (**Figure 2c** and **Figure S2d**). Combining substitutions drawn exclusively from DMS-verified tolerated alternatives at mutable interface positions (DMS-guided combinatorial; 9.91 million variants) sustained high binder fractions deep into sequence space: 99.2% at 2 edits, 95.8% at 4, 84.5% at 8, 71.0% at 12, 57.8% at 16, 36.6% at 24, and 35.5% across the full mutable interface (per-edit survival declining gradually from 0.996 to 0.959; **Figure 2c**), with 3.94 million verified binders diverging below 0.80 token 3-gram Jaccard similarity from their parent (97.3% divergence at 24 edits; **Figure S2d**). By contrast, all three control arms collapsed rapidly (**Figure 2c**): random compilable substitutions at the same interface sites fell to 7.6% binders at 2 edits and 0.012% at 8 edits; random program positions fell to 7.2% at 2 edits and 0.00% at 24 edits; and spiking a DMS-guided combination with one lethal essential edit yielded ≤0.88% binders across all distances. Balancing positive and negative arms ensured at least a 29.9% minority-class share at every edit distance.

Finally, to prevent functional target leakage between splits, a critical safeguard highlighted by independent audits of multi-domain SFMs[4,34], we cross-tested all 30,294 reference binders against the test suites of their 20 nearest neighbor problems (by frozen Qwen-7B layer-14 problem cosine) and 20 random unrelated problems (**Figure 2d** and **Figure S3**). Programs frequently cross-passed near-duplicate suites (92.2% at cosine ≥0.90 and 59.1% at 0.80 to 0.90; 27.7% on the closest neighbor overall vs. 0.0033% on random problems), dropping sharply to 3.7% at cosine 0.70 to 0.80 and 0.49% at 0.60 to 0.70 (**Figure 2d** and **Figure S3c**). Clustering problems linked at cosine ≥0.70 or word 3-gram Jaccard ≥0.30 and transferring all 21 clusters (352 problems) involved in any cross-split passing pair into training defined split v2: 1,861 held-out problems (zero training neighbors at cosine ≥0.70, verified with an alternate encoder BAAI/bge-base-en-v1.5 in **Figure S3a, b**; 1,150 with ≥1 verified binder) and 9,204 training problems (5,808 trainable outside a 10% withheld program set). Constructing and verifying the binding and mutagenesis table required 1,954.8 billed GPU-hours, whereas all codeTLM training, ablation, screening, mutational, and decoder-scaling workflows required 99.8 GPU-hours, or 4.9% of total compute (**Figure 2e** and **Table 3**).

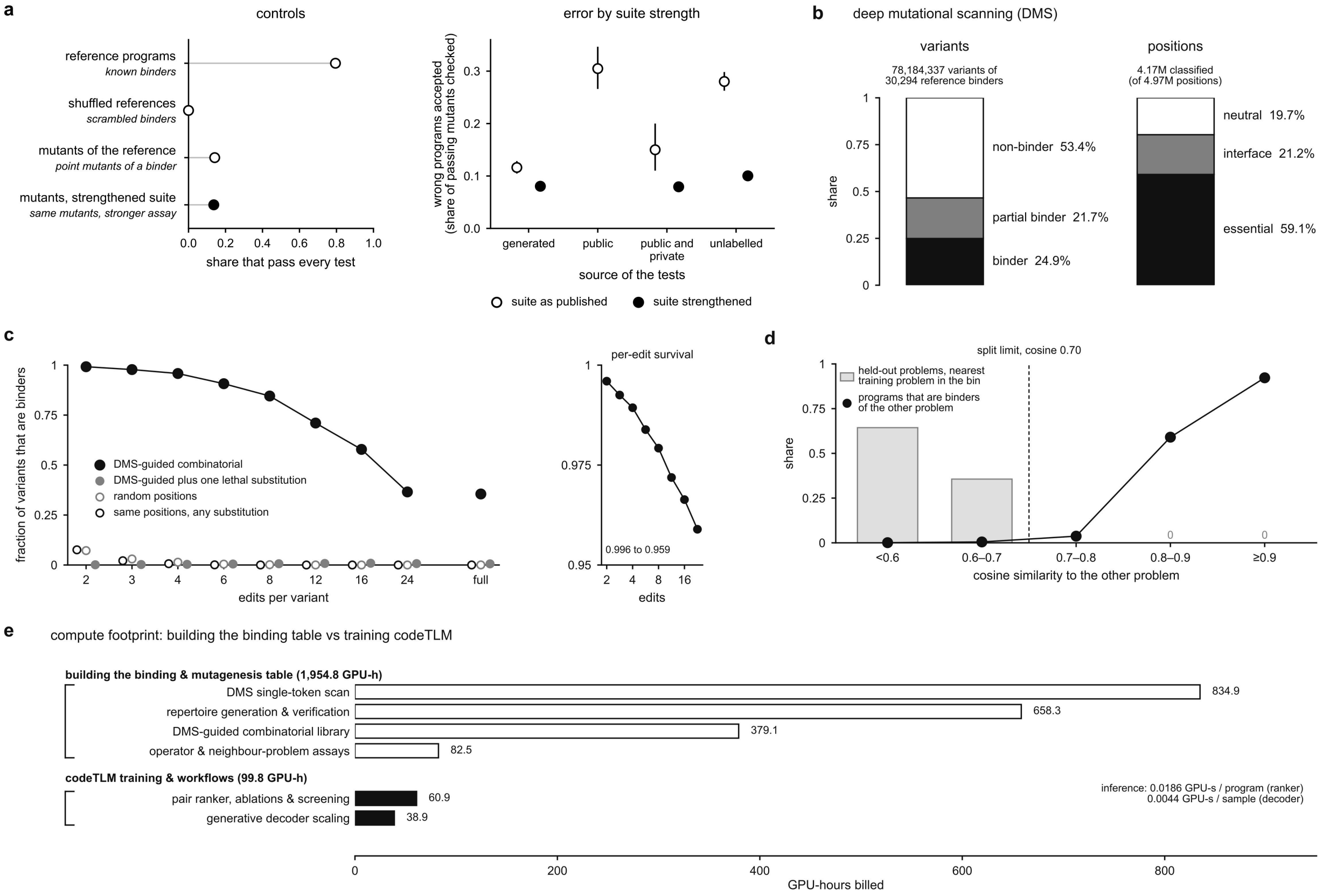

**Figure 2 | Audited test-suite verification, single-token DMS, DMS-guided combinatorial libraries, cluster split hygiene, and compute footprint.** (**a**) Verifier controls and false-pass error ceilings (**Table S1**). Left: share of programs passing every test across reference programs (30,364 of 38,220; 79.5%), token-shuffled references (0 of 8,635; 0.00%), and point mutants of reference binders before (14.2%) and after (13.7%) test-suite strengthening. Right: false-pass error rate (share of passing declared-break mutants adjudicated as non-equivalent on up to 20 fresh perturbed inputs; 95% Wilson intervals) across test-suite sources before (open circles) and after (filled circles) suite strengthening. (**b**) Single-token deep mutational scanning (DMS) across 30,294 reference binders (**Figure S2a-c**). Left: test-suite outcomes across 78,184,337 single-token substitutions (24.9% binders, 21.7% partial binders, 53.4% non-binders). Right: classification of 4,171,438 sites with at least five compilable alternatives (of 4,969,097 total sites) into essential (59.1%), mutable interface (21.2%), and neutral (19.7%) positions. (**c**) Combinatorial mutagenesis across 12,923,568 multi-token variants spanning 2 to 24 simultaneous edits and the full mutable interface (**Figure S2d**). Left: binder fraction (300-resample bootstrap intervals over parents) for DMS-guided combinatorial interface edits versus DMS-guided edits plus one lethal essential substitution, random positions, and unguided substitutions at the same interface positions. Right: per-edit survival rate (binder share raised to 1/edits) of DMS-guided combinations (0.996 at 2 edits to 0.959 at 24 edits). (**d**) Functional cross-binding across neighbor problems and locked split v2 (**Figure S3**): bars show the distribution of the 1,861 held-out problems by cosine similarity to their nearest training problem (cutoff 0.70, dashed line); points show the fraction of program-problem pairs passing every test of the neighbor problem (95% Wilson intervals). (**e**) Billed GPU-hour footprint (**Table 3**) comparing construction of the binding and mutagenesis table (1,954.8 GPU-h) against all codeTLM training, ablation, screening, and decoder-scaling workflows (99.8 GPU-h), with per-unit inference costs at right.

**Table 3 |** Audited compute ledger across binding-table construction and codeTLM workflows (billed GPU-hours). GPU-hours equal billed node-hours multiplied by four GPUs per node. Sections A and B + C correspond to the bars in **Figure 2e**; Section D lists exploratory iterative runs, matched/frontier comparison runs, and independent audit replays outside the 99.8 GPU-h main workflow budget.

| Section | Activity | Billed GPU-hours |
| --- | --- | --- |
| **A. Building the binding and mutagenesis table** | Corpus normalization, deduplication, sandbox probes, controls, and test-suite strengthening | 1.99 |
| | Candidate repertoire generation (1,239,280 programs; 618.8) and full-suite verification (39.5) | 658.30 |

| Section | Activity | Billed GPU-hours |
|---|---|---|
| | Clonotype clustering and counter-selection pool construction | 0.10 |
| | Sampled single-site and operator scan (3,698,849 variants) and fresh-input verifier adjudication | 43.10 |
| | Exhaustive single-token deep mutational scan (78,184,337 variants across 30,294 reference binders) | 834.90 |
| | DMS-guided combinatorial library and control arms (12,923,568 variants across 2 to 24+ edits) | 379.10 |
| | Problem similarity embeddings, cluster split construction, and independent leakage checks | 1.40 |
| | Neighbor-problem cross-binding assay (20 nearest and 20 random problems per reference binder) | 35.90 |
| | **Subtotal shown in Figure 2e (binding & mutagenesis table)** | **1,954.80** |
| | Generation/verification calibration (4.82), lineage screen (13.66), and table audit replay (0.12) | 18.60 |
| | **Section A total** | **1,973.40** |
| **B. codeTLM training and screening workflows** | Frozen Qwen2.5-Coder-7B feature extraction, layer/pooling selection, and 3-seed partner retrieval | 14.76 |
| | Qwen-7B (1-body) references, architectural/data-design ablations, and target deconvolution | 24.06 |
| | Ranker scaling grid (1.00) and multi-size frozen encoder extraction and training (1.5B, 7B, 32B; 9.40) | 10.40 |
| | Virtual screening pools and scores (1.08) plus execution-agreement and example-test filters (0.63) | 1.71 |
| | Mutational tolerance readout (0.39), per-test failure head (0.83), neighbor cross-reactivity (0.30), inventory (0.01) | 1.53 |
| | Novelty indexing (0.14) and cross-attention generative decoder training and evaluation (8.31) | 8.45 |
| | **Section B subtotal** | **60.91** |
| **C. Generative decoder scaling** | Training-problem fraction rungs (1/16 to 1/2; 14.14) and decoder parameter sizes (7.5M and 92M; 24.76) | 38.90 |
| | **Sections B + C subtotal shown in Figure 2e (codeTLM training & workflows)** | **99.81** |
| **D. Exploratory, comparison, and audit runs** | Exploratory iterative lineage and titration runs outside main-paper claims | 1,003.90 |
| | Lineage calibration verification (0.23), matched Qwen-7B sampler (7.26), and frontier/last-block verification (1.35) | 8.84 |
| | Independent audit replays across model, tolerance, and scaling packages | 2.43 |
| | **Total across all logged GPU jobs (Sections A to D)** | **3,088.38** |

**Notes.** Per-unit inference costs: Global Pair Head ranker, 0.0186 GPU-s per program; Cross-Attention Decoder, 0.00437 GPU-s per sample (0.811 GPU-s per verified hit vs. 7.18 GPU-s for matched Qwen-7B, an 8.9-fold reduction); matched Qwen-7B sampler, 0.553 GPU-s per sample. Estimated cumulative API spend across three frontier LLM judges (674.13 USD + 2.60 USD calibration), Claude lineage calibration (2.08 USD), and Sonnet 5.5 / Opus 5.5 generation benchmarks (96.02 USD): 774.83 USD (reconstructed from token spend logs).

## 2.3 Two-body partner retrieval and within-problem discrimination

We first evaluated the Global Pair Head of codeTLM (trained across three seeds on the 5,808 trainable problems of split v2 and locked at epoch 3, 129 optimizer steps) on cross-problem partner retrieval across the 1,150 held-out problems possessing at least one verified binder (**Figure 3a** and **Table S2A**; 95% bootstrap intervals for all benchmarks are reported in the figures and **Supplementary File S1**). Retrieving a matching program for a query problem out of 512 distinct problems is not an operational software-engineering workflow, where the problem specification is fixed in advance, but serves as a diagnostic of global two-body alignment and reverse target deconvolution. Because distinct problems span different algorithmic topics and input-output schemas, untrained frozen Qwen2.5-Coder-7B layer-18 cosine already separates unrelated pairs at high rates, reaching top-1 retrieval (R@1, chance 0.2%) of 76.8% from problem to program, 74.5% from program to problem, and 57.0% among the 20 nearest neighbor problems (chance 0.3%; **Figure 3a**). Training codeTLM preserves forward retrieval (73.0% among 512 problems; 54.4% among 20 nearest neighbors) while substantially sharpening reverse target deconvolution, raising program-to-problem R@1 from 74.5% to 85.4% (**Figure 3a**), analogous to proteome-wide target deconvolution in dtSFM[4].

The operational bottleneck of program synthesis emerges within a single held-out problem, where all 112 candidate programs were generated specifically for that specification and share its algorithmic framing and vocabulary (**Figure 3b, c** and **Table S2A**). Once cross-topic cues vanish, untrained frozen Qwen-7B cosine collapses to R@1 = 2.9% at ranking a verified binder first in the 112-program pool (barely above 1.5% random chance) and achieves only 64.0% pairwise pass-versus-fail accuracy across all failing programs (50.2% when scored against a randomly paired unrelated problem control; **Figure 3b, c**). Training codeTLM lifts within-problem top-1 binder retrieval 6.2-fold to 17.9% (vs. 6.1% on an unrelated problem) and raises pairwise pass-versus-fail accuracy by 20.1 percentage points to 84.1% (**Figure 3b, c**). Scoring raw candidate pools against an unrelated problem still yields 70.7% accuracy because 26.9% of failing LLM generations suffer target-independent syntax or runtime crashes (**Figure S1d**) that the program tower learns to reject, whereas the additional 13.4-point gain observed exclusively with the true target problem (84.1% vs. 70.7%) reflects genuine two-body specification matching.

To isolate functional semantic specificity from both crash artifacts and generator-provenance shortcuts, which standard code-reranking benchmarks rarely control for simultaneously, we adapted clonal-lineage-matched antibody evaluation[20] and established lineage-matched pass-versus-fail accuracy as our primary local discrimination metric (**Figure 3d** and **Table S2A**). Within each held-out problem (1,135 problems with matched pairs), verified binders are compared exclusively against execution-clean wrong-answer hallucinations (programs that compile and finish within the time limit on every test yet emit wrong outputs) generated by the identical LLM lineage and sampling temperature. Under lineage matching, the untrained Qwen-7B LLM 1-body log-likelihood ratio performs at random chance (50.3%; **Table S2B**), whereas raw conditional log-likelihood $\log P(\text{program} \mid \text{problem})$ (61.7%; 61.2% per-token) scores an identical 61.7% when paired with a random unrelated problem (0.0% global R@1; **Table S2B**), demonstrating that raw prompt-conditioned likelihood reflects target-blind 1-body code fluency rather than specification matching, while frozen Qwen-7B cosine drops to 56.8% (49.2% on an unrelated problem). Trained codeTLM reaches 65.2% on the target problem versus 59.6% on an unrelated problem (**Figure 3d**), delivering an 8.4-point gain over the frozen encoder, including 5.6 points of strictly target-conditioned discrimination over fluent, bug-subtle hallucinations from the same generator.

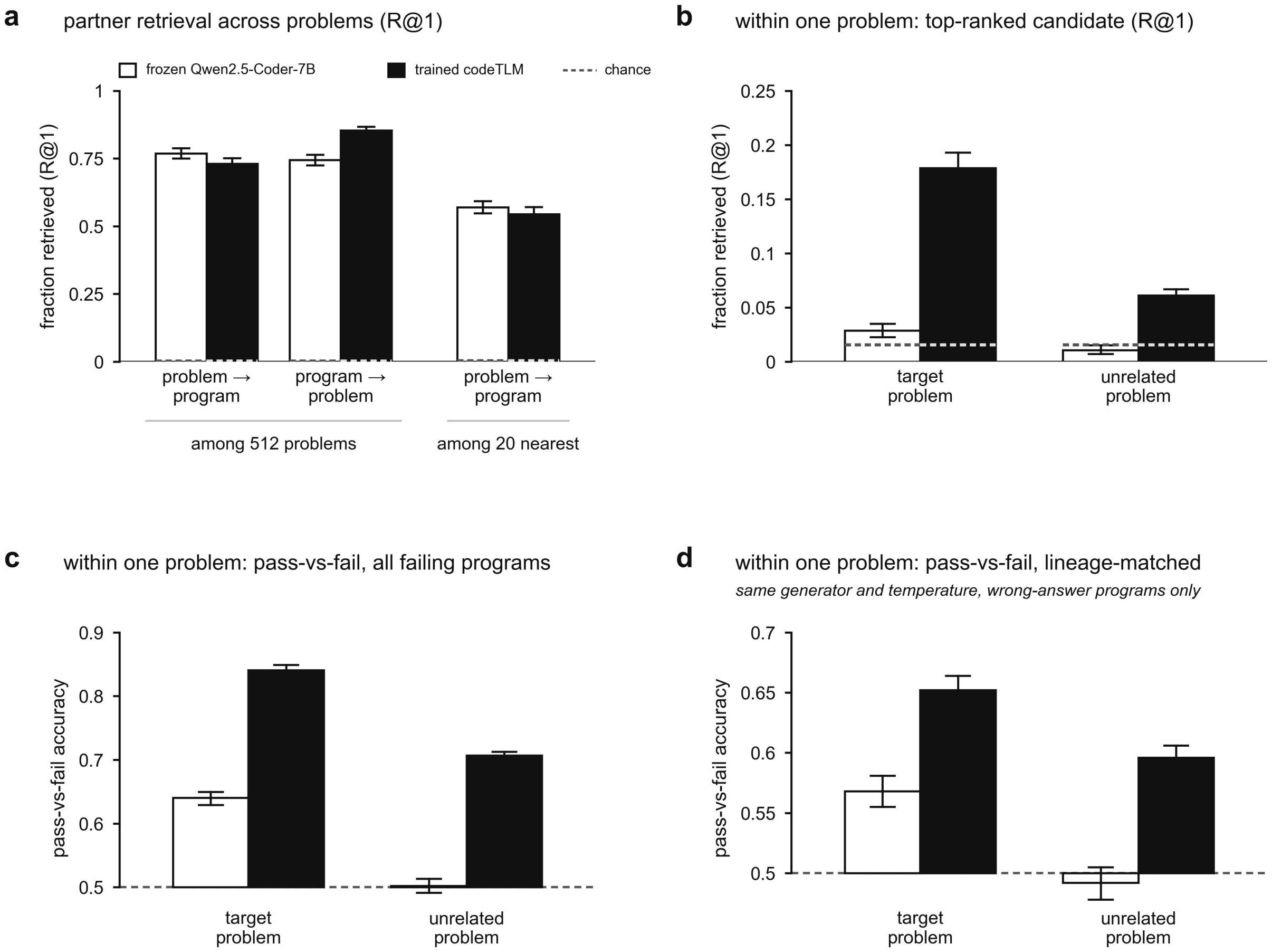

**Figure 3 | Cross-problem partner retrieval diagnostic and within-problem discrimination between verified passing programs and failing programs.** Evaluation across 1,150 held-out problems of split v2 with at least one verified binder (passing program; **Table S2A**); white bars show untrained frozen Qwen2.5-Coder-7B standardized cosine, black bars show trained codeTLM (mean of three seeds, primary epoch 3), dashed lines indicate random chance, and error bars show 95% bootstrap intervals over problems. (**a**) Cross-problem partner retrieval diagnostic (R@1): problem-to-program and program-to-problem retrieval across 512 held-out problems (chance 1/512 = 0.00195), and problem-to-program retrieval among the 20 nearest neighbor problems (chance 0.00310). (**b**) Within-problem top-ranked candidate accuracy (R@1 across all 112 candidates of a single problem; chance 0.0155) scored with the true target problem versus a randomly paired unrelated problem control. (**c**) Within-problem pairwise pass-vs-fail accuracy (chance 0.50) separating verified binders from all failing programs of the same problem (wrong outputs, runtime errors, and timeouts) on the target problem versus an unrelated problem. (**d**) Within-problem lineage-matched pass-vs-fail accuracy (chance 0.50) separating verified binders exclusively from execution-clean wrong-answer programs generated by the identical LLM lineage and sampling temperature.

## 2.4 Architectural, objective, and data-design ablations

In computational thermodynamics[2], recovering two-body specificity above frozen one-body encoders requires uniting a pairwise compatibility score, Boltzmann softmax normalization over competing candidates, verifier-certified positive equivalence basins, same-problem failing candidates as hard negatives, and bidirectional competition. Holding frozen layer-18 features, 5,808 split v2 training problems, cluster-disjoint batches, and 129 optimizer steps fixed across three seeds (**Figure 4a** and **Table S2B**), full codeTLM (65.3% lineage-matched accuracy) substantially outperformed four unverified-label representation-learning variants trained on unscreened repertoire proposals (~86% failing) that omit external verification alongside specific thermodynamic terms. A CLIP-like dual encoder[21] (omitting verifier labels, basins, and same-problem negatives) reached only 55.0%, learning topical co-occurrence rather than correctness. A CLM-like contrastive encoder[22] (adding unscreened same-problem proposals as negatives without verifier labels, inadvertently penalizing valid binders) dropped to 54.2%. A JEPA-like latent predictor[23] (regressing program embeddings without a partition function or negatives) collapsed to 53.1%, and an EBT-like unnormalized scalar energy network[24,25,40] (scoring joint features by binary cross-entropy without competitive softmax normalization or verifier labels, analogous to cross-chain protein models without non-cognate InfoNCE competition such as MINT[26]) fell near chance at 51.4%. All four unverified-label objectives trailed full codeTLM by 10.3 to 13.9 points, underperformed the untrained frozen encoder (56.8%; **Figure 4a**), and collapsed to 0.473 to 0.606 AUROC on single-token mutational survival versus 0.897 for codeTLM (**Table S2B**).

Single-component data deletions confirm that external verification and same-problem hard negatives govern within-problem specificity (**Figure 4b** and **Table S2B**). Removing same-problem failing programs and killed variants from the InfoNCE denominator (no failing negatives, leaving only in-batch candidates from other problems) caused the sharpest collapse, dropping lineage-matched accuracy by 7.9 points to 57.4% and single-token survival AUROC from 0.897 to 0.539, mirroring the loss of molecular specificity when same-antigen negative panning or thymic AIRE counter-selection is omitted[1,41]. Removing external verifier labels (no verifier labels) caused a comparable 6.8-point drop to 58.5% (edit survival 0.588), whereas drawing unscreened same-problem negatives while keeping verified positives (no certified filter) reduced accuracy modestly to 64.0%. Omitting DMS and combinatorial variants during training (no variant positives) left repertoire discrimination unchanged at 65.1% while lowering zero-shot single-token (0.789) and combinatorial (0.590) survival AUROC (**Table S2B**).

Evaluating same-label architectural deletions across both local within-problem accuracy (**Figure 4c**) and global cross-problem target deconvolution (**Figure 4d**, **Figure S4**, and **Tables S2B, C**) exposes a critical benchmark pitfall. Locally (**Figure 4c**), singleton positives (no basin, 65.5%), fixed temperature $\tau = 0.07$ (65.2%, matching learned $\tau = 0.0667$), and unidirectional loss (one direction, 64.9%) stayed within 0.4 points of full codeTLM (65.3%), whereas replacing competitive InfoNCE softmax with binary cross-entropy on the identical verified labels (pointwise head) lowered accuracy to 63.7%. Strikingly, a trained one-body classifier reading only the program (program-only head, 2.75M parameters) matched or slightly exceeded full codeTLM across within-problem metrics (66.6% vs. 65.3% lineage-matched accuracy, 51.2% vs. 51.1% 8-pool first-call solving, 0.913 vs. 0.897 single-token survival, and 0.694 vs. 0.665 edit-matched library survival; **Table S2B**) by exploiting verifier-supervised, target-blind defect regularities (analogous to a single-chain antibody developability filter[34], showing that within a single problem's pool much of the local gain derives from supervised program features while problem conditioning supplies the 65.2% vs. 59.6% target-specific margin), yet collapsed identically to 0.0% on 512-way program-to-problem R@1 (**Figure 4d**) and 50.0% random chance on target deconvolution (**Figure S4**) because it is completely blind to the problem specification. Global partner retrieval (**Figure 4d**) and edit tolerance likewise separated the remaining two-body terms, dropping from 86.8% R@1 (full codeTLM) to 83.4% under no basin (edit survival 0.854), 80.3% under one direction, and 79.5% under pointwise head. Across 194,939 held-out program-decoy comparisons (**Figure S4a-c** and **Table S2C**), codeTLM scored verified binders higher on their true target than on non-binding decoy problems in 98.9% of pairs (94.2% on close neighbor decoys at cosine 0.60 to 0.70, vs. 92.6% frozen Qwen-7B, 88.2% JEPA-like, and 81.9% EBT-like) in $O(N + M)$ vector operations, approaching expensive $O(N \times M)$ joint 7B forward passes (99.9%) just as dtSFM approaches 3D co-folding selectivity at a fraction of compute[4]. All ablation orderings held at epochs 5 and 10 (**Table S2B**).

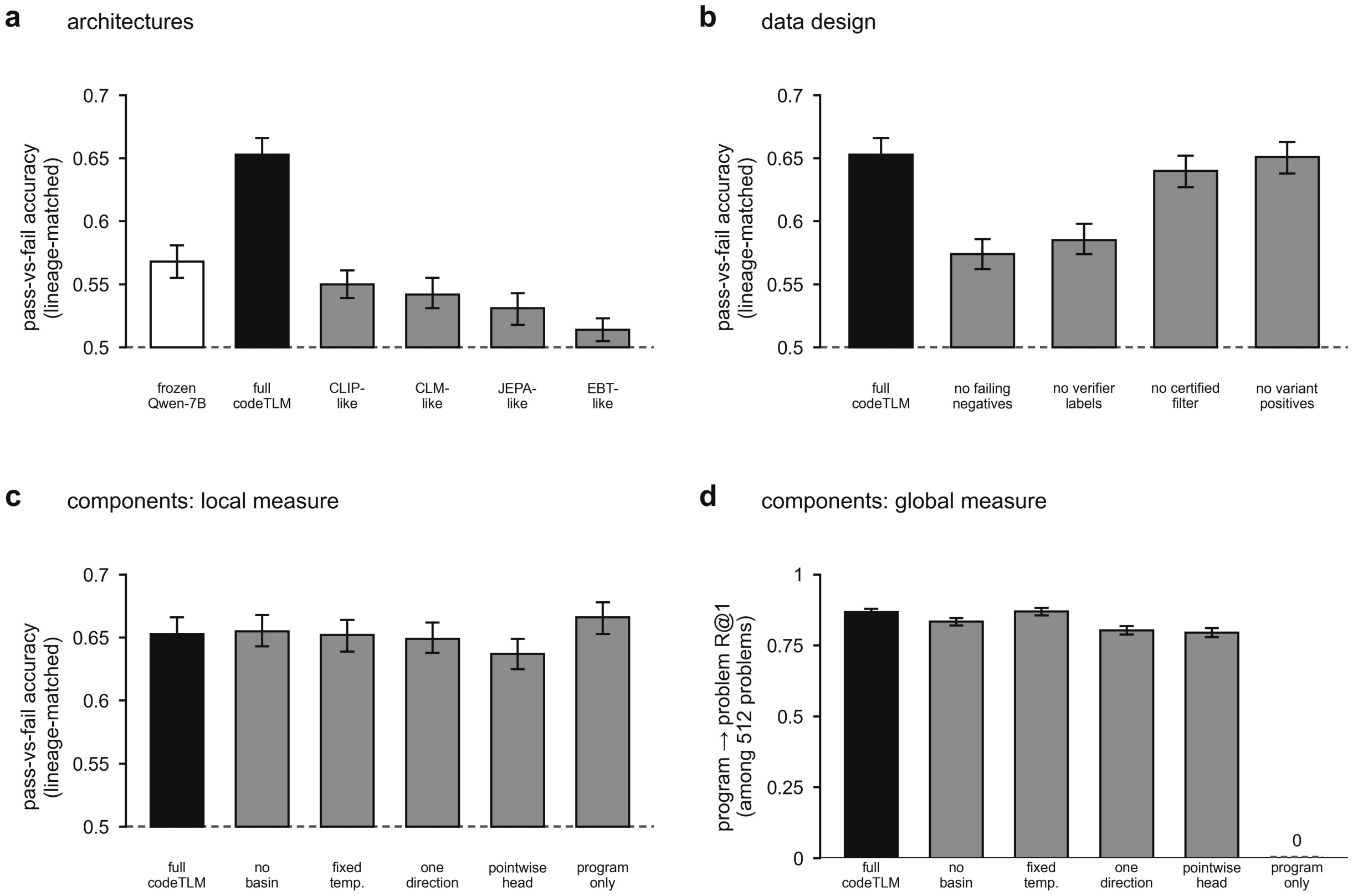

**Figure 4 | Comparison against alternative architectures and ablations of data design and derived thermodynamic components across local and global specificity.** All trained arms share frozen Qwen2.5-Coder-7B layer-18 features, 5,808 training problems (split v2), identical batch partitions, and 129 optimizer steps (epoch 3, mean of three seeds; 95% bootstrap intervals over 1,150 held-out problems; **Table S2B**). Black bars show full codeTLM, white bar shows untrained frozen Qwen2.5-Coder-7B, grey bars show alternative objectives and single-component deletions, and dashed lines indicate random chance. (**a**) Lineage-matched pass-vs-fail accuracy (chance 0.50) comparing full codeTLM (0.653) and frozen Qwen-7B (0.568) against four unverified architectures omitting derived thermodynamic components: CLIP-like (0.550), CLM-like (0.542), JEPA-like (0.531), and EBT-like (0.514). (**b**) Data-design ablations on lineage-matched pass-vs-fail accuracy: deleting same-problem failing negatives (0.574), deleting external verifier labels (0.585), using unscreened same-problem negatives (no certified filter, 0.640), and omitting mutational variants (no variant positives, 0.651). (**c**) Architectural component ablations on local within-problem lineage-matched accuracy: singleton positive (no basin, 0.655), fixed temperature $\tau = 0.07$ (0.652), unidirectional problem-to-program loss (0.649), pointwise binary cross-entropy head (0.637), and trained 1-body program-only head (0.666). (**d**) Architectural component ablations on global program-to-problem retrieval (R@1 among 512 held-out problems; chance 0.00195; **Figure S4**): full codeTLM (0.868), no basin (0.834), fixed temperature (0.870), one direction (0.803), pointwise head (0.795), and 1-body program-only head (0.000 by strict tie-breaking because it never reads the problem).

## 2.5 Scaling with problem diversity, binder volume, and encoder size

To test whether verification budgets should prioritize assaying new target problems or collecting deeper pools of passing programs per problem, we trained a 30-cell scaling grid on split v2 crossing six nested whole-cluster problem rungs (251 to 5,808 problems) with five per-problem binder caps (1, 2, 4, 8, and 16, spanning 251 to 61,514 passing programs at a matched budget of 129 optimizer steps; **Figure 5a, b**, **Figure S5b**, and **Tables S3A, C, D**). Every cell beat the untrained frozen encoder (56.8%), with even the smallest 251-problem, 1-binder cell reaching 61.4% (**Figure 5a**). Across the 23-fold increase in distinct training problems, lineage-matched accuracy climbed steadily from 62.4% at 251 problems to 64.3% at 1,000 and 65.2% at 5,808 (at cap 4, while 0.60 to 0.70 close-decoy deconvolution rose from 77.0% to 93.6%; **Table S3C**), whereas increasing passing programs per problem at fixed problem count saturated by ~4 binders (**Figure 5a, b**): at 5,808 problems, caps of 1, 4, and 16 binders (5,808 to 61,514 programs) yielded 65.4%, 65.2%, and 65.1%, while cutting same-problem failing negatives from 16 to 1 degraded accuracy from 65.1% to 59.6%. Joint regression across all 30 cells (**Figure S5b** and **Table S3D**) confirmed that at matched gradient steps both binder volume (+0.29 percentage points per doubling) and distinct problems at fixed volume (+0.32 points) contribute positively, whereas at matched training epochs doubling distinct problems adds +2.06 percentage points versus −0.15 points for redundant binders per problem.

Bounded logarithmic, saturating-exponential, and power-law fits across the six problem rungs predicted left-out rungs within 0.32 to 0.49 percentage points (**Figure S5a** and **Table S3D**), capturing a smooth trajectory without separating asymptotic functional forms over 4.5 doublings. End-to-end campaign compute across these rungs (15.0 to 346.1 GPU-hours at cap 4; **Figure S5c**) was dominated 99.8% by candidate generation and test execution (214.2 GPU-s per problem) versus 6 to 7 seconds per seed for head training (+0.62 percentage points per doubling of campaign compute). Sweeping frozen Qwen2.5-Coder parameter count across 1.5B, 7B, and 32B at matched 0.64 relative depth (**Figure 5c** and **Tables S3B, E**) lifted every encoder well above its untrained baseline (54.8% to 62.0% at 1.5B; 56.8% to 65.2% at 7B; 56.5% to 64.0% at 32B). Discrimination did not improve at 32B over the mid-scale 7B backbone under the relative depth and step budget selected on 7B (while 32B reached 95.6% vs. 93.6% on close-decoy deconvolution; **Table S3E**), paralleling mid-scale 650M ESM-2 saturation in molecular SFMs[3,4,18] and showing that 1-body pretraining scale cannot replace verified two-body supervision.

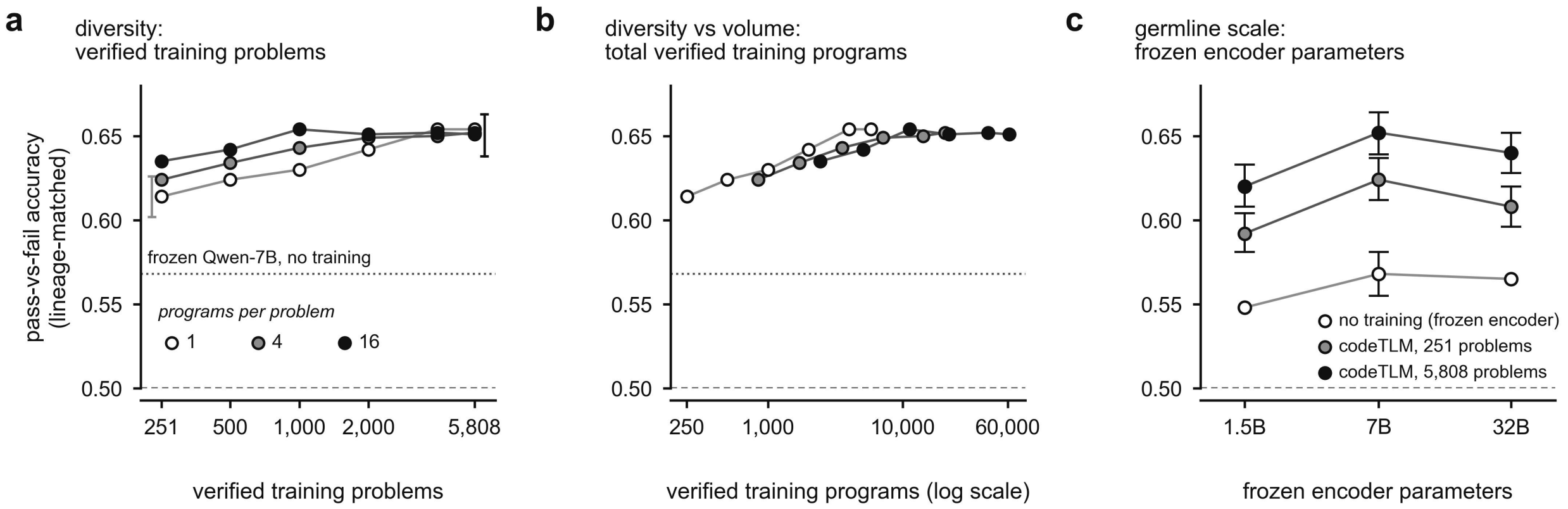

**Figure 5 | Scaling of two-body discrimination with target problem diversity, verified binder volume, and frozen encoder scale.** Lineage-matched pass-vs-fail accuracy (chance 0.50, dashed line; mean of three seeds at 129 gradient-step-matched optimizer steps; 95% bootstrap intervals over 1,150 held-out problems of split v2; **Figure S5** and **Table S3**). (**a**) Scaling across verified training problems (251, 500, 1,000, 2,000, 4,000, and 5,808 nested whole-cluster problems) at caps of 1 (open circles), 4 (grey circles), and 16 (black circles) passing programs per problem (caps 2 and 8 in **Table S3A**); dotted line marks untrained frozen Qwen2.5-Coder-7B (0.568). (**b**) The same cells plotted against total verified passing programs in the training table (251 to 61,514 programs, log scale), showing rapid saturation when adding redundant binders per problem at fixed problem count compared with adding distinct problems. (**c**) Scaling with frozen germline encoder parameter count across Qwen2.5-Coder 1.5B (layer 18 of 28), 7B (layer 18 of 28), and 32B (layer 41 of 64, matched 0.64 relative depth; **Tables S3B, E**) without training (open circles), trained on 251 problems (grey circles, cap 4), and trained on 5,808 problems (black circles, cap 4).

## 2.6 Virtual screening and rare-solution enrichment

In practical synthesis pipelines, executing every candidate against an integration harness or long-running test suite dominates latency and compute: even on our fast unit-test suites (0.115 GPU-s equivalent per full-suite execution; **Table 3**), zero-execution codeTLM scoring (0.019 GPU-s per program, one frozen Qwen-7B forward pass) is roughly six-fold cheaper, with savings growing by orders of magnitude for long-running integration harnesses, formal proof checkers, or wet-lab assays. Evaluated as a zero-execution virtual screen across the 112-program pools of the 1,150 solvable held-out split v2 problems (mean binder prevalence 20.0%; unconditional solvability ceiling 61.8% across all 1,861 held-out problems; **Figure 6a, b**, **Figure S6**, and **Tables S4A, B, D**), codeTLM increased first-call problem solving ($k = 1$) 2.8-fold from 20.0% (random order) to 56.2%, compared with 34.5% when scored against an unrelated problem control (which already exploits all target-blind program regularities, crash avoidance, and generator-quality differences across the seven LLMs, isolating +21.7 percentage points of strictly target-conditioned ranking), reaching 67.6% at 2 calls, 78.3% at 4, 86.6% at 8, and 93.9% at 16 (**Figure 6a**). Across candidate pool sizes from 8 to 112 programs (**Figure 6b** and **Table S4B**), codeTLM cut mean verifier calls to the first passing program from 3.07 to 1.58 (pool of 8), 4.76 to 1.90 (pool of 16; **Figure S6d**), and 3.2-fold from 15.47 to 4.82 (pool of 112), ordering held-out candidate classes monotonically (+0.614 verified binders, +0.400 same-problem non-binders, −0.113 unrelated-problem programs, −0.187 token-shuffled decoys; **Figure S6c**). Applied as a top-5% pre-screen (positive likelihood ratio $LR^+ = 4.88$; **Figure S6b** and **Table S4D**), codeTLM reduced full-suite runs per verified binder from 5.0 to 1.8 at 20% prevalence and projected reductions from 20 to 4.9 at 5%, 100 to 21.3 at 1%, and 1,000 to 206 at 0.1% prevalence.

We next compared zero-execution codeTLM ranking against, and stacked it with, two execution-based heuristics (**Figure 6c, d**, **Figure S6a, d**, and **Table S4C**): execution agreement (plurality output consensus across two sample and up to 10 perturbed inputs, executing all 112 programs without expected outputs[11]) and visible examples (filtering on the first two public sample tests with expected outputs[9]). Without public sample outputs (**Figure 6c, d**), zero-execution codeTLM outperformed 112-run execution agreement on first-call solving (56.2% vs. 50.5%) and slashed mean full-suite calls from 14.20 to 4.82. Execution agreement barely improved mean calls over random ordering (14.20 vs. 15.47) and stalled after its first pick (60.5% at $k = 8$ vs. 86.6% for codeTLM; **Figure S6a**) because shared generator bugs concentrate failing programs into large wrong-output consensus clusters ahead of rare correct solutions. Conversely, when the two visible examples served as a fast primary filter (72.9% first-call solving, 1.96 mean calls; **Figure 6c, d**), adding execution agreement raised first-call success to 79.3% and stacking codeTLM lifted top-1 solving further to 83.8% (and top-2 to 89.1% vs. 85.2%, while visible examples alone already reached 92.8% and 97.1% at $k = 4$ and 8; 90.7% first-call solving in 16-program pools; **Figure S6d** and **Table S4A**).

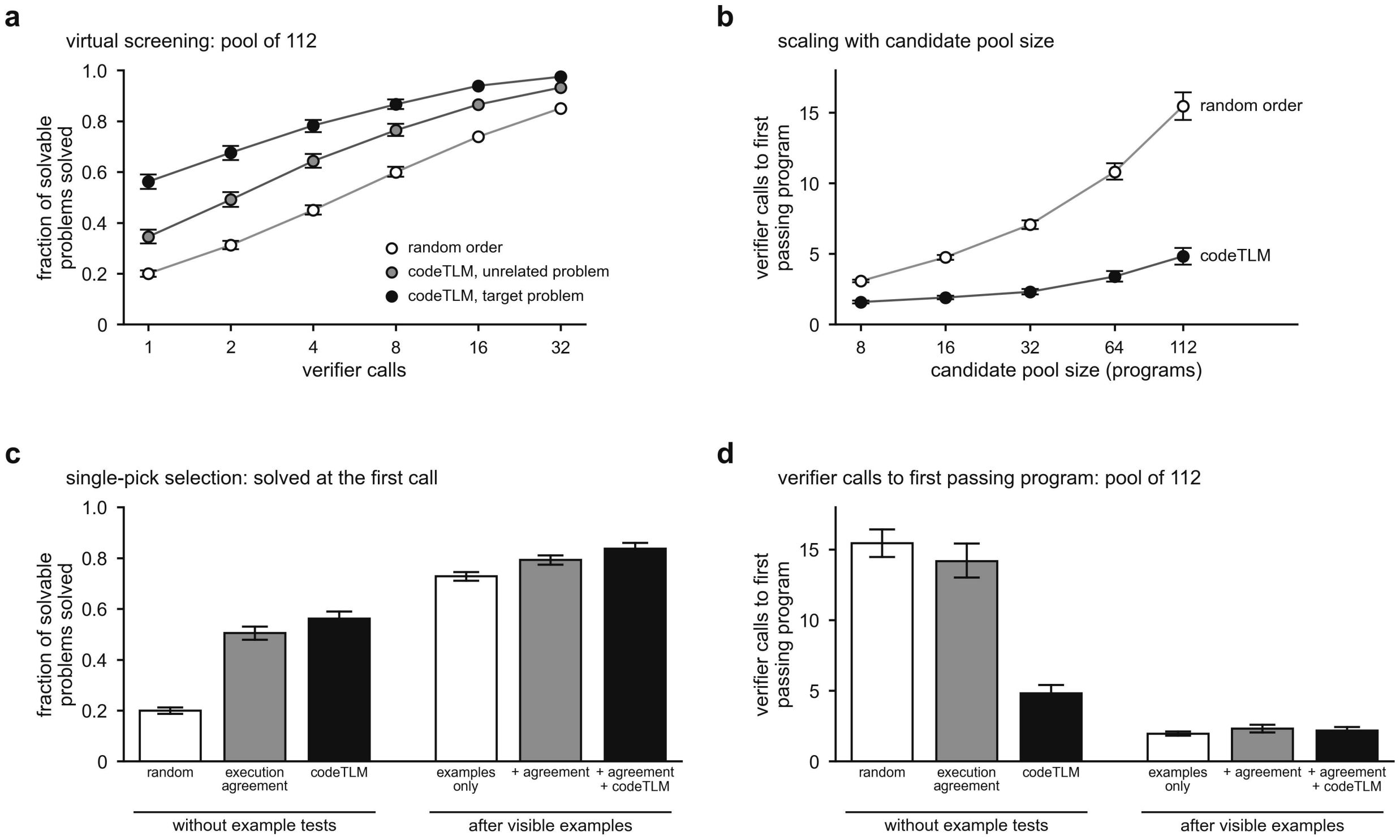

**Figure 6 | Zero-execution virtual screening across candidate pool sizes and multi-stage composition with execution agreement and visible example tests.** Virtual screening across the 1,150 held-out problems of split v2 containing at least one verified binder in the 112-program pool (unconditional solvability ceiling 1,150 / 1,861 = 61.8%; codeTLM seed 0; 95% bootstrap intervals over problems; **Figure S6** and **Tables S4A-D**). (**a**) Fraction of solvable problems with a verified binder in the top $k$ full test-suite evaluations ($k = 1$ to 32) for random order (open circles), codeTLM scored with an unrelated problem control (grey circles), and codeTLM scored with the target problem (black circles). (**b**) Mean full test-suite verifier calls required to identify the first passing program across nested candidate pool sizes (8, 16, 32, 64, and 112 programs; 677 to 1,150 solvable problems) for random order (open circles) versus codeTLM (black circles). (**c**) Single-pick selection (fraction of solvable problems solved at the first full test-suite call, $k = 1$) in 112-program pools without example tests (random, 0.200; execution agreement, 0.505; codeTLM, 0.562) and after filtering on the two public visible example tests (examples only, 0.729; + execution agreement, 0.793; + execution agreement + codeTLM, 0.838). (**d**) Mean full test-suite verifier calls to the first passing program in 112-program pools across the same six selectors without and after visible example tests.

## 2.7 Orthogonal screening cascades and frontier LLM-judge pre-filtering

Multi-stage screening cascades compound enrichment only when successive filters make weakly correlated errors among failing candidates (**Figure 7a, b**, **Figure S7a**, and **Tables S4E, F**). Across 300 held-out problems, per-problem Spearman rank correlations among failing programs were high across three frontier reasoning LLM judges, Claude Sonnet 5.5, Opus 5.5, and Fable 5.2 (medians 0.514, 0.495, and 0.570; **Figure 7a** and **Table S4E**), indicating shared blind spots on plausible buggy code. By contrast, codeTLM correlated only weakly to moderately with Sonnet 5.5 (0.299), Opus 5.5 (0.225), Fable 5.2 (0.202), execution agreement (0.288), and visible examples (0.171), while correlating more strongly with its own frozen 1-body backbone Qwen-7B (1-body) (0.376). Intersecting top-5% screens across all 1,150 solvable problems followed this correlation geometry directly (**Figure 7b**, **Figure S7a**, and **Table S4F**): pairing codeTLM (LR+ = 4.90 alone) with redundant Qwen-7B (1-body) (1.53 alone) yielded 4.67, whereas pairing codeTLM with orthogonal execution screens compounded enrichment multiplicatively to 11.86 with execution agreement (4.08 alone) and 23.98 with two visible examples (12.32 alone).

Because frontier reasoning LLMs are accurate zero-execution judges but expend thousands of reasoning tokens per program, we tested whether millisecond codeTLM pre-screening can prune the 112-program pool before invoking Sonnet 5.5, Opus 5.5, or Fable 5.2 (**Figure 7c, d**, **Figure S7b-d**, and **Table S4G**). Scoring all 112 candidates unscreened across the 300 held-out problems (low effort; collapsing from 78.7%–86.2% to 17.9%–19.2% chance on a 100-problem unrelated-problem control; **Figure S7c**), Sonnet 5.5, Opus 5.5, and Fable 5.2 solved 83.6%, 84.5%, and 87.2% of problems on the first test run (vs. 56.7% for codeTLM alone). Forwarding only the codeTLM top $k$ programs to Sonnet 5.5 (**Figure 7c, d**) matched the 112-call judge already at $k = 16$ (−86% judge calls; 83.3%), reached 85.0% at $k = 32$ (−71% calls), and surpassed the unscreened judge at $k = 64$ (−43% calls; 86.3%, paired gain +2.7 points, $p < 0.05$). Across Opus 5.5 and Fable 5.2 (**Figure 7d** and **Figure S7b**), codeTLM top-64 pre-screening (−43% calls) matched or improved on both unscreened judges without accuracy loss (86.7% on both; +2.2 and −0.6 points), while top-32 pre-screening (−71% calls) retained 85.3% (+0.9 points) and 85.0% (−2.2 points), and top-8 pre-filtering cut high-effort judge calls by 50% in 16-program pools while retaining 91.8% to 92.5% first-call solving (94.6% with codeTLM tie-breaking; **Figure S7d**), mirroring how sequence-native dtSFM pre-screening prunes candidate libraries before high-compute 3D co-folding verifiers such as AlphaFold 3 and Boltz-2[4,42,43].

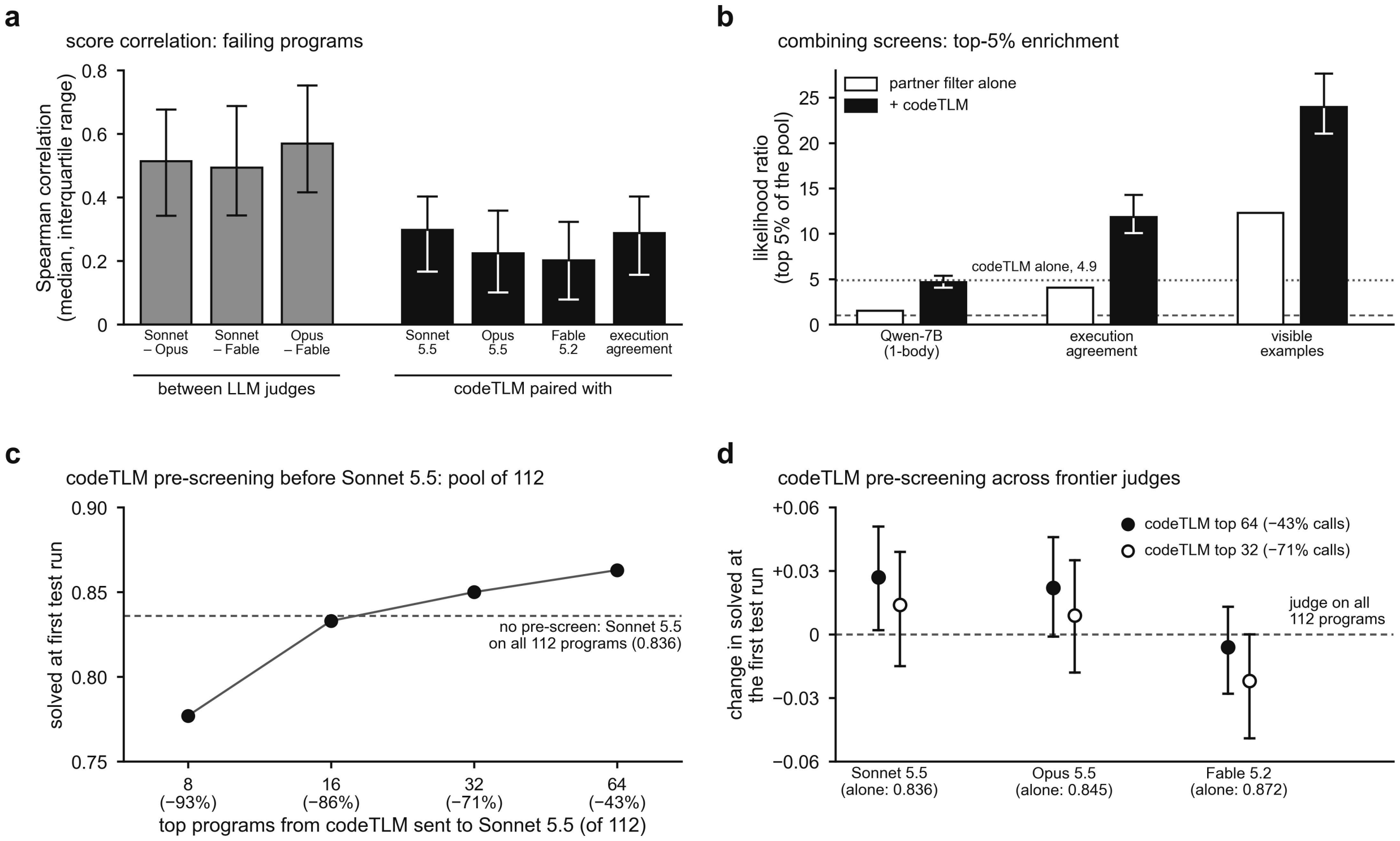

**Figure 7 | Filter orthogonality, multiplicative primary-screen cascades, and codeTLM pre-screening before frontier LLM judges.** Filter orthogonality across 1,150 solvable held-out problems and frontier LLM-judge pre-screening across a 300-problem held-out sample of split v2 (112 candidate programs per problem; **Figure S7** and **Tables S4E-G**). (**a**) Per-problem Spearman rank correlation among failing programs (median across problems with interquartile-range bars; all 21 pairs in **Table S4E**) between pairs of frontier LLM judges (Claude Sonnet 5.5, Opus 5.5, and Fable 5.2; grey bars) versus codeTLM paired with each frontier judge and with execution agreement (black bars). (**b**) Positive likelihood ratio (binder enrichment in the top 5% kept; dashed line = 1.0 random; dotted line = 4.90 for codeTLM alone) for each partner filter alone (white bars: Qwen-7B (1-body), 1.53; execution agreement, 4.08; visible examples, 12.32) versus intersected with codeTLM (black bars: 4.67, 11.86, and 23.98; 95% bootstrap intervals over 1,150 problems). (**c**) Fraction of problems solved at the first full test-suite run when codeTLM pre-screens all 112 candidates and forwards only the top $k = 8$ (−93% judge calls), 16 (−86%), 32 (−71%), or 64 (−43%) programs to Sonnet 5.5 (low effort; dashed line = 0.836 for Sonnet 5.5 scoring all 112 programs without pre-screening; codeTLM alone = 0.567). (**d**) Paired change in first-call solve rate (with 95% paired bootstrap intervals over 300 problems) relative to each unscreened judge on all 112 programs (Sonnet 5.5, 0.836; Opus 5.5, 0.845; Fable 5.2, 0.872) when pre-screening to the codeTLM top 64 (−43% calls, black circles) or top 32 (−71% calls, open circles).

## 2.8 Mutational tolerance readout, per-test failure, and neighbor cross-reactivity

Beyond ranking repertoire candidates, a calibrated two-body energy landscape should predict mutational robustness on held-out problems without retraining a mutation-specific head, analogous to predicting $\Delta\Delta G_{\text{bind}}$ survival across single-site DMS and combinatorial DML antibody libraries[32,33] (**Figure 8a, b**, **Table 2**, and **Tables S5A-C**). Reusing the locked Global Pair Head on 98,136 held-out single-token DMS variants across 4,907 reference binders (1,150 problems; **Figure 8a**), the Qwen-7B LLM 1-body log-likelihood ratio sat near random chance (mean within-parent AUROC 0.508), and proposal token rank (0.571; **Table S5A**) or edit-site metadata (0.594) offered weak discrimination. Locked codeTLM cosine reached AUROC 0.896 (+0.388 over LLM 1-body likelihood; 0.789 when trained without mutational variants and 0.913 for the target-blind program-only head; **Table S2B**), compared with 0.879 on an unrelated problem control (reflecting learned sensitivity to subtle single-token syntax/execution breaks missed by 1-body likelihoods, plus a significant +0.016 target-specific margin). Extending scoring to 228,556 held-out multi-token combinatorial variants pooled across 2 to 24+ edits (3,900 held-out parents; **Figure 8b** and **Table S5B**), the Qwen-7B LLM 1-body log-likelihood ratio remained at chance (0.498) whereas sequence-only codeTLM reached 0.806 versus 0.761 on an unrelated problem (0.665 on edit-count-matched pairs, vs. 0.508 LLM 1-body and 0.590 trained without variants; **Table S2B**), widening the strictly target-conditioned two-body margin nearly three-fold to +0.045 on multi-site edits and raising cross-validated library-metadata AUROC (edit count and library arm) from 0.844 to 0.860 (0.877 with a syntax parse check; **Table S5C**).

We also evaluated two finer-grained off-target readouts mirroring epitope-escape mapping and paralog cross-reactivity profiling in dtSFM[4]: localizing which individual test case an edit breaks (**Figure 8c**) and predicting whether a reference binder cross-passes a neighbor problem's tests (**Figure 8d**). Across 6,539 held-out partial-binder variants (969 problems), the dedicated codeTLM Per-Test Head predicted failing versus passing test cases from program and test text alone at within-variant AUROC 0.773 (collapsing to 0.499 on unrelated tests; **Figure 8c** and **Table S5B**), outperforming test-structure metadata (0.686) and sibling-variant failure history (0.703) individually, matching their combination (0.761) from text alone, and reaching 0.797 (+0.036 paired gain) when combined with history and structure. Across 3,273 held-out reference binders assayed against 40 neighbor problems at cosine $<0.80$ (**Figure 8d** and **Tables S5B, C**), Global Pair Head cosine predicted neighbor test passage at AUROC 0.666 (0.717 across all 3,662 parents; 0.943 for full-suite cross-binding), beating problem-text similarity (0.625; 0.499 swapped-program control) and lifting the empirical target pass-rate baseline from 0.771 to 0.786 (0.820 across all parents).

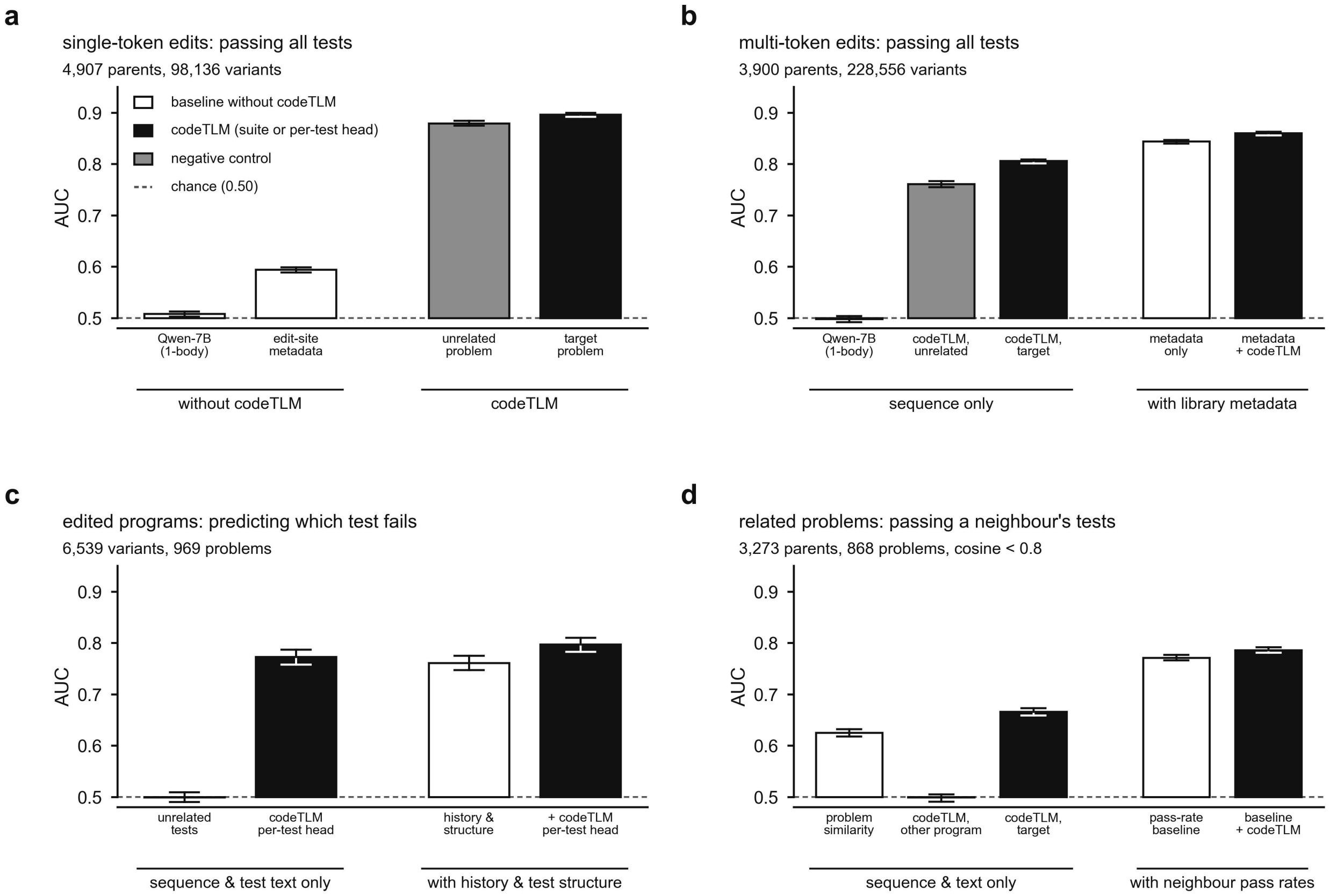

**Figure 8 | Held-out mutational tolerance on single- and multi-token edits, per-test failure localization, and neighbor cross-reactivity.** Held-out mutational tolerance, per-test failure localization, and neighbor cross-reactivity on split v2 (mean ROC AUC with 95% bootstrap intervals; dashed lines = 0.50 chance; white bars = non-codeTLM baselines, grey bars = negative controls, black bars = codeTLM or baseline + codeTLM; **Table S5**). (**a**) Single-token DMS survival (passing all tests versus failing $\geq 1$ test across 98,136 variants of 4,907 held-out parents, 1,150 problems): Qwen-7B (1-body) LLM log-likelihood ratio (0.508), edit-site metadata baseline (0.594), codeTLM scored with an unrelated problem control (0.879), and locked codeTLM Global Pair Head without retraining on the target problem (0.896). (**b**) Multi-token combinatorial library survival pooled across 2 to 24+ edits (228,556 variants of 3,900 held-out parents, 1,098 problems; edit-count-matched AUROC = 0.665 in **Table S2B**): sequence-only Qwen-7B (1-body) (0.498), codeTLM on an unrelated problem (0.761), and codeTLM on the target problem (0.806); and with library metadata alone (0.844) versus metadata + codeTLM (0.860). (**c**) Predicting which individual test case fails on edited partial-binder programs (6,539 held-out variants across 969 problems): sequence-and-test-text only on unrelated tests (0.499) versus the codeTLM per-test head (0.773); and parent failure history + test structure baseline (0.761) versus + codeTLM per-test head (0.797). (**d**) Neighbor cross-reactivity (predicting whether a reference binder passes tests on a distinct problem with cosine $< 0.80$; 3,273 held-out parents across 868 problems): sequence-and-text only problem similarity (0.625), codeTLM with another parent's program control (0.499), and codeTLM on the target pair (0.666); and empirical neighbor pass-rate baseline (0.771) versus baseline + codeTLM (0.786).

### 2.9 Target-conditioned generative synthesis with a cross-attention decoder

Finally, we tested whether verified problem-program pairs alone can train a compact target-conditioned generator from random decoder initialization without web-scale decoder pretraining, mirroring the cross-attentive SMILES decoder of dtSFM[4] (**Figure 9**, **Figure S8**, **Table 2**, and **Table S6**). Sampling 1,000 programs per problem (temperature 0.8, top-$p$ 0.95) from the 27.6M codeTLM decoder (trained on split v2: 138,771 passing programs across 5,474 problems) across all 1,861 held-out problems (**Figure 9a** and **Table S6I**) yielded 5,779 distinct verified passing programs across 108 unseen problems (pass@1 = 0.53%, pass@1000 = 5.80%). By 5-gram normalized-token shingle Jaccard similarity against the entire training set, 95.1% of synthesized solutions were non-copied (≤90% 5-gram overlap, mostly motif-recombined; **Figure 9a**): 34.9% were novel code (≤60% match), 60.3% recombined algorithmic motifs (60% to 90% match), and only 4.9% were near-copies (>90% match). As a target-conditioning sanity check across 100 held-out problems (100,000 samples), conditioning on the target problem produced 355 verified hits versus 0 hits when conditioned on randomly paired unrelated problems (**Figure 9a**). Across five nested whole-cluster problem rungs of split v3 (378 to 6,222 verified problems; 1.28M to 21.75M tokens) evaluated on stratified unseen set E (460 problems across easy, medium, hard, and unsolved strata; **Table S6A** and **Table S7**), equal-weighted pass@100 scaled 65-fold without saturation from 0.13% at 378 problems to 8.43% at 6,222 problems (mean ± 1 s.d. across three seeds 8.36% to 8.51%, ~±2 percentage points problem-level bootstrap uncertainty over E; +1.81 points per token doubling, with local rung-to-rung log-log slopes of 1.28, 2.31, 0.84, and 1.73; **Figure 9b**), and rose across decoder sizes at 6,222 problems from 3.28% (7.5M) to 8.43% (27.6M) and 9.28% (92M; **Figure S8c**). At this proof-of-concept scale (**Figure S8a** and **Table S6B**), hits on E came from ~50 solved unseen easy (17.6% pass@16) and medium (1.2%) problems while failing on hard and unsolved strata (0.0%, vs. 98.0%, 47.3%, 7.0%, and 0.4% for matched-sampler Qwen-7B, and 97.0%–98.0%, 94.2%–95.8%, 87.5%–89.2%, and 55.0%–59.2% for Claude Sonnet 5.5 and Opus 5.5).

Comparing population-weighted pass@16 on E against training compute (6ND FLOPs) and inference speed clarifies the complementary thermodynamic niches of compact target-conditioned decoders and foundation generators (**Figure 9c, d**, **Figure S8b, d**, and **Tables S6C-H**). Training the randomly initialized 27.6M decoder weights required $2.1 \times 10^{15}$ to $3.6 \times 10^{16}$ FLOPs (reaching 2.19% population-weighted pass@16 at full data, and 2.56% at $1.2 \times 10^{17}$ FLOPs for 92M; counting decoder optimization only, excluding frozen Qwen-7B pretraining and the 618.8 GPU-h spent generating repertoire training candidates from seven pretrained LLMs, so the decoder acts as verifier-filtered distillation above frozen Qwen-7B features), sitting $10^6$- to $10^7$-fold below Qwen2.5-Coder 1.5B, 7B, and 32B pretraining ($5.1 \times 10^{22}$ to $1.1 \times 10^{24}$ FLOPs at 5.5T external report tokens[12]; 12.9%, 24.6%, and 33.3% pass@16 on 1,861-problem table runs, and 22.5% for matched Qwen-7B on E) and undisclosed frontier runs (78.3% Sonnet 5.5, 79.2% Opus 5.5; **Figure 9c** and **Figure S8d**). At inference (**Figure 9d**, **Figure S8b**, and **Table S6E**), generating one candidate takes 0.0044 GPU-s with the 27.6M codeTLM decoder versus 0.553 GPU-s with matched Qwen-7B under standard Hugging Face generate (126 codeTLM samples per Qwen-7B sample): per distinct problem, Qwen-7B reaches higher coverage at matched or large budgets (15.3% pass@4 at 2.21 GPU-s and 31.4% pass@100 at 55.3 GPU-s vs. 6.62% pass@1000 at 4.37 GPU-s for codeTLM; **Figure S8b**), whereas in total verified solutions generated per GPU-second on E the codeTLM decoder delivers 8.9-fold higher throughput (1.23 vs. 0.139 hits/GPU-s; 0.034 to 0.066 across Qwen 1.5B–32B table runs; **Figure 9d**), paralleling how sequence-native dtSFM decoders rapidly generate target-conditioned candidate libraries ahead of wet-lab assays for hit discovery, lead optimization, and off-target screening[4].

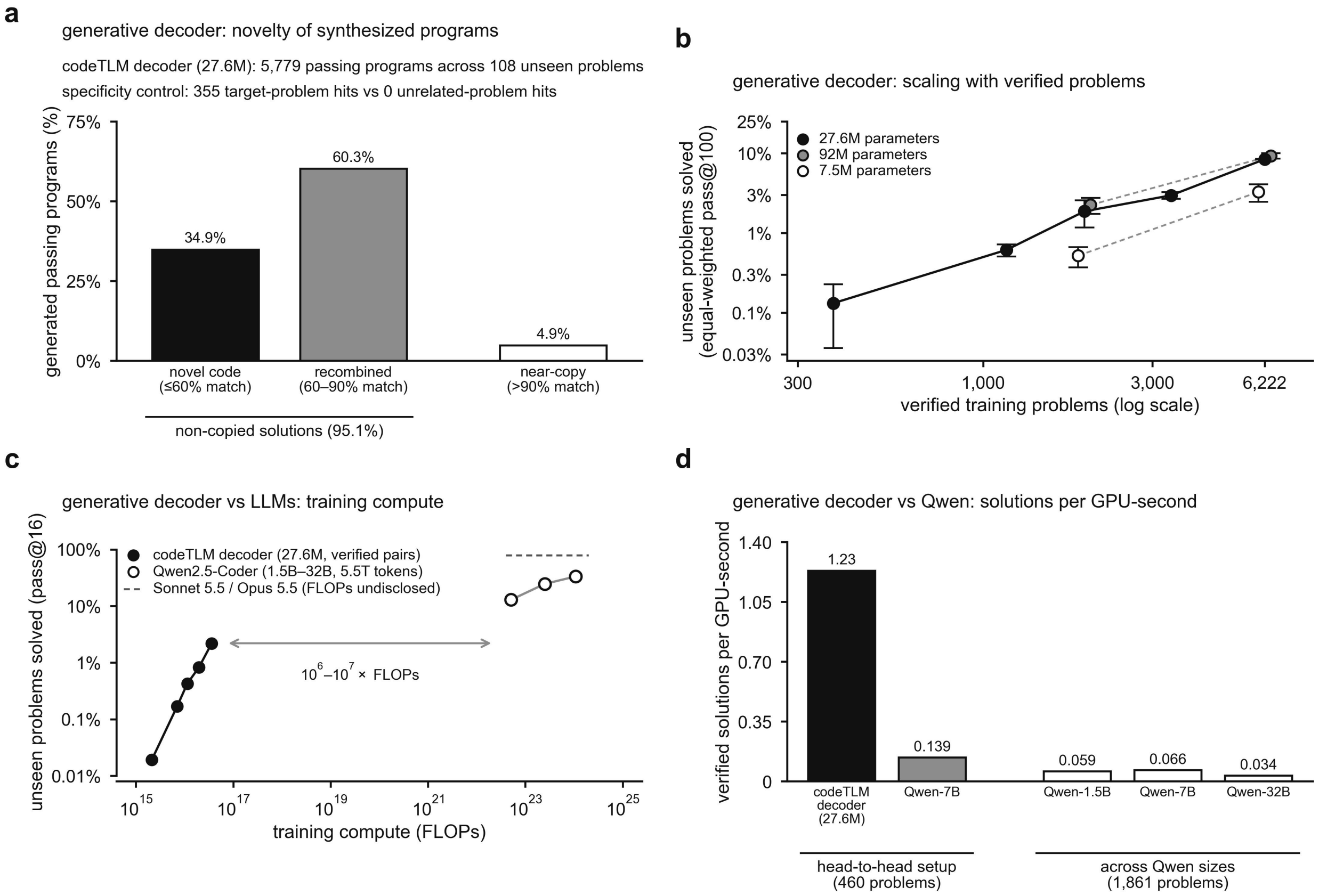

**Figure 9 | Target-conditioned generative synthesis, scaling with verified problems, training compute, and verified solutions per GPU-second.** Generative synthesis, scaling, compute, and throughput of the cross-attention codeTLM decoder (**Figure S8** and **Table S6**). (**a**) Novelty distribution of 5,779 distinct verified passing programs generated by the 27.6M codeTLM decoder (trained on split v2) across 108 solved unseen problems (1,861 held-out problems of split v2, 1,000 samples each, seed 0; pass@1 = 0.53%, pass@1000 = 5.80%; **Table S6I**), binned by 5-gram normalized-token shingle Jaccard similarity to the nearest training program: novel code (≤ 60% match, 34.9%), recombined (60% to 90% match, 60.3%; 95.1% non-copied total), and near-copy (> 90% match, 4.9%). Target-conditioning sanity check on 100 held-out problems (100,000 samples): 355 target-problem hits versus 0 unrelated-problem control hits. (**b**) Scaling of equal-weighted pass@100 across the four strata of unseen evaluation set E (460 problems of split v3; mean ± 1 s.d. over three seeds, log-log axes; **Table S6A**) across nested verified training-problem rungs (378, 1,163, 1,930, 3,387, and 6,222 problems of split v3) for 27.6M parameters (black circles), 92M parameters (grey circles), and 7.5M parameters (open circles). (**c**) Population-weighted pass@16 across training compute (6ND FLOPs; **Tables S6A, C, F, G**) comparing the 27.6M codeTLM decoder data-scaling rungs on E ($2.12 \times 10^{15}$ to $3.61 \times 10^{16}$ FLOPs for the randomly initialized decoder weights; frozen Qwen-7B problem-encoder pretraining and the 618.8 GPU-h repertoire generation from seven pretrained LLMs in **Table 3** excluded) against Qwen2.5-Coder 1.5B, 7B, and 32B pretraining ($5.09 \times 10^{22}$ to $1.08 \times 10^{24}$ FLOPs using 5.5T external report tokens; 1,861-problem table runs plotted, matched Qwen-7B on E = 22.5%) and frontier Sonnet 5.5 (78.3%) / Opus 5.5 (79.2%) on E (dashed line; training FLOPs undisclosed). (**d**) Verified solutions per GPU-second (population-weighted pass@1 divided by GPU-seconds per sample; **Table S6E**) comparing the 27.6M codeTLM decoder (1.23 hits/GPU-s; 0.00437 GPU-s/sample) head-to-head against matched-sampler Qwen-7B on E (0.139 hits/GPU-s; 0.553 GPU-s/sample under Hugging Face generate; 460 problems), alongside Qwen 1.5B (0.059), 7B (0.066), and 32B (0.034) across the 1,861-problem table runs.

## 3 Discussion

Our results provide an end-to-end empirical test of computational thermodynamics in executable code[2]: converting a pretrained one-body code LLM into a problem-specific two-body codeTLM requires only 6.3M trainable parameters (<0.1% of the frozen 7.6B backbone) and seconds of optimization per seed, provided training supplies verifier-certified positives and same-problem failing competitors inside a competitive partition function (**Figures 3 and 4**). Removing either external verifier labels or same-problem failing negatives collapses lineage-matched discrimination toward the untrained encoder, and training unverified-label paired objectives (CLIP-like, CLM-like, JEPA-like, and EBT-like) actively degrades specificity below the frozen Qwen2.5-Coder-7B representation (**Figure 4a, b**). Equally instructive for benchmark design, evaluating local within-problem discrimination alongside global cross-problem target deconvolution (**Figure 4c, d** and **Figure S4**) shows how verifier-supervised 1-body program features (program-only head) can match full codeTLM on local within-pool defect rejection while possessing zero target specificity globally (0.0% R@1; 50.0% decoy deconvolution), whereas two-body problem conditioning adds both target-specific local discrimination and cross-problem selectivity. Across scaling axes (**Figure 5**), accuracy saturates once each problem's equivalence basin is represented by roughly four passing programs and does not improve from the mid-scale 7B frozen encoder to 32B under matched relative depth and steps. Together, these controlled ablations reinforce the core design principles established across immune and drug-target SFMs[3,4,34], where experimental binding verification, same-antigen negative panning, proteome-wide target deconvolution, and novel target diversity likewise outweigh redundant clonal depth or scaling frozen PLM backbones beyond mid-sized 650M-parameter ESM-2[18].

In deployment, the lightweight two-body heads of codeTLM do not replace executable verifiers or frontier reasoning models, but reorganize the economics of multi-stage verification and code editing (**Figures 6 to 8**). Operating in 0.019 GPU-s per program without code execution, codeTLM avoids the consensus failure mode of execution agreement when generator LLMs share systematic bugs (**Figure 6d**), compounds enrichment multiplicatively to 24-fold when intersected with two public visible example tests (**Figure 7b**), and prunes 43% of candidate calls before frontier reasoning judges (Sonnet 5.5, Opus 5.5, and Fable 5.2) without accuracy loss (and 71% within ~2 percentage points) by filtering fluent decoy hallucinations (**Figure 7c, d**). Moreover, reusing the exact same Global Pair Head weights without task-specific retraining recovers a smooth local mutational landscape over 98,136 held-out single-token edits (AUROC 0.896) and 228,556 combinatorial multi-token edits (0.806 pooled; 0.665 edit-count-matched) where Qwen-7B LLM 1-body log-likelihood ratios sit at 0.50 random chance, while the dedicated Per-Test Head localizes which specific test case an edit breaks directly from program and test text (0.773 alone, 0.797 with history and structure; **Figure 8**). This multi-tier architecture parallels small-molecule virtual screening and generative design performed with dtSFM[4], where millisecond sequence-native SFM screening is used ahead of computationally expensive 3D co-folding verifiers (AlphaFold 3, Boltz-2)[42,43] and wet-lab assays.

Our TLM generative decoder experiments establish an initial proof of concept for target-conditioned code synthesis and motivate a falsifiable scaling hypothesis from computational thermodynamics (**Figure 9** and **Figure S8**). Trained from random initialization on 6,222 split v3 problems (153,551 verified passing programs; $3.6 \times 10^{16}$ FLOPs), the 27.6M codeTLM decoder generates 95.1% non-copied solutions (≤90% 5-gram match; 34.9% ≤60%) with zero hits on unrelated-problem sanity controls, delivers 8.9-fold more verified passing solutions per GPU-second than matched Qwen-7B (1.23 versus 0.139 hits/GPU-s), and climbs steeply across 4.0 doublings of verified problems without signs of saturation (0.13% to 8.43% equal-weighted pass@100; **Figure 9a, b, d**). At this proof-of-concept scale, hits remain concentrated on ~50 unseen easy (17.6% pass@16) and medium (1.2%) problems, with 0.0% on hard and unsolved strata where broad algorithmic priors give Qwen-7B (7.0% and 0.4%) and frontier Sonnet 5.5 and Opus 5.5 (87.5% to 89.2% and 55.0% to 59.2%) a decisive advantage (**Figure S8a**), whereas on targets anchored in verified binding tables, compact TLM and SFM decoders[3,4] generate candidate libraries at high throughput ahead of downstream test execution or wet-lab assays for discovery, optimization, and off-target screening. While five data rungs spanning 378 to 6,222 problems are too preliminary to claim an asymptotic power law, projecting the empirical trajectory (**Figure 9b, c**) under both bounded log-odds and direct log-log ($R^2 = 0.991$ vs. problems; 0.995 vs. FLOPs) curves yields an immediately testable next-rung prediction of ~20% to 24% equal-weighted pass@100 on E at ~12,500 verified training problems, indicates that matching Qwen2.5-Coder-7B (22.5% population-weighted pass@16) would require ~$2.5 \times 10^4$ diverse problems (~$6.5 \times 10^5$ verified pairs), and projects that approaching frontier solve rates (~78% to 85%) would require ~$5 \times 10^4$ to $1.2 \times 10^5$ diverse training problems (1M to 3M verified pairs; ~$3 \times 10^{18}$ to $2.5 \times 10^{19}$ FLOPs if decoder capacity is co-scaled to 300M to 1B parameters). Pretraining large open-source LLMs requires ~$3 \times 10^6$ to $30 \times 10^6$ GPU-hours (DeepSeek-V3 and Llama 3.1 405B)[5,6], and recent proprietary frontier LLMs require an estimated $1 \times 10^8$ GPU-hours (~$10^{27}$ FLOPs for GPT-6)[7,8]; by contrast, coupling an existing frozen LLM with 1M to 3M verified pairs curated across ~100,000 problems and training a co-scaled codeTLM requires an incremental budget of $5 \times 10^4$ GPU-hours end-to-end including data generation, verification, and training. Computational thermodynamics explains why this hybrid LLM-plus-TLM division of labor is plausible: because the frozen one-body encoder already supplies linguistic and syntactic representations, every training FLOP of the TLM is spent exclusively on verified functional satisfaction rather than modeling noisy internet text.

Just as prospective wet-lab validation across novel targets represents the essential next step beyond in silico benchmarking for dtSFM[4], we emphasize that codeTLM is a proof of concept designed to motivate community-scale expansion. Our experiments here are bounded by self-contained standard-I/O Python problems, finite strengthened test suites carrying a residual 0.7% to 1.3% false-pass ceiling (**Table S1**), the upfront verification cost of building the binding table (1,954.8 GPU-h versus 99.8 GPU-h for all codeTLM workflows; **Figure 2e**), the fact that public competitive-programming problems (APPS, CodeContests, and TACO) may appear in the pretraining corpora of frozen Qwen-7B, the seven repertoire generators, and Claude (so 'held-out' and 'unseen' refer strictly to the trained codeTLM modules), and the decoder's reliance on repertoire solutions proposed by pretrained LLMs above frozen Qwen-7B features. Comparing or combining lightweight frozen-backbone TLM heads with full-backbone supervised or reinforcement post-training (such as SFT or RLVR) on the same verified pairs is a possible follow-up, although full-backbone post-training modifies the one-body proposal landscape rather than isolating two-body selection and incurs substantially higher compute costs. Crucially, however, all 91.1 million single-token and combinatorial minimal-pair code variants and their per-test execution verdicts were generated de novo in this study, providing a pretraining-contamination-free community benchmark for probing semantic sensitivity and partial-credit verification across code models, judges, and repair agents. More broadly, constructing such semantic mutational tables is straightforward in any domain equipped with an automated or experimental verifier. Testing the $10^5$-problem, million-pair scaling hypothesis is therefore immediately actionable through synthetic and repository-mined problem generation, mutation-guided combinatorial expansion, and closed-loop active learning (**Supplementary File S2**). To teach researchers how to generate mutational binding tables and train two-body TLMs on any verifiable data modality, we provide a “Build Your Own TLM Prompt”, a five-step blueprint (**Section 4.10** and **Supplementary File S2**) whose extension from single-file Python suites to repository-scale software patches, compiler optimizations, SQL queries, and formal proof assistants such as Lean unites verifiable computation and high-throughput molecular engineering under a single computational thermodynamics discipline[2–4].

# 4 Methods

## 4.1 Corpus curation, execution sandbox, test strengthening, and verifier adjudication

**Source datasets and inclusion funnel.** Problems were assembled from three public competitive-programming repositories pinned by repository commit hash and verified by file size and SHA-256 checksum prior to extraction: CodeContests[11] (deepmind/code_contests, revision 802411c3, CC-BY-4.0; 13,610 records), TACO[36] (BAAI/TACO, revision d593ed0a, Apache-2.0; 26,443 records), and APPS[35] (codeparrot/apps, revision 21e74ddf, MIT; 10,000 records), totaling 50,053 raw records across 53 files (11.44 GB; **Figure S1a**). Every record was evaluated against six deterministic inclusion criteria and retained only if no exclusion flag fired: (i) standard input-output execution only (excluding file-I/O records and function-call or starter-code records; 9,403 excluded); (ii) at least three usable input-output test pairs after dropping non-string pairs or inputs exceeding 200,000 characters and capping each suite at 40 original tests and 2,000,000 total characters (public tests ordered before private and generated tests; 13,754 excluded); (iii) non-empty problem text (0 excluded); (iv) absence of interactive judge keywords (331 excluded); (v) absence of 26 non-unique-output or special-judge phrases such as 'print any' or 'in any order' (8,068 excluded); and (vi) absence of floating-point tokens in expected outputs (2,344 excluded). Per-test wall-clock time limits $t_l$ were clamped to [1.0, 4.0] s (defaulting to 4.0 s when absent or zero), and up to five Python 3 reference solutions of at most 20,000 characters were retained per problem, leaving 25,130 included problems (17,466 carrying a Python 3 reference). Near-duplicate problems were removed by lowercasing problem text, stripping LaTeX formatting, hashing word 5-grams with 8-byte BLAKE2b shingles (candidate pairs identified via 128-permutation MinHash in 16 bands of 8 rows and verified by exact Jaccard similarity), and clustering connected components at Jaccard similarity ≥ 0.80; keeping one canonical problem per component (prioritizing presence of a Python 3 reference, larger test count, and source order CodeContests, TACO, APPS) removed 12,922 duplicates and retained 12,208 problems (8,373 CodeContests, 3,834 TACO, 1 APPS; 8,653 with a reference program).

**Execution sandbox, verdict classification, and assay controls.** All candidate and reference executions ran inside isolated Linux bubblewrap (bwrap) worker processes (280 workers per 288-CPU node; 250 for fresh-input adjudication) with unshared user, PID, network, IPC, and UTS namespaces, read-only system mounts (/usr, /lib, /lib64, /bin, /sbin, /etc, /user-environment), no access to project or home filesystems, purged tmpfs scratch mounts (/tmp at 256 MiB, /sbx/work at 64 MiB), cleared environment variables, and isolated Python 3.12.12 (-I). Each test case executed in a forked child process with closed file descriptors (3 to 4,095), recursion limit 1,000, process limit RLIMIT_NPROC = 64, virtual address-space limit RLIMIT_AS = 2 GiB, output file limit RLIMIT_FSIZE = 10 MB, CPU limit RLIMIT_CPU = floor($t_l$) + 1 s, and wall-clock limit $t_l$ enforced via pidfd_open and SIGKILL. Every program was evaluated on every test case without short-circuiting to record a full verdict string $v$ over the alphabet {p, w, r, t, f}: compilation failure via compile(code, 'p.py', 'exec') assigned runtime error (r) across all tests; wall-clock expiry assigned timeout (t); non-zero exit status or uncaught exception assigned runtime error (r); and normal termination assigned pass (p) if and only if whitespace-split output tokens matched expected output tokens exactly, and wrong output (w) otherwise (f marked worker-timeout restarts). Across the study, a binder is a program passing every test (set($v$) = {p}). In binding-table characterization, mutational scans, combinatorial libraries, and target-deconvolution stratification, failing programs are subdivided into partial binders (passing at least one test and failing at least one) and strict non-binders (passing zero tests, p not in $v$), whereas pair-ranker counter-selection and binary edit-survival evaluation group all non-passing programs (failing at least one test) as the negative class. Running positive, determinism, token-shuffled negative, and point-mutant controls on all 8,653 reference-bearing problems (where 20.5% of scraped reference scripts failed due to legacy Python 2 syntax, non-unique valid outputs, or clamped 1 to 4 s limits) excluded 1,692 problems (1,542 with no passing Python 3 reference, 10 nondeterministic, 435 exhibiting multiple distinct failing reference outputs indicative of non-unique valid answers, with overlap), preventing uncertified reference failures from entering certified training pools and leaving 6,961 certified problems plus 3,555 uncertified reference-free problems (10,516 total). Re-testing deduplicated problems that had carried only special-judge or float-output hints and possessed at least two references recovered 549 additional problems where all references passed deterministically and agreed on every test, yielding the final corpus of 11,065 problems (7,510 pre-certified by reference programs and 3,555 reference-free, of which 1,351 were later certified by passing generated programs; **Figure 2a** and **Table S1**).

**Automated test-suite strengthening and fresh-input false-pass adjudication.** Following input-perturbation test amplification (EvalPlus)[39], to lower test-suite false-pass rates on the 7,510 certified problems, up to 60 candidate inputs per problem were generated from existing inputs (length ≤ 20,000 characters containing at least two integer tokens) by uniformly applying one of three perturbations: shifting a non-initial integer by {−3, −2, −1, +1, +2, +3}, swapping two integers on the same line, or setting a non-initial integer to the maximum non-initial integer in the input. Each candidate input was executed across all passing reference solutions; inputs on which all passing references terminated normally within $t_l$ with identical non-empty outputs were appended (up to 20 new tests per problem), adding 122,148 strengthened tests (mean 46.27 tests per problem across all 11,065 problems) and categorising problems into seven test-source strata (generated, public, public and private, and unlabelled, with or without strengthening; **Table S1**). Adapting mutation-adequacy analysis[37,38] to measure the false-pass error rate of each stratum (**Figure 2a** and **Table S1**), up to 6,000 passing declared-break operator variants per stratum (created by constant ±1 shifts, comparison flips, arithmetic or boolean operator swaps, or line deletions on reference binders) were evaluated alongside their parent binder on up to 20 fresh perturbed inputs absent from the test suite. A passing variant was adjudicated as non-equivalent (a false pass) if, on any fresh input where the parent exited normally, the variant crashed, timed out, or produced different output tokens; the estimated suite error for stratum $s$ was computed as:

$$\hat{e}_s = \frac{N_{\text{pass},s}}{N_{\text{break},s}} \times \frac{n_{\text{ne},s}}{n_{\text{ne},s} + n_{\text{eq},s}} \tag{1}$$

where $N_{\text{break,s}}$ and $N_{\text{pass,s}}$ denote total and suite-passing declared-break variants in stratum $s$, and $n_{\text{ne,s}}$ and $n_{\text{eq,s}}$ denote variants adjudicated as non-equivalent and equivalent on usable fresh inputs (with Wilson 95% score intervals on the adjudicated false-pass fraction; in the generated stratum, container audit replay yielded 425 non-equivalent of 3,658 adjudicated variants, 11.6%, superseding 422, 11.5% in the initial run due to three boundary timeout verdicts; **Table S1**).

## 4.2 Candidate repertoire generation and clonotype clustering

Across all 11,065 problems, candidate programs were sampled from seven open-weight code LLMs spanning three base models (Qwen/Qwen2.5-Coder-1.5B, Qwen/Qwen2.5-Coder-7B, and Qwen/Qwen2.5-Coder-32B) and four instruction-tuned chat models (deepseek-ai/deepseek-coder-6.7b-instruct, ibm-

granite/granite-8b-code-instruct-4k, microsoft/phi-4, and 01-ai/Yi-Coder-9B-Chat). Inference used Hugging Face transformers AutoModelForCausalLM.generate in bfloat16 precision with scaled dot-product attention (sdpa), problem text truncated at 1,500 lineage-tokenizer tokens, nucleus sampling top_p = 0.95, max_new_tokens = 1,024 (inheriting model-default top_k and repetition_penalty), and 16 draws per model per problem: 8 draws at temperature 0.6 (draw indices 0 to 7) and 8 draws at temperature 1.0 (draw indices 8 to 15), yielding 112 candidate programs per problem and 1,239,280 programs overall (385.7 million generated tokens, mean 311.3 per program). Base models were prompted with '# Problem\n{problem}\n\n# Solution in Python 3 (reads standard input, writes standard output) \n```python\n' and stopped at closing backticks or EOS; chat models received '{problem}\n\nWrite a Python 3 program that reads from standard input and writes to standard output. Reply with the code in a single ```python block.' formatted via each tokenizer's default chat template and extracted from the first fenced code block. Every candidate was verified across its full strengthened test suite without short-circuiting. Program clonotypes within each problem were defined at three structural abstraction levels (**Figure S1b**): raw lexical tokens, normalized identifiers (replacing non-keyword, non-builtin identifiers with a single symbol N), and breadth-first abstract syntax tree (AST) node-type sequences from ast.walk(ast.parse(code)) (falling back to normalized identifiers for the 39,035 unparseable programs). At each level, programs were represented as sets of 3-gram shingles and grouped by greedy leader clustering at Jaccard thresholds {0.50, 0.70, 0.80}. Ordering binder clonotypes at raw-token Jaccard 0.80 by cluster size and keeping up to five clonotype leaders per problem yielded the 30,294 reference binders across 7,028 problems.

### 4.3 Single-token deep mutational scanning and DMS-guided combinatorial library

For exhaustive single-token deep mutational scanning (**Figure 2b** and **Figure S2a-c**), frozen Qwen2.5-Coder-7B (bfloat16, sdpa, max_length = 4,096) executed a single forward pass per reference binder over the base-model prompt prefix plus program code across all 30,294 reference binders (4,969,097 non-whitespace Qwen-tokenizer program positions; mean 164.0 sites per binder). At each token position $i$, the top 80 replacement token IDs ranked by predictive logit at position $i - 1$ were filtered to exclude the wild-type token and whitespace-only tokens, prepended with the wild-type leading whitespace, and tested for syntactic compilability via compile(code, 'v.py', 'exec'), retaining up to 20 highest-logit compilable substitutions per site (78,184,337 single-token variants in total, each verified on the full strengthened test suite). Positions with fewer than 5 compilable alternatives (797,659 sites) were marked unclassified; across the 4,171,438 classified sites with $n \geq 5$ alternatives of which $m$ passed every test alone, positions were classified deterministically as **essential** ($m = 0$; subdivided into 1,369,490 dead essential sites where no substitution passed any test and 1,096,000 sites where at least one substitution passed $\geq 1$ test), **mutable interface** ($0 < m < n$; 885,074 sites, median 23 per binder), or **neutral** ($m = n$; 820,874 sites). From these site maps, we constructed a combinatorial multi-token library across the 30,248 reference binders possessing at least two mutable interface positions, spanning edit-distance rungs $k$ in {2, 3, 4, 6, 8, 12, 16, 24} with $k \leq |I|$ plus full-interface mutagenesis $k = |I|$ (**Figure 2c** and **Figure S2d**). Four library arms were evaluated: (A) *DMS-guided combinatorial* on all 30,248 parents ($k$ mutable interface sites drawn without replacement, each substituted uniformly with an alternative that passed every test alone; 9,914,984 variants); and three control arms on a 10% hash-selected subset of 3,040 control parents: (B) *same positions, any substitution* ($k$ mutable interface sites with any compilable DMS alternative; 1,037,236 variants), (C) *random positions* ($k$ sites drawn from all program positions carrying alternatives, any alternative; 1,037,248 variants), and (D) *DMS-guided plus one lethal substitution* ($k - 1$ tolerated interface edits plus one substitution at an essential site; 934,100 variants). Following initial sampling (20 variants per parent for $k \leq 4$, 40 for $k \leq 8$, 80 for $k \geq 12$, and 10 at full interface; 12,123,198 variants), two targeted top-up stages added 347,355 and 453,015 variants in extreme edit-distance cells so the pooled minority-class share (passing versus failing) reached at least 29.9% at every edit distance (12,923,568 total combinatorial variants).

### 4.4 Cluster-disjoint data splits: split v2 and split v3

**Problem similarity clustering and split v2 (ranker, ablation, screening, and tolerance workflows).** To prevent semantic or functional target leakage across splits (**Figure 2d** and **Figure S3**), every problem text (truncated at 1,024 tokens, without prompt templates) was embedded with frozen Qwen/Qwen2.5-Coder-7B (AutoModel, bfloat16, sdpa) at hidden_states[14] (layer 14 of 28 blocks, locked prior to the layer-selection sweep used for the trainable heads), mean-pooled across tokens excluding the initial token ($m_0 = 0$), standardized per dimension across all 11,065 problems, and L2-normalized to unit vectors $\hat{e}_i$. In parallel, word 3-gram shingle Jaccard similarities $J_3(i, j)$ were computed via CRC32 hashing into $2^{18}$ buckets. Two problems were linked if $\cos(\hat{e}_i, \hat{e}_j) \geq \tau$ or $J_3(i, j) \geq 0.30$; sweeping $\tau$ from 0.95 down to 0.60 selected the tightest threshold whose largest connected component held at most 5% of the corpus, locking $\tau = 0.70$ (8,602 clusters, largest cluster 310 problems, 2.8%). Whole clusters were shuffled (seed 20261125; training seeds 0, 1, 2 never alter the split) and assigned to the held-out set up to 20% of the corpus (2,213 problems in 1,616 clusters initially). Next, all 30,294 reference binders were executed against the full test suites of their 20 nearest neighbor problems (ranked by layer-14 problem cosine) and 20 random problems, identifying 2,089 ordered cross-passing problem pairs (**Figure 2d** and **Figure S3c**). Every held-out problem participating in any cross-split passing pair was transferred with its entire connected cluster into the training set until zero functional cross-passing pairs remained across the split (moving 352 problems in 21 clusters), defining **split v2** (SHA-256 2f15ecc7...ee96): 1,861 held-out problems (1,150 possessing at least one verified binder) and 9,204 training problems. Independent embedding verification with BAAI/bge-base-en-v1.5 (CLS token, 512 tokens; **Figure S3b**) confirmed that only 1.61% of held-out problems had a training neighbor at BGE cosine $\geq 0.90$ (0.54% at $\geq 0.92$). Within training problems of split v2, 10% of candidate programs were withheld by deterministic hash (BLAKE2b-4('holdprog|' + key) mod 10 = 0) for in-distribution monitoring; the 5,808 training problems retaining at least one non-withheld binder (of 5,878 before withholding; 132,162 training binders and 460,014 training failing programs) form the trainable ranker corpus of **Figures 3 to 8**.

**Stratified evaluation set E and split v3 (generative decoder scaling workflows).** To evaluate de novo program synthesis across controlled target difficulty while maximizing verified training pairs for generative scaling (**Figure 9b-d** and **Figure S8a-c**), problems were stratified by the count $k$ of verified binders among their 112 open-LLM repertoire candidates: easy ($k > 40$), medium ($14 \leq k \leq 40$), hard ($1 \leq k \leq 13$), and unsolved ($k = 0$; because the 112-program pool includes Qwen2.5-Coder 1.5B, 7B, and 32B, Qwen-7B's per-stratum solve rates partly reflect stratum construction, whereas Claude models and the randomly initialized codeTLM decoder are out-of-pool). Visiting held-out clusters of split v2 in deterministic hash order (BLAKE2b-4('p8E|' + cluster)) and adding whole clusters provided no stratum exceeded 120 problems until every stratum reached at least 100 problems produced the frozen evaluation set E = 460 problems across 383 clusters (100 easy, 120 medium, 120 hard, 120 unsolved; every problem in E is held out in split v2 with zero cluster overlap with training). Assigning all remaining 10,605 problems to the training role defined split v3 (SHA-256 505aa77a...3737). Holding out 5% of training clusters for decoder validation (BLAKE2b-4('p7val|' + cluster) mod 20 = 0; 7,164 validation programs) and filtering passing programs to at most 512 byte-level BPE tokens yielded 6,222 verified training problems (153,551 passing programs, 21,750,629 tokens), subsampled by cluster hash into nested rungs of 378, 1,163, 1,930, 3,387, and 6,222 problems. Population-weighted metrics on E weight the four strata by their exact prevalence across all 1,861 held-out problems of split v2 (easy 206/1,861 = 0.1107, medium 367/1,861 = 0.1972, hard 577/1,861 = 0.3100, unsolved 711/1,861 = 0.3821), whereas equal-weighted metrics assign 0.25 to each stratum (**Table S7**).

## 4.5 Frozen encoder features, one-body baselines, and two-body Global Pair Head and ablations

**Frozen layer-18 pooling and Qwen-7B (1-body) reference baselines.** Every module of codeTLM reads representations from frozen Qwen/Qwen2.5-Coder-7B (7,615,616,512 parameters by bfloat16 file byte-size divided by two; hidden size $D = 3{,}584$ across 28 transformer blocks). Problem texts, candidate programs, mutated variants, and single test cases ('input:\n' + input[:6000] + '\noutput:\n' + output[:2000]) were tokenized independently without prompts or chat templates, right-truncated at 1,024 tokens, and passed through the frozen model in bfloat16 precision. Selecting hidden_states[18] (the output of the 18th transformer block, relative depth 18/28 = 0.643, before the final RMSNorm; selected on an inner training split) and casting to float32, sequence vectors were computed by mean-pooling over real tokens while excluding the initial token ($m_0 = 0$, which absorbs disproportionate attention sink norm):

$$\boldsymbol{v} = \frac{\sum_{t=1}^{L-1} m_t h_t^{(18)}}{\max\left(\sum_{t=1}^{L-1} m_t, 1\right)} \tag{2}$$

Untrained **Qwen-7B (1-body)** autoregressive baselines were computed from AutoModelForCausalLM (Qwen/Qwen2.5-Coder-7B, float32 log-softmax over final-norm logits) for candidate program $p = (c_1, ..., c_n)$ of problem $A$ (both truncated at 1,024 tokens, separated by a single newline token $\nu$, or conditioned on the end-of-text token $e$ alone):

$$\mathrm{LLR}(p \mid A) = \sum_{j=1}^{n} [\log P_\theta(c_j \mid s_A, \nu, c_{<j}) - \log P_\theta(c_j \mid e, c_{<j})] \tag{3}$$

alongside conditional log-likelihood alone and length-normalized per-token conditional log-likelihood (**Table S2B**). The untrained **frozen Qwen-7B** cosine reference standardized problem and program layer-18 vectors separately using training-split means and standard deviations ($\sigma + 10^{-6}$) and took their L2-normalized inner product (0 trainable parameters).

**Global Pair Head architecture and symmetric macrostate InfoNCE objective.** The Global Pair Head comprises two independent two-layer projection towers $f_q$ (problem) and $f_p$ (program). Each tower standardizes its 3,584-dimensional input using registered training-set buffers ($\mu$, $\sigma + 10^{-6}$; computed over 5,808 trainable problems in the full and ablation heads and 5,878 binder-bearing training problems in the cross-problem retrieval diagnostic heads) and applies Linear(3584, 768) → GELU → Dropout(0.1) → Linear(768, 512) followed by L2 normalization onto the unit hypersphere $S^{511}$ (3,147,008 parameters per tower; 6,294,016 logged pair parameters, plus 1 learned log-temperature scalar $\theta = \ln \tau$ initialized at ln 0.07 with $\tau = \max(e^\theta, 0.01)$, totaling 6,294,017 trainable parameters; learned $\tau$ converged to 0.0667 across seeds). Pairwise similarity is $s_{ik} = \langle q_i, a_k \rangle / \tau$. Training batches packed up to $B = 128$ problems drawn from 128 distinct clusters (43 batches per epoch). In the full codeTLM model (**Figures 4, 6, 7, and 8**), each batch problem $i$ sampled up to 4 verified passing programs and up to 4 surviving mutational variants as its positive equivalence basin $P_i$, plus up to 16 same-problem failing programs and up to 16 killed mutational variants as hard negatives (up to 40 candidates per problem; cross-problem diagnostic heads in **Figure 3a-c** and scaling-grid heads in **Figure 5** used up to 4 passing and 16 failing repertoire programs without mutational variants). Candidates belonging to any other batch problem $j \neq i$ sharing a known cross-passing program pair with $i$ (the 2,089 pairs from the neighbor-problem assay) were masked out via $M_i$ ($H_{c(k)}$ in the reverse direction) rather than penalized as false negatives. The symmetric macrostate InfoNCE loss averaged problem-to-program basin log-likelihood and program-to-problem anchor cross-entropy across all positive candidates $A$:

$$L = \frac{1}{2} \left( -\frac{1}{B_n} \sum_{i=1}^{B_n} \left[ \log \sum_{k \in P_i} e^{s_{ik}} - \log \sum_{k \notin M_i} e^{s_{ik}} \right] - \frac{1}{|A|} \sum_{k \in A} \log \frac{e^{s_{c(k),k}}}{\sum_{j \notin H_{c(k)}} e^{s_{jk}}} \right) \tag{4}$$

**Optimization, component ablations, alternative objectives, and evaluation metrics.** All pair heads were trained in float32 with AdamW (peak learning rate $5 \times 10^{-4}$, weight decay 0.01, $\beta = (0.9, 0.999)$) on a 10-epoch (430-step) cosine schedule with 5% linear warm-up (21.5 steps) across seeds 0, 1, and 2, and evaluated at locked primary epoch 3 (step 129; sensitivity checks at epochs 5 and 10 in **Table S2B**). Holding features, batch partitions, and optimizer steps fixed, single-component deletions modified exactly one specification relative to full codeTLM (**Figure 4**): *pointwise head* replaced InfoNCE with class-balanced binary cross-entropy on scaled cosines (6,294,018 trainable parameters including scale and bias); *no failing negatives* omitted same-problem failing programs and killed variants; *one direction* trained only the problem-to-program term; *fixed temperature* froze $\tau = 0.07$; *no basin* restricted positives to 1 passing program and 0 variants; *no verifier labels* sampled 4 random repertoire programs and 4 shuffled-verdict variants as positives; *no certified filter* drew unscreened same-problem programs and variants as negatives; *no variant positives* omitted DMS and library variants; and *program-only head (1-body)* trained a query-blind MLP (3584 → 768 → 1; 2,754,049 parameters) by balanced BCE on candidate verdict alone. Four alternative architectures trained on unverified repertoire pairs: *CLIP-like* (1 random program per problem, symmetric InfoNCE, in-batch negatives only; 6,294,016 parameters), *CLM-like* (CLIP-like plus 16 uncertified same-problem programs as negatives; 6,294,016 parameters), *JEPA-like* (predictor MLP 3584 → 768 → 3584 trained by cosine regression $1 - \cos(g(\tilde{x}_i), \tilde{y}_k)$ with no negatives; 5,509,376 parameters), and *EBT-like* (joint energy MLP 10752 → 768 → 1 on $[\tilde{x}_i; \tilde{y}_k; \tilde{x}_i \odot \tilde{y}_k]$ trained by balanced BCE against 16 uncertified same-problem and 8 random in-batch negatives; 8,259,073 parameters). On the 1,150 held-out problems of split v2, **lineage-matched pass-vs-fail accuracy** averaged Mann-Whitney pairwise accuracy (ties 0.5; defined on 1,135 problems) between binders and wrong-answer-only failing programs (no runtime errors or timeouts) within matched (generator, temperature) groups; cross-problem diagnostic R@1 used 512-problem pools excluding same-cluster and cross-passing pairs (averaged over 5 random pool draws; strict '>' tie-breaking in ablation tables and '≥' on decoys in within-problem and neighbor R@1); and reverse target deconvolution (**Figure S4** and **Table S2C**) evaluated 194,939 held-out program-decoy pairs (177,976 failing all decoy tests, 16,963 passing a subset) by the fraction of pairs where $\text{score}(A, p) > \text{score}(B, p)$.

## 4.6 Ranker scaling laws, virtual screening, filter composition, and frontier LLM-judge cascades

**Scaling grid, encoder-size sweep, and cost accounting.** Nested problem rungs of split v2 (251, 500, 1,000, 2,000, 4,000, and 5,808 trainable problems, accumulated in whole-cluster BLAKE2b-8 order) were crossed with per-problem passing-program caps $K$ in {1, 2, 4, 8, 16} (30 cells, 3 seeds each; **Figure 5a, b** and **Table S3**), trained both at matched optimizer steps (step 129 of a 430-step schedule, primary) and matched training epochs (epoch 3 of a 10-epoch schedule, sensitivity; **Figure S5b**). Three bounded functional forms along problem count $N$, logarithmic $a + b \ln N$, saturating exponential $a - b \exp(-N/c)$, and power-law error $1 - (aN^{-b} + c)$, were evaluated by leave-one-rung-out absolute error across caps (**Figure S5a**), and diversity versus volume was estimated by ordinary least squares over all 90 cell-seed runs via level $3 = a + b \ln V + d \ln N$ (multiplied by $100 \ln 2$ for percentage-point gain per doubling; **Figure S5b**). Germline encoder scaling (**Figure 5c**) extracted mean-pooled representations (excluding token 0) at matched 0.64 relative depth from frozen Qwen2.5-Coder-1.5B (hidden 1,536, layer 18 of 28), 7B (3,584, layer 18 of 28), and 32B (5,120, layer 41 of 64) and trained identical two-tower heads at cap 4. End-to-end cell compute (**Figure S5c**) summed repertoire generation and verification (214.2 billed GPU-s per problem), token feature extraction, and head training.

**Virtual screening, filter composition, and frontier LLM-judge cascades.** For each of the 1,150 solvable held-out problems of split v2, its 112 candidate programs were ordered by deterministic hash (BLAKE2b-4('p5pool|' + key)) to define nested pools of $N$ in {8, 16, 32, 64, 112} programs (**Figure 6** and **Figure S6**). Random-order expected calls $(N + 1)/(c + 1)$ and top-$k$ hit rates $1 - \mathrm{C}(N - c, k)/\mathrm{C}(N, k)$ were computed in closed form for $c$ binders; all other selectors were averaged over 200 shared random tie-breaking draws (headline codeTLM uses seed 0; three-seed means in **Table S4A**). *Visible examples* filtered candidates passing the problem's first two non-strengthened sample tests. *Execution agreement* executed all candidates on those two sample inputs plus the first 10 integer-perturbed inputs (selected from 20 generated inputs to stay within the 3.5 GPU-h execution budget), hashed whitespace-normalized output tuples via 6-byte BLAKE2b (assigning −1 to all-error tuples), and ranked candidates by equivalence-class plurality size. For a top-$q$ pre-screen with pooled true-positive rate TPR, false-positive rate FPR, and positive likelihood ratio $\mathrm{LR}^{+} = \mathrm{TPR} / \mathrm{FPR}$ (at $q = 0.05$: keeping $\text{round}(0.05 \times 112) = 6$ programs yields $\mathrm{LR}^{+} = 4.88$ in **Figure S6b**, while exact fractional quota 5.6 yields 4.90 in **Figure 7b**), expected full-suite runs per verified binder at base prevalence $p$ was projected under constant $\mathrm{LR}^{+}$ as:

$$\text{Calls per verified binder}(p) = 1 + \frac{1 - p}{p \cdot \mathrm{LR}^{+}} \tag{5}$$

Pairwise filter composition (**Figure 7b** and **Figure S7a**) retained candidates passing both top-$q$ filters and compared observed combined LR against the conditional-independence product $\mathrm{LR}_a \cdot \mathrm{LR}_b$. Frontier LLM-judge cascades (**Figure 7c, d**, **Figure S7b-d**, and **Table S4G**) evaluated three models via the Message Batches API (claude-sonnet-5-5, claude-opus-5-5, and claude-fable-5-2; max_tokens = 16,000, pointwise integer 0 to 100 probability prompt without code execution; note claude-haiku-5-5 was never used as a judge) across 300 hash-sampled held-out solvable problems at effort 'low' on all 112 candidates (plus 100 unrelated-problem controls) and at effort 'high' on 16-candidate pools (222 solvable problems; 148,800 total API requests). In codeTLM → judge cascades, candidates outside the codeTLM top $k$ ($k$ in {8, 16, 32, 64}) were assigned sentinel score −2 below all judged candidates without invoking the judge API.

## 4.7 Mutational tolerance readout, per-test failure head, and neighbor cross-reactivity

**Locked-head mutational tolerance readout and edit-metadata baselines.** Mutational survival (**Figure 8a, b** and **Table S5**) was scored without retraining a mutation-specific head by applying the locked Global Pair Head (seed 0 primary; seeds 1 and 2 in **Table S5**; variant-free training control in **Table S2B**) to the frozen layer-18 mean-pooled vector of each mutated program $y_v$ and its parent's problem $x_u$ (or a hash-paired held-out unrelated problem in another cluster as control). Within each held-out parent possessing both surviving (passes every test) and killed (fails ≥1 test) variants, discrimination was measured by average-rank Mann-Whitney AUC across 98,136 single-token DMS variants (4,907 parents across 1,150 problems; 49,066 surviving) and 228,556 combinatorial library variants (3,900 parents across 1,098 problems; 116,985 surviving). Standardized logistic-regression metadata baselines fitted on training-split parents used [log(1 + alt_rank), log(1 + edit_pos)] for single-token edits (edit-site metadata, AUC 0.594; token-proposal rank alone −alt_rank gave AUC 0.571) and [n_edits, full_interface_flag, one-hot library arm] for combinatorial variants (metadata only, AUC 0.844; note a pre-registered column including parent Jaccard $j$ existed only on surviving variants, producing a 1.000 label-leak artifact documented and excluded in **Table S5**). Combined models used 5-fold GroupKFold cross-validation grouped by problem cluster over held-out parents, with optional within-parent feature centering and Python 3.12.12 compile() syntax-check indicators.

**Per-test failure head and neighbor-problem cross-reactivity.** To predict which individual test case of a suite an edited program breaks (**Figure 8c** and **Table S5**), the **codeTLM per-test head** paired two independent towers (variant tower $h_{\mathrm{v}}$ and test tower $h_{\mathrm{t}}$, each 3584 → 768 → 512 with GELU, dropout 0.1, training-set standardization buffers, and L2 normalization; 6,294,016 tower parameters) with a learned log-scale parameter log_t (initialized at 2.3) and scalar bias (initialized at 0), totaling 6,294,018 trainable parameters. For partial-binder variant $v$ and test case $r$ (up to the first 60 tests per problem, encoded alone at layer 18 as 'input:\n' + input[:6000] + '\noutput:\n' + output[:2000]), the predicted failure logit was:

$$z_{vr} = e^{\theta_{\text{test}}} \langle f_v(y_v), f_t(y_r) \rangle + b_{\text{test}} \tag{6}$$

Trained by masked binary cross-entropy over non-padding (variant, test) entries on partial single-token DMS variants of training-side parents (holding out 5% of training clusters via BLAKE2b-4('p6val|' + cluster) mod 20 = 0 for epoch selection across 8 epochs, batch size 128, constant AdamW learning rate $3 \times 10^{-4}$, weight decay 0.01; kept epochs 4, 6, 7 for seeds 0, 1, 2), the head was evaluated on the held-out parity half (6,539 partial variants across 969 held-out problems) against *test structure* (logistic regression on relative test index, log input/output lengths, and test-source indicator, AUC 0.686) and *failure history* (empirical test failure rate on the complementary parity half of single-token variants of the same parent, AUC 0.703; combined history + structure AUC 0.761; 5-fold cluster-grouped CV with per-test head AUC 0.797). Neighbor cross-reactivity (**Figure 8d** and **Table S5**) scored held-out reference binders against their 20 nearest and 20 random neighbor problems (3,662 parents with both positive $s > 0$ and negative $s = 0$ targets overall; 3,273 parents across 868 problems restricted to neighbor problem cosine < 0.80), comparing codeTLM cosine against layer-14 problem similarity (AUC 0.625 restricted / 0.683 all) and training-side empirical target pass-rate priors (0.750 restricted / 0.701 all).

## 4.8 Generative cross-attention decoder, FLOPs accounting, LLM comparisons, and timing

**Cross-Attention Decoder architecture, parameter counts, and training.** The **codeTLM decoder** is a pre-norm autoregressive Transformer decoder trained from random weight initialization exclusively on verified passing programs while cross-attending at every block to unpooled frozen Qwen2.5-Coder-7B layer-18 problem token states (**Figure 1b**, **Figure 9**, and **Table 2**). Problem memory states $H_{\mathrm{q}}$ (up to $M_{\max} = 1{,}024$ tokens minus the dropped initial token; shape $M_{\mathrm{p}} \times 3{,}584$, float16) were standardized per dimension via training-problem statistics, clipped to [−10, 10], projected via a shared linear layer Linear(3584, $D$), and summed with learned absolute memory-position embeddings ($M_{\max} \times D$). Candidate programs were tokenized with a 16,000-token byte-level BPE vocabulary (<pad> = 0, <bos> = 1, <eos> = 2; fitted on non-validation training binders) up to $L_{\max} = 512$ tokens including <bos> and <eos>, with tied input-output token embeddings and learned program positional embeddings ($512 \times D$). Each of the $L$ pre-norm blocks applied LayerNorm → causal multi-head self-attention → LayerNorm → multi-head cross-attention over problem memory → LayerNorm → GELU feed-forward network ($D \to F \to D$) with dropout 0.1 throughout, giving exact trainable parameter count:

$$N(L, D, F) = VD + (L_{\max} + M_{\max})D + D_{\text{in}}D + 3D + L(8D^2 + 2DF + F + 15D) \tag{7}$$

yielding exactly 7,514,368 parameters for the small model ($L = 2$, $D = 256$, 4 heads, $F = 1{,}024$), 27,631,104 for the default 27.6M model ($L = 4$, $D = 512$, 8 heads, $F = 2{,}048$, including 8,192,000 tied token-embedding parameters), and 91,836,672 for the 92M model ($L = 8$, $D = 768$, 12 heads, $F = 3{,}072$). Every size and data-fraction arm trained identically without hyperparameter tuning using token-level masked cross-entropy over non-pad targets:

$$L_{\text{dec}} = - \frac{1}{\sum_{(q,\, y) \in B} (T_y + 1)} \sum_{(q,\, y) \in B} \sum_{t=1}^{T_y+1} \log p_\theta(y_t \mid y_{<t}, H_q) \tag{8}$$

for 10 epochs (batch size 64 programs, AdamW peak learning rate $3 \times 10^{-4}$, weight decay 0.01, $\beta = (0.9, 0.98)$, gradient-norm clip 1.0, bfloat16 autocast, 500-step linear warm-up into a cosine decay with 0.1 floor, seeds 0, 1, 2; keeping the lowest validation cross-entropy checkpoint). No text-level deduplication or per-problem cap was applied to repertoire binders ≤ 512 tokens. Novelty and unrelated-problem specificity controls (**Figure 9a** and **Table S6I**) used the split-v2 27.6M decoder (5,474 training problems, 138,771 passing programs), classifying distinct passing syntheses by 128-MinHash Jaccard similarity of normalized-token 5-gram shingles to the nearest training binder into novel (≤ 0.60), recombined (0.60 to 0.90), and near-copy (> 0.90). Scaling and LLM comparison analyses (**Figure 9b-d** and **Figure S8a-c**) used split v3 across nested whole-cluster rungs of 378, 1,163, 1,930, 3,387, and 6,222 problems (7,993 to 153,551 passing programs; 1.28M to 21.75M tokens).

**Decoding, unbiased pass@k, 6ND FLOPs accounting, LLM comparisons, and timing.** At inference, the codeTLM decoder generated $n = 1,000$ samples per problem in one batched KV-cached call (temperature 0.8, top_p = 0.95, up to 511 new tokens, bfloat16) and verified unique programs via staged compilation, 3-test pre-check, and full strengthened suite execution. Solve rates at budget $k$ were estimated per problem via the unbiased combinatorial estimator[9]:

$$\text{pass@}k = 1 - \frac{\binom{n-c}{k}}{\binom{n}{k}} = 1 - \prod_{i=0}^{k-1} \frac{n-c-i}{n-i} \tag{9}$$

Training compute (**Figure 9c** and **Figure S8c**) followed $\text{FLOPs}_{\text{train}} = 6ND$, where $N$ counts all trained decoder weights (including embeddings and memory projection, excluding the frozen Qwen-7B encoder's pretraining and 0.16 GPU-h problem-featurization pass) and $D$ equals training tokens × 10 epochs ($2.116 \times 10^{15}$ to $3.606 \times 10^{16}$ FLOPs for the 27.6M rungs; $1.199 \times 10^{17}$ FLOPs for 92M at full data). Pretraining FLOPs for Qwen2.5-Coder 1.5B, 7B, and 32B ($5.094 \times 10^{22}$, $2.513 \times 10^{23}$, and $1.081 \times 10^{24}$ FLOPs) used exact safetensor parameter counts (1.54B, 7.62B, 32.76B) and the published 5.5 trillion pretraining token count as an external input[12]. Head-to-head comparison on $E$ (**Figure 9d** and **Figure S8a, b**) ran frozen Qwen2.5-Coder-7B at matched sampling parameters (temperature 0.8, top_p = 0.95, max_new_tokens = 512; 100 samples × 460 problems = 46,000 samples) and frontier API models claude-sonnet-5-5 and claude-opus-5-5 (16 samples × 460 problems, effort 'low', max_tokens = 8,000, first fenced code block; last-block extraction sensitivity +0.012 and +0.005 pass@1 in **Table S6G**; training FLOPs undisclosed; API costs reconstructed from token rates, not invoices). A separate 20-training-problem generator calibration (**Figure S8d** and **Table S6H**) evaluated claude-haiku-5-5, claude-sonnet-5-5, claude-opus-5-5, and claude-fable-5-2 at 2 samples per problem and effort 'medium'. All GPU jobs ran on 4-GPU Grace-Hopper (GH200) nodes of CSCS Alps (Clariden), with billed GPU-hours defined as whole-node elapsed hours × 4 GPUs (**Table 3**). Unit inference timings were 0.0186 GPU-s per program for the Global Pair Head (6.4 billed GPU-h of full-depth encoder extraction divided by 1,239,280 programs), 0.00437 GPU-s per sample for the 27.6M codeTLM decoder (in-script single-GPU generation wall-clock, 502 s for 115,000 samples on E; 0.00452 GPU-s whole-job on split v2), and 0.553 GPU-s per sample for matched Qwen-7B (in-script CUDA-synchronized generation time, 25,430.8 s across 46,000 samples); verified solutions per GPU-second equaled population-weighted pass@1 divided by GPU-seconds per sample.

## 4.9 Statistical analysis and uncertainty intervals

Unless stated otherwise, uncertainty intervals are two-sided 95% (2.5th to 97.5th) percentile bootstrap intervals over held-out problems (1,000 resamples with replacement, numpy.random.default_rng(0)), computed after averaging per-problem metrics across random seeds so intervals reflect problem-to-problem generalization variance while seed dispersion is reported separately (**Table S7** in **Supplementary File S1**). Paired differences between methods bootstrapped per-problem differences $d_i = a_i - b_i$ across identical problem resamples. Specific panel estimators followed locked protocols: Wilson 95% score intervals ($z = 1.96$) for binomial verifier controls, adjudicated false-pass rates, and cross-binding proportions (**Figure 2a, d**, plus derived problem-level intervals in **Figure S7d**); 300-resample parent-clustered ratio-of-sums bootstrap for combinatorial library survival curves (**Figure 2c**, raised to 1/edits for per-edit survival); 200-resample problem bootstrap for leave-one-rung-out curve-fit errors (**Figure S5a**); problem-clustered ratio-of-sums bootstrap for edit-survival, per-test failure, and pooled likelihood ratios (**Figures 7b and 8a-c**); parent-level bootstrap (with problem-clustered check) for neighbor cross-reactivity (**Figure 8d**); within-stratum 1,000-resample bootstrap on E for decoder and LLM pass@$k$ (**Figure 9**); ±1 sample standard deviation (ddof = 1) across 3 seeds for decoder scaling rungs (**Figure 9b** and **Figure S8c**); and medians with interquartile ranges (plus 1,000-resample median bootstrap in **Table S4E**) for failing-program Spearman rank correlations (**Figure 7a**).

## 4.10 Build Your Own TLM specification and domain-agnostic recipe

To enable researchers to construct verifier-certified mutational binding tables and instantiate, audit, or scale two-body TLMs (and SFMs) across any verifiable data modality, we provide the complete executable “Build Your Own TLM” specification, multi-domain blueprints, scaling playbook, and copy-paste starter prompt. **Supplementary File S2** supports three operating modes: instantiating a two-body TLM or SFM in a new verifiable symbolic or experimental domain (Mode A, with ready-made slot contracts for repository-scale software patches, Lean 4 formal proofs, executable Text-to-SQL, Verilog RTL, and compiler IR alongside molecular recognition templates), scaling a TLM from proof-of-concept size toward $5 \times 10^4$ to $1.2 \times 10^5$ diverse targets (1M to 3M verified pairs) with closed-loop active learning (Mode B), and reproducing the audited codeTLM v1 benchmark gate by gate (Mode C). Across all modes, distilling our experiments yields a minimal five-step recipe: (1) assemble cluster-disjoint target specifications, candidate proposals, and multi-outcome verifier verdicts whose false-pass ceiling is explicitly measured; (2) freeze a pretrained 1-body sequence encoder at ~0.64 relative depth and train lightweight dual projection towers with symmetric macrostate InfoNCE over ~4 verified binders against ~16 same-target failing competitors; (3) scale distinct verified targets rather than redundant binders per target; (4) reuse the pair score without retraining for mutational scanning or add a per-test tower for epitope-level failure localization; and (5) pair a compact cross-attention decoder trained on verified binders with the pair ranker and external verifier for high-throughput synthesis. The complete 1-to-1 molecular-recognition translation of every section and method of this manuscript is provided in **Supplementary File S3**[2–4].

## 4.11 Computational disclosures

All code, figures, and data analyses for this manuscript were written with LLM assistance using Claude Sonnet 5.5 (Anthropic), followed by orthogonal auditing with ChatGPT 6.1 (OpenAI). Manuscript text was written using LLM assistance as one-body proposal generators with Gemini Carbon (Google), with human verification at every step. Microsoft Word was used for final manuscript formatting and compilation.

## Acknowledgments

We thank the Swiss National Supercomputing Centre (CSCS) at ETH Zurich, and in particular Thomas Schulthess, Joost VandeVondele, and Lukas Drescher, for access to and support on the Alps supercomputing infrastructure, and ETH Zurich Scientific IT Services for High-Performance Computing (HPC) access to the Euler cluster.

## Author contributions

S.T.R. conceived the idea and theoretical framework, designed the study, performed the experiments and analyses, verified all computational and LLM-assisted outputs, and wrote the manuscript. E.S., T.S., and T.B. trained preliminary TLMs, tested codeTLM, and contributed to discussions and feedback. All authors reviewed and approved the final manuscript.

## Supplementary information

Supplementary material accompanying this manuscript is provided in three files (Supplementary Files S1 and S2 follow the References in this preprint; Supplementary File S3 is hosted on GitHub at https://github.com/Reddy-BIIE-ETHZ/codeTLM):

**Supplementary File S1** contains **Supplementary Figures S1 to S8** and **Supplementary Tables S1 to S7**: *Figure S1*, corpus curation funnel, multi-level clonotype diversity, and failing-program verdict structure; *Figure S2*, single-token DMS outcomes by test-suite stratum, token-site classes, mutable-interface counts, and combinatorial sequence divergence; *Figure S3*, cluster split v2 nearest-training-problem distributions across two independent encoders and functional cross-binding by neighbor rank; *Figure S4*, reverse target deconvolution (specification test) across problem-similarity bands and alternative training objectives; *Figure S5*, scaling functional forms, joint target-diversity versus binder-volume regression, and end-to-end campaign compute; *Figure S6*, multi-stage virtual screening curves, rare-solution Bayes projections, decoy score ordering, and 16-candidate pools; *Figure S7*, observed versus independent-product filter enrichment and frontier LLM-judge cascades across call budgets and specificity controls; *Figure S8*, generative codeTLM decoder solve rates by difficulty stratum, coverage versus GPU time, FLOPs scaling, and Claude generator calibration; *Supplementary Table S1*, verifier false-pass error by test-suite source and strengthening (Tables S1A to S1C); *Supplementary Table S2*, retrieval, ranking, ablation, and target-deconvolution metrics of codeTLM (Tables S2A to S2C); *Supplementary Table S3*, ranker scaling grid, functional curve forms, diversity regression, and encoder-size sweeps (Tables S3A to S3E); *Supplementary Table S4*, virtual screening, filter correlations, likelihood-ratio products, and frontier LLM-judge cascades (Tables S4A to S4G); *Supplementary Table S5*, mutational tolerance, per-test failure, and neighbor cross-reactivity baselines and selectors (Tables S5A to S5C); *Supplementary Table S6*, generative codeTLM decoder scaling rungs, strata, baseline generators, and frontier models (Tables S6A to S6I); and *Supplementary Table S7*, cross-figure register of tasks, splits, evaluation denominators, metrics, and method comparisons (Tables S7A and S7B).

**Supplementary File S2** (*Build Your Own TLM: Specification, Scaling Playbook, and Starter Prompt*) provides the complete 14-gate executable specification, multi-domain TLM and SFM blueprints, $10^5$-target scaling playbook, and copy-paste starter prompt.

**Supplementary File S3** (*Complete 1-to-1 Bilingual Code and Molecular Recognition Manuscript*) provides the full bilingual manuscript pairing each primary codeTLM passage with its 1-to-1 antibody-antigen and SFM counterpart.

## Supplementary File S1 | Supplementary Figures S1 to S8 and Supplementary Tables S1 to S7

# Training Thermodynamic Language Models for Code by Semantic Mutational Learning

**Sai T. Reddy[1,2*], Evangelos Stamkopoulos[1], Théo Schifferli[2], Thomas Bikias[2]**

[1]Department of Biosystems Science and Engineering, ETH Zurich, Basel, Switzerland
[2]Botnar Institute of Immune Engineering (BIIE), Basel, Switzerland
[*]Correspondence: sai.reddy@ethz.ch

## Contents

# Section S1. Supplementary Figures S1 to S8

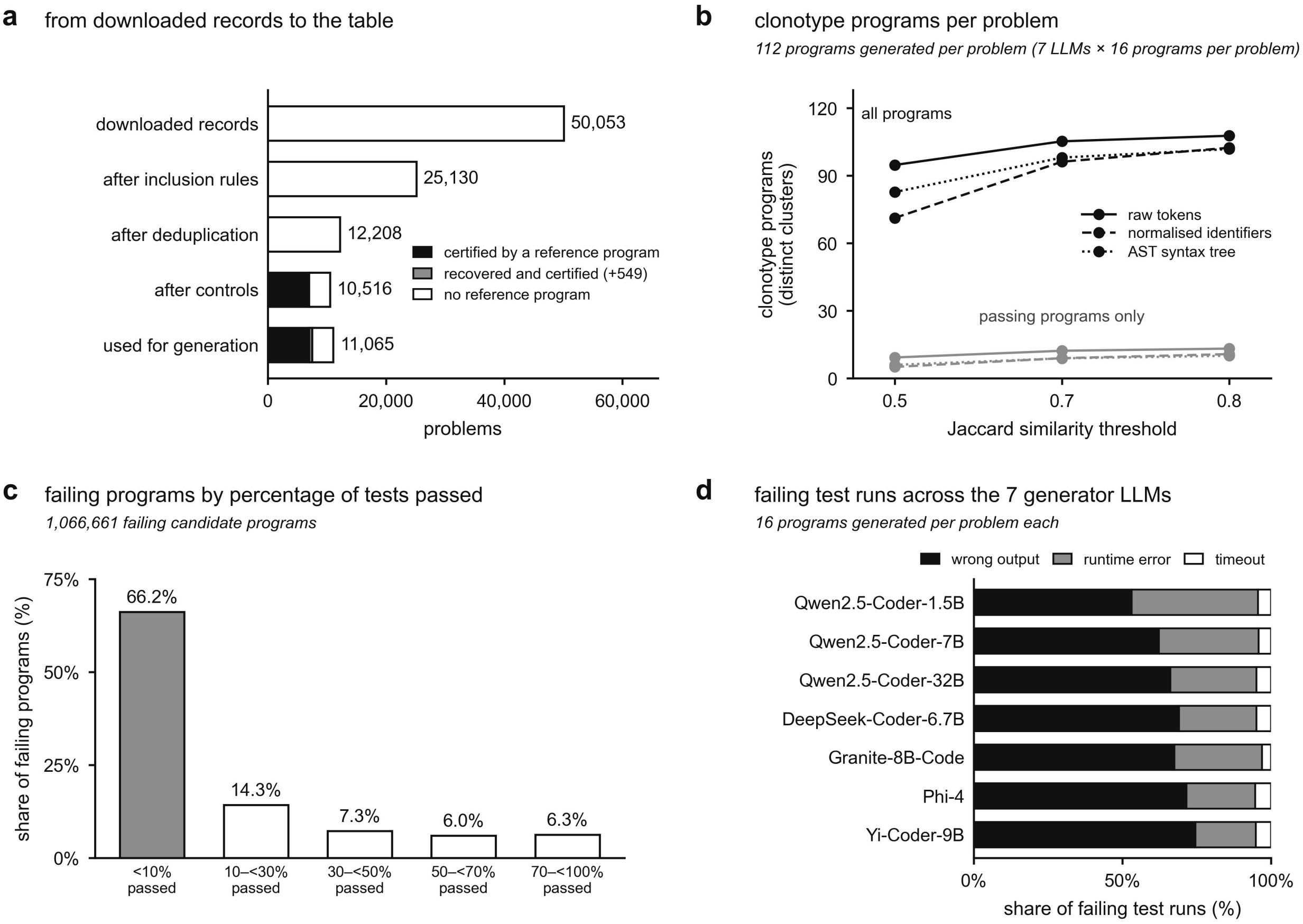

**Figure S1 | Corpus curation funnel, multi-level clonotype diversity, and failing-program verdict structure.** Supports **Figures 1d and 2a** and **Table S1**. (**a**) Deterministic problem inclusion and deduplication funnel from 50,053 downloaded records (APPS, CodeContests, and TACO) through standard-I/O and test-count inclusion rules (25,130), word 5-gram Jaccard ≥ 0.80 deduplication (12,208), reference-program determinism and positive/negative controls (10,516), and recovery of 549 multi-reference deterministic problems to yield the 11,065 problems used for repertoire generation (7,510 pre-certified by reference binders, 1,351 certified by generated binders, and 2,204 without a verified binder). (**b**) Mean distinct program clonotypes per problem (out of 112 candidate programs) across 3-gram shingle Jaccard clustering thresholds (0.50, 0.70, and 0.80) at three structural abstraction levels (raw lexical tokens, normalized identifier names, and breadth-first AST node-type sequences) for all 112 candidates versus verified passing binders (mean 13.2 raw-token passing clonotypes at Jaccard 0.80). (**c**) Distribution of the 1,066,661 failing repertoire programs by fraction of test cases passed (<10%: 66.2%; 10% to <30%: 13.9%; 30% to <50%: 6.8%; 50% to <70%: 5.4%; 70% to <100%: 7.7%; 49.7% pass at least one test as partial binders while 50.3% fail every test). (**d**) Breakdown of individual failing test-case executions by failure mode (wrong output, runtime or syntax error, and timeout) across each of the seven open-weight generator LLM lineages.

**[Molecular mirror, Figure S1]** Panels (a-d) parallel antigen-repository quality filtering and ortholog deduplication (a), V(D)J clonal diversity across sequence-identity and structural-loop clustering thresholds (b), separation of partial epitope binders from complete non-binders in multi-point assays (c), and lineage-specific expression/folding versus recognition failure modes across germline libraries (d).

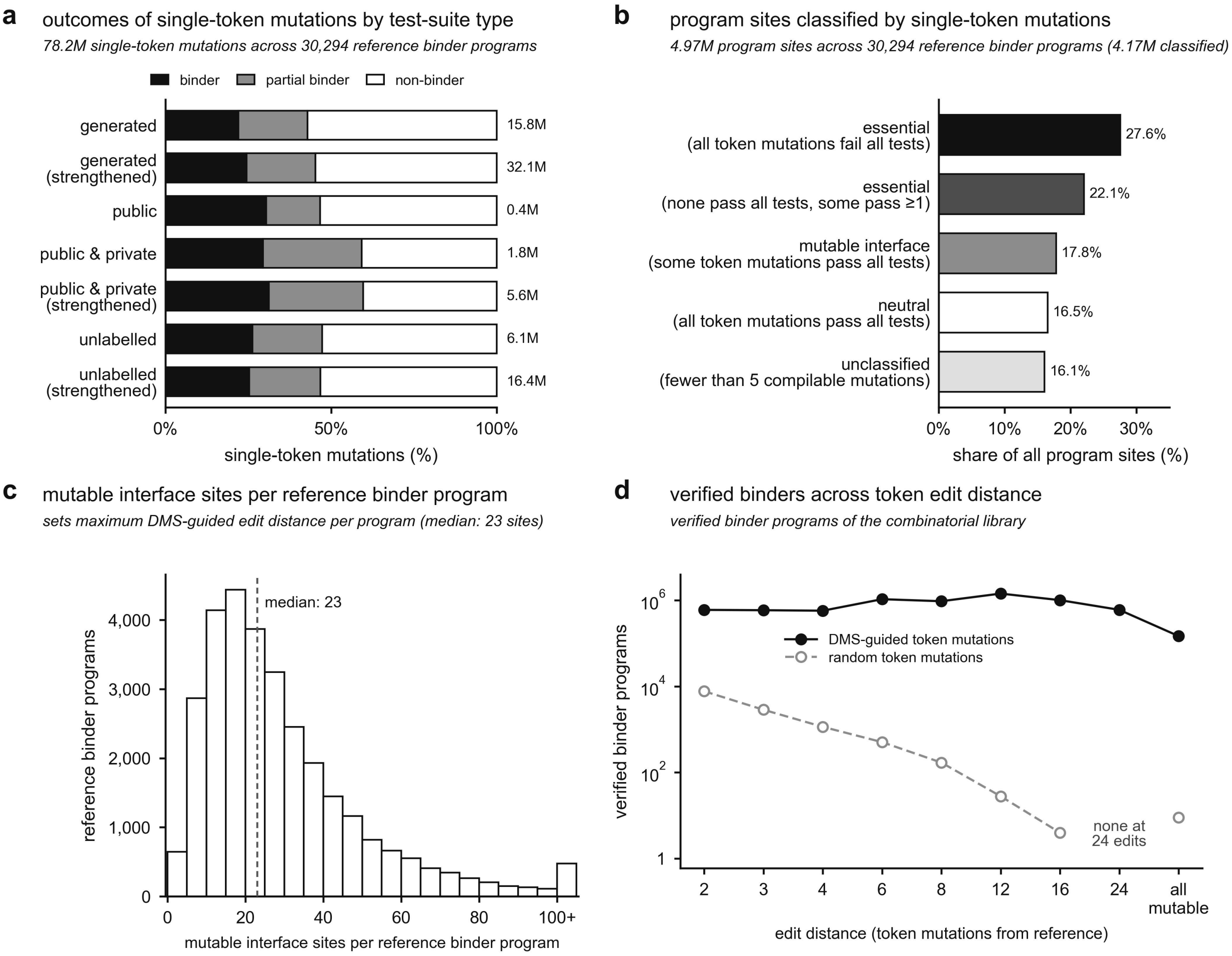

**Figure S2 | Single-token DMS outcomes by test-suite stratum, token-site classes, mutable-interface counts, and combinatorial sequence divergence.** Supports **Figure 2b, c** and **Table S1C**. (**a**) Fraction of the 78,184,337 single-token DMS substitutions classified as binders (pass every test), partial binders (pass some tests), and non-binders (fail every test) stratified across the seven test-suite source and strengthening strata (**Table S1C**). (**b**) Classification across all 4,969,097 non-whitespace program token positions of the 30,294 reference binders: dead essential sites where all substitutions fail every test (1,369,490; 27.6%), partial-only essential sites where no substitution passes every test (1,096,000; 22.1%), mutable interface sites where a subset passes every test (885,074; 17.8% of all sites, 21.2% of classified sites), neutral sites where all tested substitutions pass (820,874; 16.5% of all, 19.7% of classified), and unclassified sites with fewer than five compilable alternatives (797,659; 16.1%). (**c**) Histogram of mutable interface token positions per reference binder across the 30,294 reference programs (median 23 mutable interface sites per binder). (**d**) Count and sequence divergence of verified binders across simultaneous edit counts (2 to 24 edits and full interface) in the DMS-guided combinatorial library (9,914,984 variants; 3,937,530 verified binders diverging below 0.80 token 3-gram Jaccard similarity to the parent reference binder, reaching 97.3% divergence at 24 edits) versus random-position multi-token mutations.

**[Molecular mirror, Figure S2]** Panels (a-d) parallel DMS binding outcomes across assay-stringency formats (a), partitioning of variable-domain residues into core-lethal, affinity-weakening, mutable CDR paratope, and neutral framework sites (b), distribution of mutable paratope size per lead antibody (c), and DMS-guided combinatorial DML generating millions of sequence-divergent binders outside the parent clonotype where random mutagenesis collapses (d).

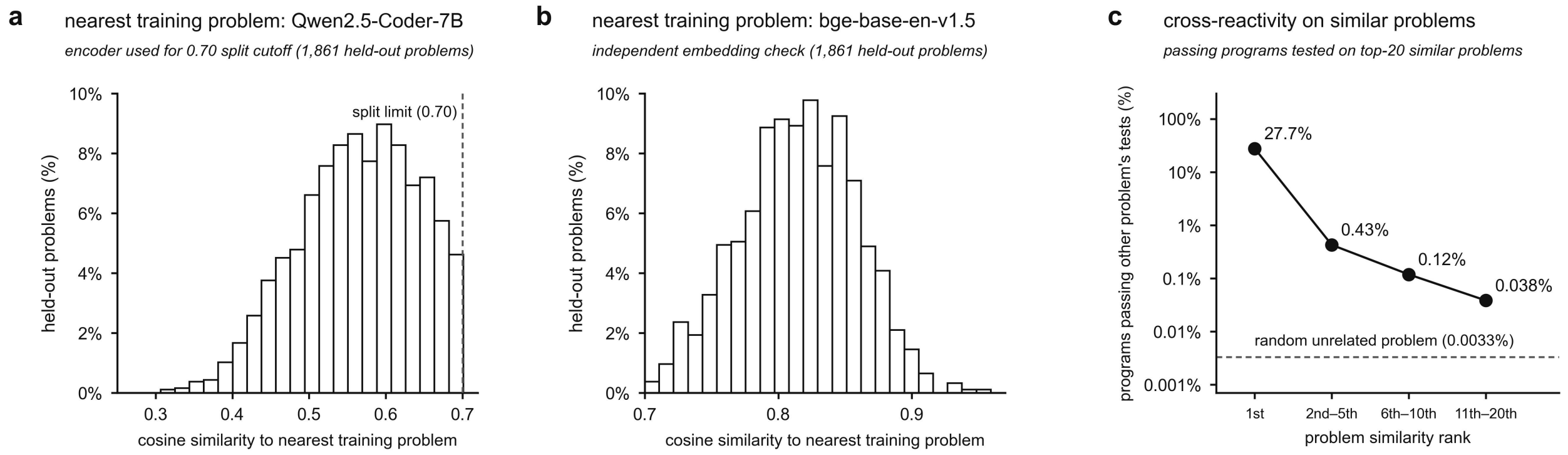

**Figure S3 | Cluster split v2 nearest-training-problem distributions across two independent encoders and functional cross-binding by neighbor rank.** Supports **Figure 2d** and **Section 4.4**. (**a**) Histogram of cosine similarity to the nearest training problem across all 1,861 held-out problems of split v2 measured with the split encoder (frozen Qwen2.5-Coder-7B layer-14 standardized mean-pooled problem vectors; zero held-out problems at cosine $\geq 0.70$ after cluster splitting and cross-binding cluster transfer). (**b**) Independent leakage audit of the same 1,861 held-out problems measured with an unrelated text embedding model (BAAI/bge-base-en-v1.5 CLS embeddings; only 1.61% of held-out problems have a training neighbor at BGE cosine $\geq 0.90$ and 0.54% at $\geq 0.92$). (**c**) Empirical fraction of reference binders (across all 30,294 reference binders) passing every test of a distinct problem as a function of neighbor similarity rank (1st nearest neighbor: 27.7%, 8,378 / 30,294; 2nd to 5th; 6th to 10th; 11th to 20th; versus 20 random unrelated problems: 0.0033%, 20 / 605,880).

**[Molecular mirror, Figure S3]** Panels (a-c) parallel homology-cluster split verification using both the primary PLM target encoder (a) and an orthogonal sequence-alignment/embedding encoder (b), alongside empirical paralog cross-reactivity decay from closest structural homologs to random unrelated antigens (c).

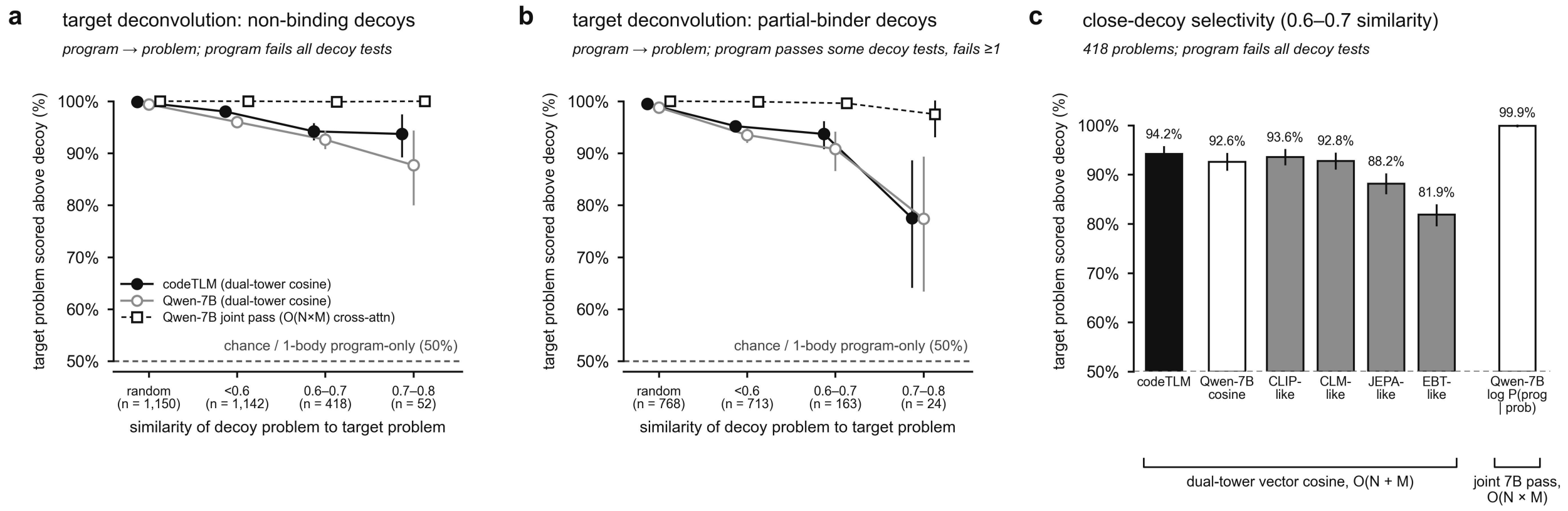

**Figure S4 | Reverse target deconvolution (specification test) across problem-similarity bands and alternative training objectives.** Supports **Figures 3 and 4** and **Table S2C**. Fraction of held-out verified binder-decoy comparisons (1,150 target problems, 40 decoy problems per reference binder; 95% bootstrap intervals over problems; dashed line = 0.50 chance attained identically by the query-blind 1-body program-only head) in which the model scores the verified binder higher on its true target problem A than on a decoy problem B. (**a**) Primary deconvolution set across 177,976 pairs where the program fails every test of decoy problem B, stratified by problem-text cosine band (random unrelated problems, and nearest-neighbor decoys at cosine $< 0.60$, 0.60 to 0.70, and 0.70 to 0.80) comparing untrained frozen Qwen-7B cosine, trained dual-tower codeTLM ($O(N + M)$ vector cosine: 0.999 random, 0.980 at $< 0.60$, 0.942 at 0.60 to 0.70, 0.937 at 0.70 to 0.80), and $O(N \times M)$ joint 7B autoregressive conditional likelihood. (**b**) Secondary deconvolution set across 16,963 pairs (869 problems) where the program passes at least one test of decoy B while failing at least one (partial cross-reactivity). (**c**) Close-neighbor deconvolution accuracy (primary set, problem cosine 0.60 to 0.70) comparing full codeTLM (0.942) and frozen Qwen-7B (0.926) against CLIP-like (0.936), CLM-like (0.928), JEPA-like (0.882), EBT-like (0.819), 1-body program-only head (0.500), and $O(N \times M)$ joint 7B forward passes (0.999; all arms and bands in **Table S2C**).

**[Molecular mirror, Figure S4]** Panels (a-c) parallel off-target proteome deconvolution in dtSFM against complete non-cognate antigens (a) and partially cross-reactive paralogs (b), comparing $O(N + M)$ dual-tower SFM selectivity against unverified paired architectures, target-blind 1-body classifiers, and expensive $O(N \times M)$ 3D co-folding evaluations (c).

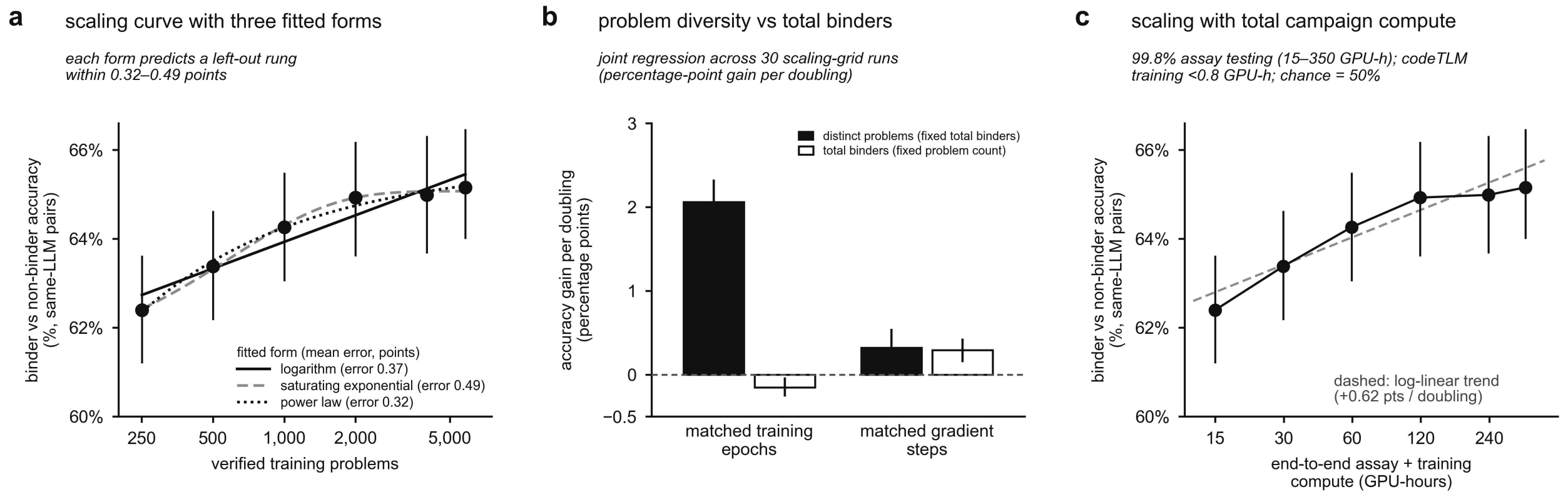

**Figure S5 | Scaling functional forms, joint target-diversity versus binder-volume regression, and end-to-end campaign compute.** Supports **Figure 5** and **Table S3**. (**a**) Comparison of bounded logarithmic, saturating-exponential, and power-law-error functional fits to lineage-matched pass-vs-fail accuracy across the six nested training-problem rungs of split v2 (251 to 5,808 problems, cap 4, mean of three seeds; mean leave-one-rung-out absolute errors 0.37, 0.49, and 0.32 percentage points, overlapping zero in **Table S3D**). (**b**) Percentage-point gain in lineage-matched accuracy per doubling (OLS slopes multiplied by $100 \ln 2$ across all 30 scaling-grid cells; 95% intervals; **Table S3D**) for distinct verified problems at fixed total binders versus total verified binders at fixed problem count, under matched training epochs (+2.06 versus −0.15 points per doubling) and matched gradient steps (+0.32 versus +0.29 points per doubling). (**c**) Lineage-matched accuracy versus total end-to-end campaign compute (14.96 to 346.1 billed GPU-hours across 251 to 5,808 problems at cap 4, dominated 99.8% by 214.2 GPU-s/problem repertoire generation and test-suite verification; dashed orientation trend +0.62 percentage points per doubling of campaign GPU-hours).

**[Molecular mirror, Figure S5]** Panels (a-c) parallel empirical scaling trajectories across antigen-panel rungs (a), regression separating novel-antigen diversity from redundant per-antigen clonal depth (b), and total wet-lab screening plus SFM compute economics (c).

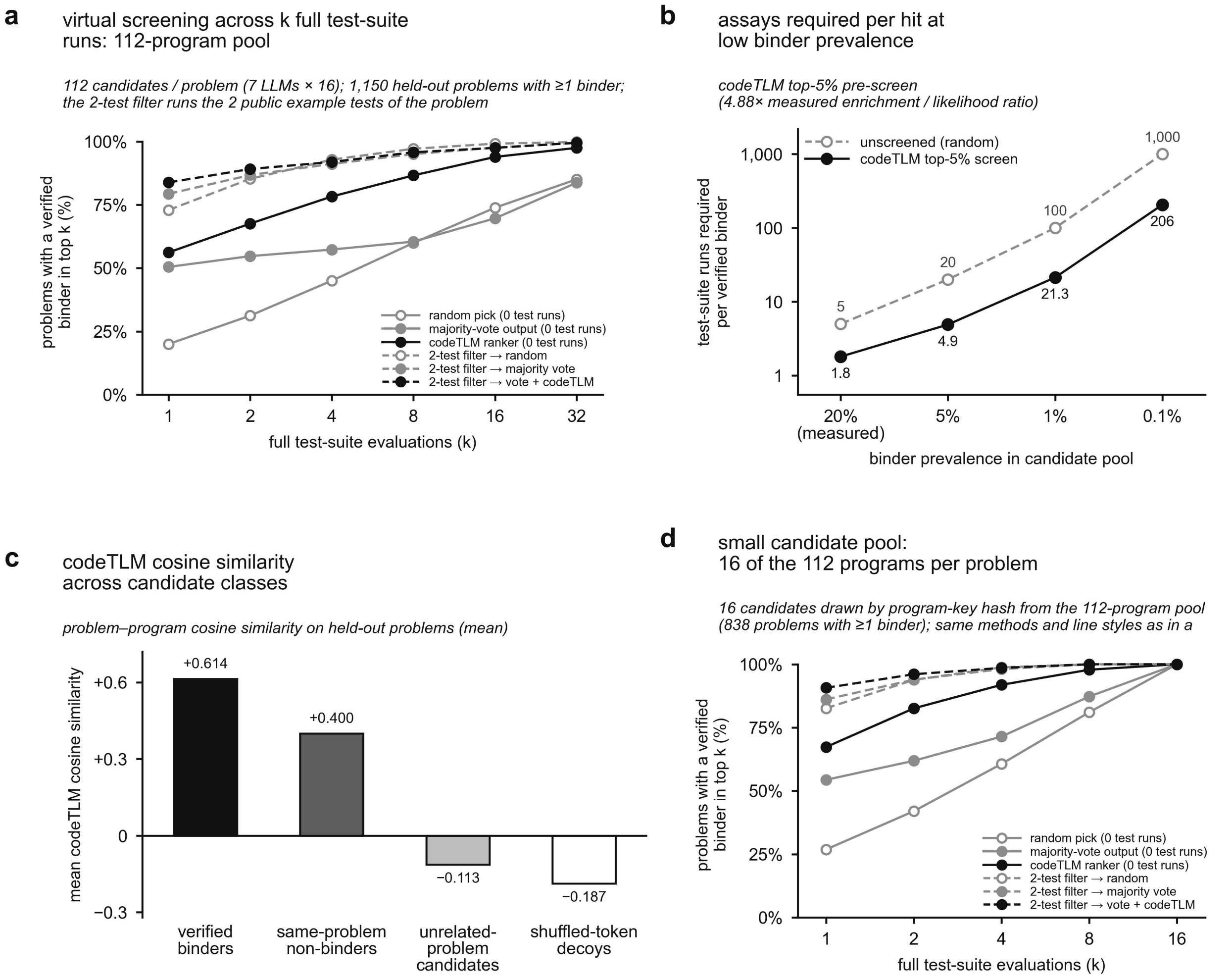

**Figure S6 | Multi-stage virtual screening curves, rare-solution Bayes projections, decoy score ordering, and 16-candidate pools.** Supports **Figure 6** and **Tables S4A-D**. (**a**) Fraction of the 1,150 solvable held-out problems of split v2 with a verified binder in the top k full-suite calls (k = 1 to 32, pool of 112) comparing zero-test selectors (random pick, execution agreement, codeTLM) against cascades after filtering on the two public visible example tests (2-test filter alone, + execution agreement, + execution agreement + codeTLM). (**b**) Expected full test-suite evaluations required per verified binder across base binder prevalences (20% measured in the 112-program pool; 5%, 1%, and 0.1% projected at constant top-5% positive likelihood ratio LR+ = 4.88; **Table S4D**) for unscreened random order (5.0, 20, 100, and 1,000 calls) versus codeTLM top-5% pre-screening (1.8, 4.9, 21.3, and 206 calls). (**c**) Monotonic ordering of mean held-out codeTLM cosine similarity across candidate classes: verified binders (+0.614), same-problem failing programs (+0.400), programs from unrelated problems (−0.113), and token-shuffled decoys (−0.187). (**d**) Fraction of solvable held-out problems solved within k = 1 to 16 calls in 16-candidate pools (838 solvable problems; mean calls 1.90 for codeTLM versus 4.76 for random order without example tests, reaching 0.907 first-call success for the full cascade).

**[Molecular mirror, Figure S6]** Panels (a-d) parallel multi-tier hit rates across confirmatory assay budgets (a), Bayes rare-binder enrichment in naive 0.1%–1% immune repertoires (b), SFM cosine separation of cognate binders from same-target non-binders, off-target clones, and scrambled sequences (c), and screening efficiency in focused 16-clone sub-libraries (d).

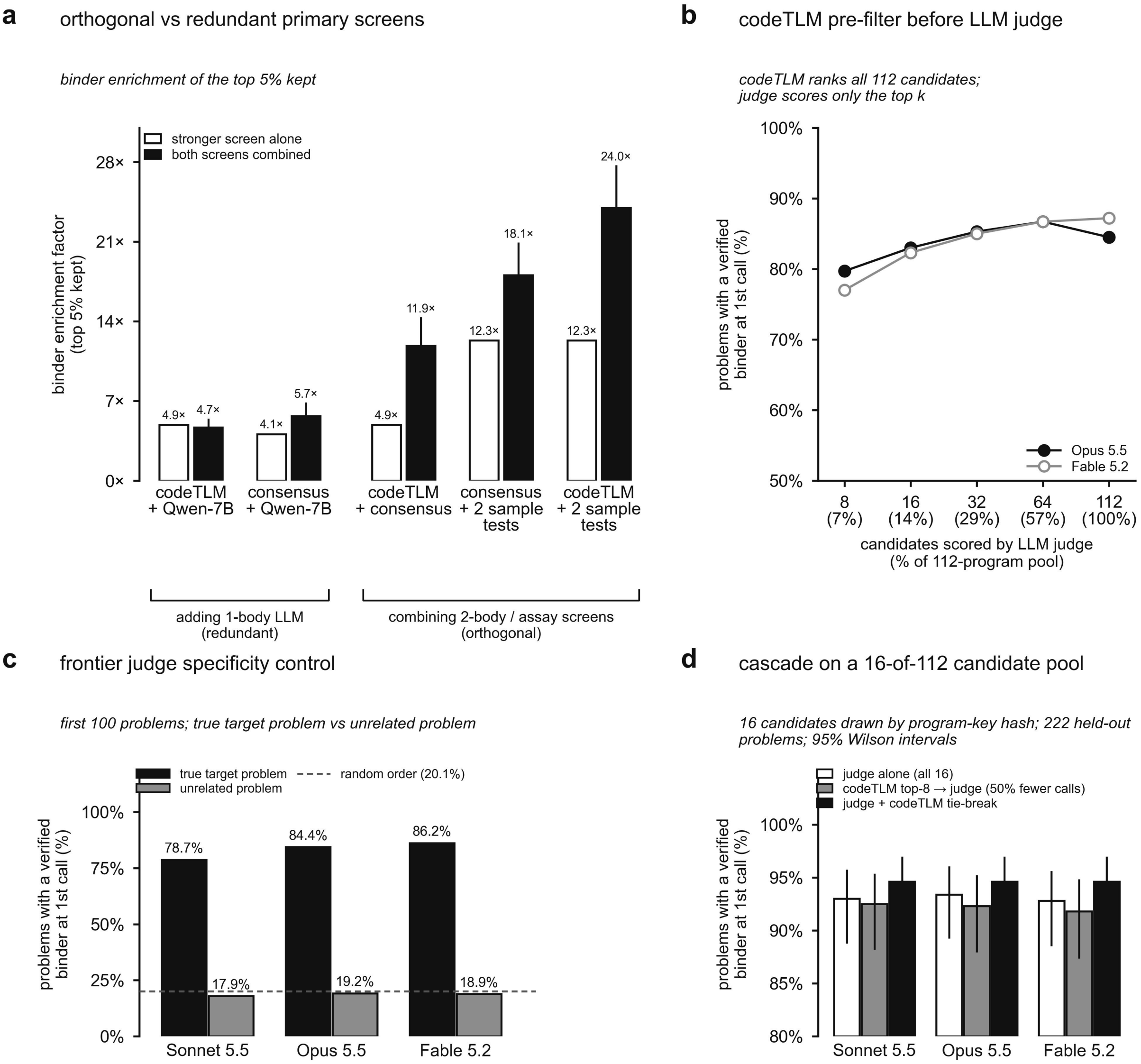

**Figure S7 | Observed versus independent-product filter enrichment and frontier LLM-judge cascades across call budgets and specificity controls.** Supports **Figure 7** and **Tables S4F, G**. (**a**) Top-5% binder enrichment (positive likelihood ratio across 1,150 solvable held-out problems; **Table S4F**) comparing the stronger partner filter alone, both filters intersected, and the theoretical conditional-independence product (LR1 × LR2; top-50% rows in **Table S4F**) for codeTLM paired with Qwen-7B (1-body) (redundant: 4.67 observed vs. 7.50 product), execution agreement (orthogonal: 11.86 vs. 19.99), and visible example tests (orthogonal: 23.98 vs. 60.35). (**b**) First-call solve rate across 300 held-out problems (low effort, pool of 112; **Table S4G**) when codeTLM pre-screens candidates to the top k = 8, 16, 32, or 64 programs before Claude Opus 5.5 (dashed line = 0.845 unscreened on all 112; top 64 = 0.867) and Claude Fable 5.2 (dashed line = 0.872 unscreened; top 64 = 0.867). (**c**) Unrelated-problem specificity control across 100 held-out problems (pool of 112, low effort): first-call solve rates of Sonnet 5.5, Opus 5.5, and Fable 5.2 on the true target problem (0.787, 0.844, 0.862) collapse to random chance (0.179, 0.192, 0.189; dashed line = 0.201) when candidates are judged against an unrelated problem. (**d**) High-reasoning-effort judge cascades on 16-candidate pools across 222 solvable held-out problems (derived Wilson 95% intervals): unscreened judge on all 16 programs (0.930, 0.934, 0.928), codeTLM top-8 pre-screen (−50% high-effort calls: 0.925, 0.923, 0.918), and full 16-call judge with codeTLM tie-breaking (0.946 across all three judges).

**[Molecular mirror, Figure S7]** Panels (a-d) parallel empirical versus independent-assay Bayes multiplication in multi-tier wet-lab screens (a), SFM pre-screening curves ahead of distinct 3D co-folding models (b), off-target antigen specificity controls confirming two-body target conditioning of structural judges (c), and 50% compute-saving SFM pre-filters before high-compute co-folding refinements (d).

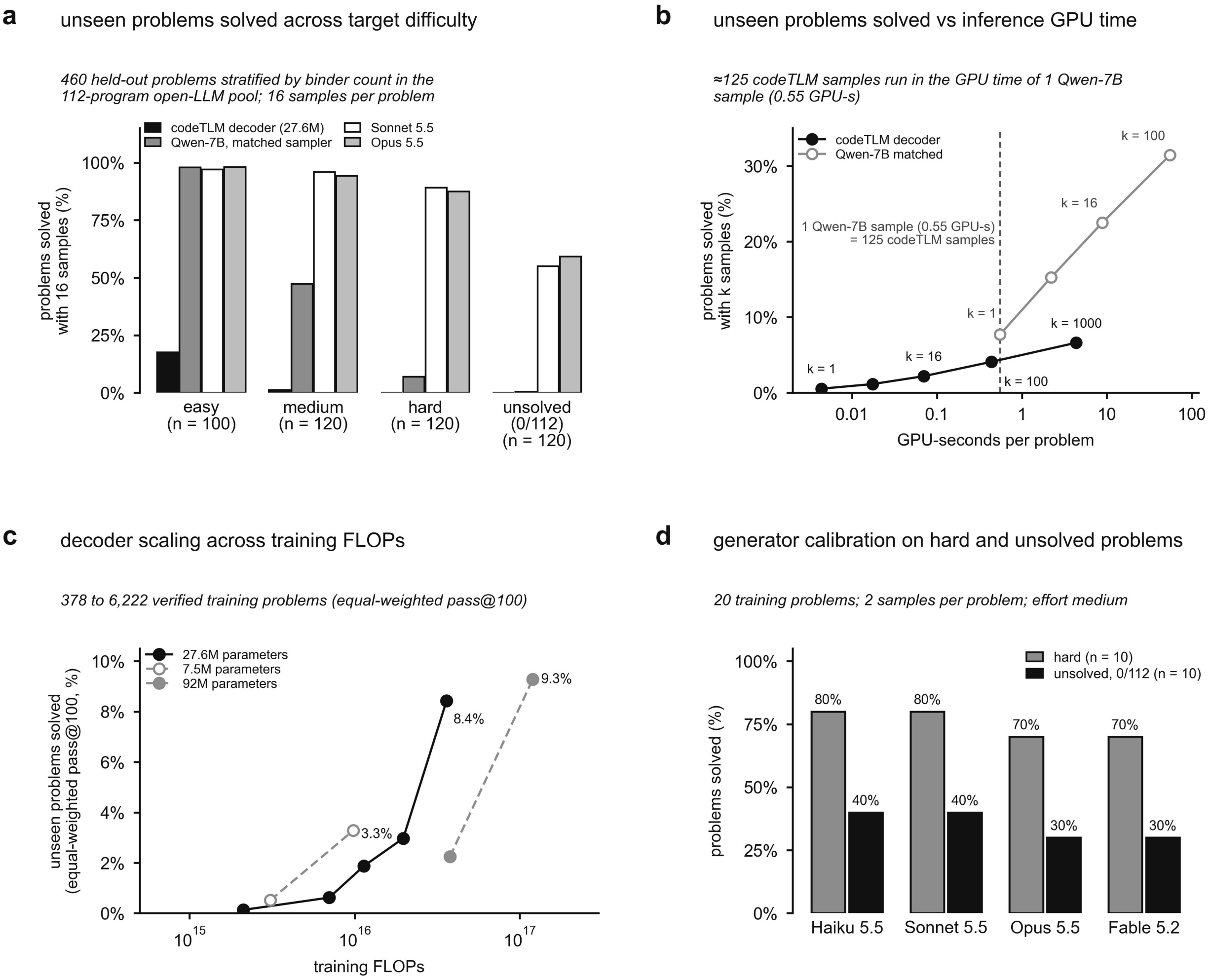

**Figure S8 | Generative codeTLM decoder solve rates by difficulty stratum, coverage versus GPU time, FLOPs scaling, and Claude generator calibration.** Supports **Figure 9** and **Table S6**. (**a**) Unseen-problem solve rate (pass@16) across the four difficulty strata of evaluation set E (460 held-out problems of split v3: 100 easy, 120 medium, 120 hard, and 120 unsolved with 0 binders in the 112-program open-LLM pool; **Table S6B**) comparing the 27.6M codeTLM decoder (mean of three seeds: 17.6%, 1.2%, 0.0%, 0.0%), matched-sampler Qwen2.5-Coder-7B (98.0%, 47.3%, 7.0%, 0.4%), Claude Sonnet 5.5 (97.0%, 95.8%, 89.2%, 55.0%), and Claude Opus 5.5 (98.0%, 94.2%, 87.5%, 59.2%). (**b**) Population-weighted coverage on E (pass@k) plotted against inference GPU-seconds expended per problem (**Table S6E**; 1,861-problem Qwen 1.5B/7B/32B table runs in **Table S6D**) comparing the 27.6M codeTLM decoder (k = 1 to 1,000; 0.00437 to 4.37 GPU-s/problem, reaching 6.62% at 4.37 GPU-s) against matched-sampler Qwen-7B (k = 1 to 100; 0.553 to 55.3 GPU-s/problem, reaching 31.4% at 55.3 GPU-s). (**c**) Equal-weighted pass@100 on E (mean ± 1 s.d. over three seeds) versus decoder training compute (6ND FLOPs; **Table S6A**; population-weighted pass@16 values in **Table S6F**) across all five data rungs of the 27.6M decoder ($2.12 \times 10^{15}$ to $3.61 \times 10^{16}$ FLOPs) and the 7.5M ($3.09 \times 10^{15}$ and $9.81 \times 10^{15}$ FLOPs) and 92M ($3.78 \times 10^{16}$ and $1.20 \times 10^{17}$ FLOPs) decoder size arms at 1,930 and 6,222 training problems. (**d**) Calibration of four frontier Claude generators (Haiku 5.5, Sonnet 5.5, Opus 5.5, and Fable 5.2; 2 samples per problem, medium effort; **Table S6H**) on 20 training-split problems (10 hard: 7 to 8 solved; 10 unsolved 0/112: 3 to 4 solved; reconstructed batch API cost estimates 0.0007, 0.0063, 0.0181, and 0.0269 USD per program).

**[Molecular mirror, Figure S8]** Panels (a-d) parallel generative hit rates stratified from immunodominant to 'undruggable' unseen targets (a), coverage-versus-compute tradeoffs between millisecond dtSFM sequence decoders and slow foundation generators (b), joint data-and-parameter FLOPs scaling of cross-attentive decoders (c), and high-compute generator calibration on targets with zero primary library hits (d).

# Section S2. Supplementary Tables S1 to S7

**Terminology across Supplementary Tables S1 to S7.** Across all tables below, *problem* denotes a programming task paired with its test suite; *unrelated problem* denotes a randomly drawn problem from another cluster used as a negative control; *binder* denotes a program passing every test of its problem, *partial binder* passes at least one test while failing at least one, and *non-binder* passes zero tests. *Qwen-7B (1-body)* denotes frozen Qwen2.5-Coder-7B autoregressive scoring; *codeTLM* denotes frozen Qwen2.5-Coder-7B layer-18 features paired with the trained two-body projection heads; *codeTLM per-test head* denotes the 6,294,018-parameter variant-by-test failure head; and *codeTLM decoder* denotes the 27,631,104-parameter target-conditioned cross-attention generative decoder. *Execution agreement* denotes output consensus on sample and perturbed inputs, and *visible examples* denotes the first two public sample tests of the suite. Uncertainty intervals are two-sided 95% intervals unless stated otherwise.

## Supplementary Table S1 | Verifier false-pass error by test-suite source and strengthening

Supports Figure 2a and Figure S2a.

### Table S1A. False-pass error among variants that pass every test of the suite

A *declared-break variant* is a variant made with an edit operator that is declared to break the program (for example deleting a line, or changing an arithmetic or boolean operator, a comparison or a constant by one); it is a *false pass* when it passes every test of the suite but is not equivalent to the parent on fresh inputs. Adjudication runs the variant and the reference on fresh inputs; *no fresh input* means the adjudicator found no input on which to compare them, so the variant is not counted either way. Error is the share of not-equivalent variants among the adjudicated ones; the estimated suite error is that error times the share of declared-break variants that pass every test. Values from data/A1_bundle_v3/bundle_v3/adjudication/verifier_error_strata.json, the file read by the script of Figure 2a.

| Test source | Suite | Declared-break variants | Pass every test | Share passing every test | Sampled | Adjudicated | No fresh input | Not equivalent (false pass) | False-pass error among adjudicated (95% interval) | Estimated suite error |
|---|---|---|---:|---:|---:|---:|---:|---:|---:|---:|
| generated | as published | 126,254 | 14,037 | 11.1% | 6,000 | 3,658 | 2,342 | 425 | 11.6% (10.6 to 12.7) | 1.29% |
| generated | strengthened | 244,144 | 22,538 | 9.2% | 6,000 | 5,995 | 5 | 482 | 8.0% (7.4 to 8.8) | 0.74% |
| public | as published | 2,846 | 658 | 23.1% | 658 | 538 | 120 | 164 | 30.5% (26.7 to 34.5) | 7.05% |
| public and private | as published | 15,093 | 1,558 | 10.3% | 1,558 | 260 | 1,298 | 39 | 15.0% (11.2 to 19.8) | 1.55% |
| public and private | strengthened | 43,644 | 3,871 | 8.9% | 3,871 | 3,868 | 3 | 307 | 7.9% (7.1 to 8.8) | 0.70% |
| unlabelled | as published | 49,543 | 6,879 | 13.9% | 6,000 | 2,898 | 3,102 | 812 | 28.0% (26.4 to 29.7) | 3.89% |
| unlabelled | strengthened | 128,126 | 11,926 | 9.3% | 6,000 | 5,993 | 7 | 601 | 10.0% (9.3 to 10.8) | 0.93% |

**Reconciliation.** source_data/P1/fig2c_assay_error_by_suite_strength.csv (Figure 2a) carries the same seven rows.

**Provenance.** The audited A1 bundle (425 not-equivalent variants, 11.6%, generated stratum) supersedes the raw gate 4 file results/gate4/verifier_error_strata.json (422, 11.5%); the two agree in every other field. The table is also written as source_data/P1/st1_verifier_error_strata.csv.

### Table S1B. Controls of the assay

| Control | Pass every test | n | Share | 95% interval | Definition |
|---|---:|---:|---:|---|---|
| reference programs | 30,364 | 38,220 | 79.45% | 79.04% to 79.85% | references that pass every test (all problems that have a reference) |
| shuffled references | 0 | 8,635 | 0.00% | 0.00% to 0.04% | references with shuffled tokens that pass every test |
| mutants, suite as published | 3,884 | 27,430 | 14.16% | 13.75% to 14.58% | mutants of the first reference that pass every test (the certified problems of the table) |
| mutants, suite strengthened | 3,745 | 27,430 | 13.65% | 13.25% to 14.06% | the same mutants after the suites were strengthened |

### Table S1C. Outcome of the single-token deep mutational scan by source of the tests (Figure S2a)

Share of all alternatives of the scan that are binders, partial binders and non-binders, by the source of the tests of the problem. Source: source_data/P1/figS_scan_outcome_by_test_source.csv.

| Test source (as published or strengthened) | Alternatives | Binder | Partial binder | Non-binder |
|---|---:|---:|---:|---:|
| generated | 15,753,787 | 22.0% | 20.8% | 57.2% |

| Test source (as published or strengthened) | Alternatives | Binder | Partial binder | Non-binder |
|---|---:|---:|---:|---:|
| generated+strengthened | 32,124,972 | 24.5% | 20.8% | 54.8% |
| public | 407,153 | 30.4% | 16.2% | 53.3% |
| public+private | 1,798,458 | 29.5% | 29.8% | 40.8% |
| public+private+strengthened | 5,603,752 | 31.2% | 28.5% | 40.3% |
| unlabelled | 6,144,865 | 26.3% | 21.0% | 52.7% |
| unlabelled+strengthened | 16,351,350 | 25.3% | 21.4% | 53.3% |

# Supplementary Table S2 | Retrieval, ranking, ablation and target-deconvolution metrics of the codeTLM

Supports Figures 3 and 4 and Figure S4.

## Table S2A. Figure 3: retrieval and pass-vs-fail accuracy, all rows

Held-out problems; frozen = Qwen2.5-Coder-7B without training (one run); trained = codeTLM, mean of three seeds (individual seeds listed). Rows marked no (this table) are not drawn in Figure 3. Chance is the random level of the row. Source: source_data/P2/fig3_data.csv.

| Panel | Row | Chance | Frozen (95% interval) | codeTLM (95% interval) | Seeds | Drawn in Figure 3 |
|---|---|---|---|---|---|---|
| a | among 512 problems, problem to program, R@1 | 0.00195 | 0.768 (0.750 to 0.788) | 0.730 (0.716 to 0.751) | 0.7336, 0.7257, 0.7308 | yes |
| a | among 512 problems, program to problem, R@1 | 0.00195 | 0.745 (0.725 to 0.763) | 0.854 (0.836 to 0.867) | 0.8520, 0.8522, 0.8576 | yes |
| a | among 20 nearest problems, problem to program, R@1 | 0.00310 | 0.570 (0.547 to 0.592) | 0.544 (0.531 to 0.570) | 0.5508, 0.5393, 0.5420 | yes |
| a | among 512 problems, problem to program, R@5 | 0.00977 | 0.925 (0.913 to 0.935) | 0.900 (0.887 to 0.911) | 0.8990, 0.8988, 0.9035 | no (this table) |
| a | among 512 problems, program to problem, R@5 | 0.00977 | 0.909 (0.895 to 0.921) | 0.968 (0.958 to 0.974) | 0.9656, 0.9671, 0.9717 | no (this table) |
| a | among 20 nearest problems, pairwise accuracy | 0.50000 | 0.953 (0.947 to 0.958) | 0.952 (0.949 to 0.957) | 0.9528, 0.9517, 0.9516 | no (this table) |
| b | same-problem R@1 (all candidates), target problem | 0.01547 | 0.029 (0.023 to 0.035) | 0.179 (0.164 to 0.193) | 0.1793, 0.1821, 0.1748 | yes |
| b | same-problem R@1 (all candidates), unrelated problem | 0.01547 | 0.011 (0.007 to 0.015) | 0.061 (0.050 to 0.067) | 0.0582, 0.0613, 0.0634 | yes |
| c | pass-vs-fail accuracy, all failing programs, target problem | 0.50000 | 0.640 (0.629 to 0.650) | 0.841 (0.833 to 0.849) | 0.8416, 0.8403, 0.8409 | yes |
| c | pass-vs-fail accuracy, all failing programs, unrelated problem | 0.50000 | 0.502 (0.491 to 0.514) | 0.707 (0.691 to 0.713) | 0.7019, 0.7010, 0.7170 | yes |
| d | pass-vs-fail accuracy, lineage-matched, target problem | 0.50000 | 0.568 (0.555 to 0.581) | 0.652 (0.639 to 0.664) | single run | yes |
| d | pass-vs-fail accuracy, lineage-matched, unrelated problem | 0.50000 | 0.492 (0.478 to 0.505) | 0.596 (0.587 to 0.606) | single run | yes |

## Table S2B. Figure 4: the complete table of gate 13 (the ablation arms and the four alternative architectures)

Epoch 3 is the primary epoch. Metric names: pass-vs-fail accuracy (lineage-matched) is the *level 3* of the gate tables (chance 0.5); the single-token and library tolerance AUCs are *level 4*; program to problem R@1 is the retrieval of the right problem among 512 for a program (Figure 4d). The program-only head (1-body) arm cannot rank problems for a program: its program-to-problem R@1 is 0.000 by the tie rule of the evaluation (a hit needs a score strictly above every decoy), not a measured ranking. Source: results/gate13/gate13_tables.md; every arm is also in source_data/P3/fig4_data.csv.

### Primary epoch (3): mean over three seeds, 95% bootstrap interval over held-out problems

| Arm | seeds | pass-vs-fail accuracy (lineage-matched) | solved at the first call | calls to the first correct | single-token edit tolerance (AUC) | library edit tolerance (AUC) | problem to program R@10 | program to problem R@1 | accuracy with an unrelated problem |
|---|---|---|---|---|---|---|---|---|---|
| codeTLM (full) | 3 | 0.653 (0.641 to 0.666) | 0.511 (0.492 to 0.530) | 1.698 (1.649 to 1.745) | 0.897 (0.893 to 0.901) | 0.665 (0.657 to 0.673) | 0.941 (0.933 to 0.949) | 0.868 (0.855 to 0.879) | 0.596 (0.587 to 0.606) |
| pointwise head | 3 | 0.637 (0.625 to 0.649) | 0.472 (0.455 to 0.489) | 1.868 (1.815 to 1.925) | 0.884 (0.880 to 0.888) | 0.671 (0.665 to 0.678) | 0.976 (0.970 to 0.980) | 0.795 (0.779 to 0.811) | 0.557 (0.549 to 0.566) |
| no failing negatives | 3 | 0.574 (0.562 to 0.586) | 0.360 (0.343 to 0.376) | 2.394 (2.328 to 2.462) | 0.539 (0.532 to 0.545) | 0.515 (0.509 to 0.522) | 0.990 (0.986 to 0.993) | 0.874 (0.862 to 0.888) | 0.497 (0.490 to 0.505) |
| one direction | 3 | 0.649 (0.638 to 0.662) | 0.510 (0.491 to 0.527) | 1.695 (1.648 to 1.748) | 0.888 (0.883 to 0.892) | 0.651 (0.643 to 0.658) | 0.887 (0.876 to 0.898) | 0.803 (0.788 to 0.818) | 0.586 (0.576 to 0.596) |
| fixed temperature | 3 | 0.652 (0.639 to 0.664) | 0.511 (0.493 to 0.528) | 1.697 (1.648 to 1.744) | 0.897 (0.892 to 0.900) | 0.665 (0.658 to 0.673) | 0.942 (0.934 to 0.949) | 0.870 (0.856 to 0.883) | 0.596 (0.587 to 0.606) |
| no basin | 3 | 0.655 (0.643 to 0.668) | 0.496 (0.478 to 0.514) | 1.765 (1.714 to 1.818) | 0.854 (0.849 to 0.858) | 0.608 (0.600 to 0.615) | 0.959 (0.954 to 0.966) | 0.834 (0.820 to 0.847) | 0.583 (0.575 to 0.593) |

| Arm | seeds | pass-vs-fail accuracy (lineage-matched) | solved at the first call | calls to the first correct | single-token edit tolerance (AUC) | library edit tolerance (AUC) | problem to program R@10 | program to problem R@1 | accuracy with an unrelated problem |
|---|---|---|---|---|---|---|---|---|---|
| no verifier labels | 3 | 0.585 (0.574 to 0.598) | 0.383 (0.365 to 0.401) | 2.324 (2.260 to 2.391) | 0.588 (0.582 to 0.594) | 0.536 (0.529 to 0.542) | 0.990 (0.987 to 0.993) | 0.879 (0.868 to 0.891) | 0.509 (0.502 to 0.517) |
| no certified filter | 3 | 0.640 (0.627 to 0.652) | 0.498 (0.480 to 0.517) | 1.745 (1.695 to 1.795) | 0.855 (0.851 to 0.859) | 0.638 (0.631 to 0.646) | 0.976 (0.972 to 0.981) | 0.867 (0.854 to 0.880) | 0.563 (0.555 to 0.572) |
| no variant positives | 3 | 0.651 (0.638 to 0.663) | 0.515 (0.497 to 0.533) | 1.682 (1.634 to 1.733) | 0.789 (0.784 to 0.795) | 0.590 (0.582 to 0.596) | 0.946 (0.939 to 0.953) | 0.858 (0.845 to 0.873) | 0.576 (0.567 to 0.585) |
| CLIP-like | 3 | 0.550 (0.539 to 0.561) | 0.279 (0.263 to 0.295) | 2.924 (2.847 to 3.004) | 0.473 (0.467 to 0.480) | 0.508 (0.502 to 0.514) | 0.989 (0.985 to 0.992) | 0.831 (0.816 to 0.846) | 0.488 (0.480 to 0.495) |
| CLM-like | 3 | 0.542 (0.531 to 0.555) | 0.269 (0.253 to 0.283) | 2.996 (2.917 to 3.077) | 0.493 (0.487 to 0.499) | 0.514 (0.509 to 0.519) | 0.988 (0.984 to 0.992) | 0.799 (0.785 to 0.814) | 0.486 (0.479 to 0.494) |
| EBT-like | 3 | 0.514 (0.505 to 0.523) | 0.260 (0.245 to 0.275) | 3.156 (3.082 to 3.235) | 0.483 (0.477 to 0.489) | 0.504 (0.499 to 0.508) | 0.962 (0.956 to 0.968) | 0.602 (0.586 to 0.619) | 0.445 (0.437 to 0.455) |
| JEPA-like | 3 | 0.531 (0.518 to 0.543) | 0.237 (0.219 to 0.253) | 3.356 (3.264 to 3.450) | 0.606 (0.600 to 0.613) | 0.533 (0.527 to 0.540) | 0.863 (0.851 to 0.876) | 0.634 (0.614 to 0.655) | 0.493 (0.485 to 0.502) |
| program-only head (1-body) | 3 | 0.666 (0.653 to 0.678) | 0.512 (0.495 to 0.530) | 1.692 (1.641 to 1.742) | 0.913 (0.909 to 0.917) | 0.694 (0.686 to 0.700) | 0.017 (0.014 to 0.020) | 0.000 (0.000 to 0.000) | 0.666 (0.655 to 0.678) |
| frozen Qwen-7B (no training) | 1 | 0.568 (0.555 to 0.581) | 0.313 (0.295 to 0.330) | 2.725 (2.645 to 2.809) | 0.610 (0.603 to 0.618) | 0.537 (0.530 to 0.545) | 0.955 (0.945 to 0.964) | 0.751 (0.731 to 0.771) | 0.492 (0.478 to 0.505) |
| autoregressive reference, conditional likelihood | 1 | 0.617 (0.604 to 0.629) | 0.246 (0.227 to 0.264) | 4.087 (3.966 to 4.202) | 0.691 (0.686 to 0.696) | 0.565 (0.558 to 0.571) | 0.005 (0.002 to 0.008) | 0.000 (0.000 to 0.000) | 0.617 (0.603 to 0.629) |
| autoregressive reference, log-likelihood ratio | 1 | 0.503 (0.491 to 0.515) | 0.360 (0.345 to 0.375) | 2.225 (2.167 to 2.278) | 0.506 (0.500 to 0.511) | 0.508 (0.502 to 0.514) | 0.050 (0.041 to 0.061) | 0.000 (0.000 to 0.000) | 0.503 (0.490 to 0.516) |
| autoregressive reference, per-token | 1 | 0.612 (0.601 to 0.626) | 0.279 (0.261 to 0.298) | 3.072 (2.986 to 3.165) | 0.692 (0.686 to 0.697) | 0.566 (0.559 to 0.573) | 0.013 (0.009 to 0.017) | 0.000 (0.000 to 0.000) | 0.612 (0.599 to 0.626) |

Reference rows: (random order, calls): 3.274 (3.213 to 3.341); (random order, solved at the first call): 0.258 (0.243 to 0.272); (oracle, calls): 1.000 (1.000 to 1.000); (oracle, solved at the first call): 0.693 (0.676 to 0.710).

### Epoch 5: mean over three seeds, 95% bootstrap interval over held-out problems

| Arm | seeds | pass-vs-fail accuracy (lineage-matched) | solved at the first call | calls to the first correct | single-token edit tolerance (AUC) | library edit tolerance (AUC) | problem to program R@10 | program to problem R@1 | accuracy with an unrelated problem |
|---|---|---|---|---|---|---|---|---|---|
| codeTLM (full) | 3 | 0.662 (0.650 to 0.673) | 0.511 (0.492 to 0.529) | 1.694 (1.644 to 1.742) | 0.906 (0.902 to 0.910) | 0.674 (0.667 to 0.680) | 0.934 (0.925 to 0.942) | 0.883 (0.870 to 0.895) | 0.609 (0.599 to 0.618) |
| pointwise head | 3 | 0.643 (0.630 to 0.655) | 0.479 (0.462 to 0.496) | 1.825 (1.773 to 1.879) | 0.894 (0.890 to 0.898) | 0.678 (0.671 to 0.685) | 0.982 (0.976 to 0.986) | 0.832 (0.819 to 0.847) | 0.564 (0.556 to 0.573) |
| no failing negatives | 3 | 0.574 (0.561 to 0.586) | 0.361 (0.343 to 0.377) | 2.389 (2.327 to 2.456) | 0.544 (0.538 to 0.550) | 0.515 (0.509 to 0.522) | 0.992 (0.989 to 0.994) | 0.890 (0.877 to 0.902) | 0.498 (0.490 to 0.506) |
| one direction | 3 | 0.662 (0.650 to 0.675) | 0.513 (0.494 to 0.532) | 1.694 (1.646 to 1.742) | 0.893 (0.888 to 0.897) | 0.653 (0.645 to 0.661) | 0.880 (0.870 to 0.891) | 0.821 (0.806 to 0.834) | 0.596 (0.587 to 0.606) |
| fixed temperature | 3 | 0.661 (0.648 to 0.673) | 0.512 (0.494 to 0.530) | 1.690 (1.642 to 1.734) | 0.906 (0.903 to 0.910) | 0.674 (0.667 to 0.681) | 0.933 (0.924 to 0.942) | 0.885 (0.873 to 0.897) | 0.610 (0.599 to 0.620) |
| no basin | 3 | 0.665 (0.653 to 0.677) | 0.503 (0.485 to 0.521) | 1.737 (1.683 to 1.787) | 0.858 (0.854 to 0.863) | 0.610 (0.603 to 0.617) | 0.960 (0.953 to 0.966) | 0.856 (0.843 to 0.870) | 0.591 (0.583 to 0.601) |
| no verifier labels | 3 | 0.603 (0.590 to 0.615) | 0.407 (0.389 to 0.425) | 2.220 (2.151 to 2.289) | 0.662 (0.656 to 0.669) | 0.552 (0.546 to 0.558) | 0.991 (0.988 to 0.994) | 0.899 (0.888 to 0.909) | 0.518 (0.510 to 0.526) |
| no certified filter | 3 | 0.651 (0.639 to 0.663) | 0.504 (0.487 to 0.523) | 1.718 (1.665 to 1.770) | 0.864 (0.860 to 0.868) | 0.646 (0.638 to 0.654) | 0.973 (0.968 to 0.978) | 0.886 (0.873 to 0.897) | 0.587 (0.577 to 0.597) |

| Arm | seeds | pass-vs-fail accuracy (lineage-matched) | solved at the first call | calls to the first correct | single-token edit tolerance (AUC) | library edit tolerance (AUC) | problem to program R@10 | program to problem R@1 | accuracy with an unrelated problem |
|---|---|---|---|---|---|---|---|---|---|
| no variant positives | 3 | 0.662 (0.650 to 0.674) | 0.519 (0.501 to 0.537) | 1.669 (1.623 to 1.718) | 0.814 (0.809 to 0.818) | 0.597 (0.590 to 0.604) | 0.946 (0.938 to 0.953) | 0.872 (0.859 to 0.884) | 0.589 (0.579 to 0.598) |
| CLIP-like | 3 | 0.544 (0.533 to 0.555) | 0.285 (0.269 to 0.302) | 2.861 (2.789 to 2.934) | 0.465 (0.459 to 0.472) | 0.505 (0.499 to 0.511) | 0.993 (0.990 to 0.996) | 0.863 (0.851 to 0.876) | 0.482 (0.474 to 0.490) |
| CLM-like | 3 | 0.544 (0.533 to 0.556) | 0.271 (0.255 to 0.287) | 2.998 (2.926 to 3.078) | 0.470 (0.464 to 0.476) | 0.508 (0.502 to 0.513) | 0.992 (0.989 to 0.995) | 0.844 (0.830 to 0.857) | 0.483 (0.476 to 0.490) |
| EBT-like | 3 | 0.515 (0.505 to 0.525) | 0.262 (0.248 to 0.277) | 3.108 (3.036 to 3.187) | 0.454 (0.448 to 0.459) | 0.499 (0.494 to 0.504) | 0.972 (0.966 to 0.977) | 0.647 (0.631 to 0.662) | 0.441 (0.431 to 0.450) |
| JEPA-like | 3 | 0.537 (0.524 to 0.549) | 0.238 (0.220 to 0.255) | 3.395 (3.307 to 3.484) | 0.618 (0.612 to 0.625) | 0.537 (0.530 to 0.543) | 0.896 (0.884 to 0.909) | 0.694 (0.676 to 0.712) | 0.493 (0.485 to 0.501) |
| program-only head (1-body) | 3 | 0.665 (0.653 to 0.678) | 0.509 (0.490 to 0.527) | 1.698 (1.647 to 1.747) | 0.917 (0.913 to 0.920) | 0.701 (0.694 to 0.709) | 0.021 (0.017 to 0.025) | 0.000 (0.000 to 0.000) | 0.665 (0.652 to 0.676) |

### Epoch 10: mean over three seeds, 95% bootstrap interval over held-out problems

| Arm | seeds | pass-vs-fail accuracy (lineage-matched) | solved at the first call | calls to the first correct | single-token edit tolerance (AUC) | library edit tolerance (AUC) | problem to program R@10 | program to problem R@1 | accuracy with an unrelated problem |
|---|---|---|---|---|---|---|---|---|---|
| codeTLM (full) | 3 | 0.669 (0.656 to 0.681) | 0.514 (0.497 to 0.533) | 1.684 (1.638 to 1.733) | 0.911 (0.907 to 0.915) | 0.679 (0.671 to 0.686) | 0.916 (0.907 to 0.927) | 0.893 (0.881 to 0.904) | 0.619 (0.609 to 0.629) |
| pointwise head | 3 | 0.647 (0.635 to 0.660) | 0.483 (0.466 to 0.501) | 1.804 (1.750 to 1.856) | 0.900 (0.896 to 0.904) | 0.685 (0.678 to 0.692) | 0.984 (0.980 to 0.988) | 0.851 (0.837 to 0.865) | 0.572 (0.563 to 0.580) |
| no failing negatives | 3 | 0.574 (0.561 to 0.586) | 0.363 (0.347 to 0.381) | 2.381 (2.313 to 2.451) | 0.545 (0.539 to 0.551) | 0.515 (0.509 to 0.520) | 0.992 (0.989 to 0.995) | 0.898 (0.885 to 0.910) | 0.496 (0.489 to 0.504) |
| one direction | 3 | 0.670 (0.659 to 0.683) | 0.516 (0.497 to 0.535) | 1.690 (1.640 to 1.744) | 0.896 (0.892 to 0.900) | 0.655 (0.647 to 0.662) | 0.855 (0.843 to 0.868) | 0.832 (0.818 to 0.844) | 0.608 (0.598 to 0.618) |
| fixed temperature | 3 | 0.668 (0.655 to 0.680) | 0.515 (0.497 to 0.534) | 1.678 (1.627 to 1.727) | 0.911 (0.907 to 0.915) | 0.680 (0.673 to 0.687) | 0.916 (0.906 to 0.925) | 0.895 (0.882 to 0.906) | 0.620 (0.610 to 0.632) |
| no basin | 3 | 0.671 (0.659 to 0.683) | 0.504 (0.486 to 0.522) | 1.739 (1.688 to 1.789) | 0.863 (0.859 to 0.867) | 0.612 (0.604 to 0.619) | 0.961 (0.954 to 0.967) | 0.872 (0.859 to 0.884) | 0.597 (0.587 to 0.607) |
| no verifier labels | 3 | 0.616 (0.604 to 0.629) | 0.439 (0.421 to 0.457) | 2.071 (2.006 to 2.132) | 0.726 (0.720 to 0.732) | 0.562 (0.555 to 0.569) | 0.992 (0.989 to 0.994) | 0.914 (0.904 to 0.925) | 0.530 (0.522 to 0.538) |
| no certified filter | 3 | 0.666 (0.653 to 0.679) | 0.510 (0.490 to 0.527) | 1.705 (1.654 to 1.758) | 0.864 (0.860 to 0.869) | 0.650 (0.643 to 0.657) | 0.968 (0.963 to 0.974) | 0.892 (0.879 to 0.903) | 0.605 (0.595 to 0.614) |
| no variant positives | 3 | 0.671 (0.659 to 0.683) | 0.525 (0.507 to 0.544) | 1.653 (1.601 to 1.704) | 0.829 (0.824 to 0.834) | 0.600 (0.593 to 0.607) | 0.937 (0.928 to 0.944) | 0.881 (0.869 to 0.893) | 0.599 (0.590 to 0.609) |
| CLIP-like | 3 | 0.542 (0.530 to 0.555) | 0.279 (0.262 to 0.297) | 2.909 (2.829 to 2.990) | 0.442 (0.436 to 0.449) | 0.502 (0.496 to 0.508) | 0.996 (0.993 to 0.998) | 0.889 (0.876 to 0.899) | 0.477 (0.469 to 0.485) |
| CLM-like | 3 | 0.533 (0.522 to 0.544) | 0.262 (0.247 to 0.277) | 3.055 (2.977 to 3.137) | 0.428 (0.421 to 0.433) | 0.500 (0.494 to 0.506) | 0.995 (0.993 to 0.997) | 0.880 (0.868 to 0.893) | 0.475 (0.467 to 0.483) |
| EBT-like | 3 | 0.507 (0.497 to 0.516) | 0.256 (0.241 to 0.271) | 3.149 (3.071 to 3.229) | 0.472 (0.466 to 0.478) | 0.503 (0.498 to 0.508) | 0.983 (0.978 to 0.987) | 0.682 (0.666 to 0.698) | 0.440 (0.431 to 0.449) |
| JEPA-like | 3 | 0.536 (0.525 to 0.551) | 0.245 (0.229 to 0.262) | 3.305 (3.213 to 3.398) | 0.617 (0.610 to 0.624) | 0.537 (0.530 to 0.544) | 0.917 (0.907 to 0.928) | 0.720 (0.701 to 0.739) | 0.492 (0.483 to 0.499) |
| program-only head (1-body) | 3 | 0.668 (0.656 to 0.680) | 0.513 (0.494 to 0.532) | 1.688 (1.637 to 1.739) | 0.920 (0.915 to 0.923) | 0.709 (0.702 to 0.716) | 0.016 (0.013 to 0.020) | 0.000 (0.000 to 0.000) | 0.668 (0.656 to 0.681) |

### Difference to the full model at epoch 3 (paired bootstrap over held-out problems; positive means the arm is higher than full)

| Arm | pass-vs-fail accuracy (lineage-matched) | solved at the first call | calls to the first correct | single-token edit tolerance (AUC) | library edit tolerance (AUC) |
|---|---|---|---|---|---|
| pointwise head | -0.016 (-0.023 to -0.009) | -0.039 (-0.043 to -0.034) | 0.170 (0.143 to 0.197) | -0.013 (-0.015 to -0.011) | 0.007 (0.004 to 0.009) |
| no failing negatives | -0.079 (-0.091 to -0.068) | -0.151 (-0.161 to -0.142) | 0.696 (0.640 to 0.750) | -0.358 (-0.365 to -0.352) | -0.150 (-0.157 to -0.142) |
| one direction | -0.004 (-0.007 to -0.000) | -0.001 (-0.003 to 0.000) | -0.003 (-0.012 to 0.007) | -0.009 (-0.010 to -0.008) | -0.014 (-0.015 to -0.012) |
| fixed temperature | -0.001 (-0.002 to -0.000) | 0.000 (-0.000 to 0.000) | -0.001 (-0.002 to 0.000) | -0.000 (-0.000 to -0.000) | 0.000 (0.000 to 0.000) |
| no basin | 0.002 (-0.005 to 0.009) | -0.015 (-0.019 to -0.012) | 0.068 (0.046 to 0.088) | -0.043 (-0.045 to -0.042) | -0.057 (-0.060 to -0.053) |
| no verifier labels | -0.068 (-0.078 to -0.057) | -0.128 (-0.137 to -0.120) | 0.626 (0.576 to 0.676) | -0.309 (-0.315 to -0.302) | -0.129 (-0.137 to -0.122) |
| no certified filter | -0.013 (-0.018 to -0.008) | -0.013 (-0.015 to -0.010) | 0.047 (0.033 to 0.061) | -0.042 (-0.043 to -0.040) | -0.026 (-0.029 to -0.024) |
| no variant positives | -0.002 (-0.008 to 0.004) | 0.005 (0.002 to 0.007) | -0.016 (-0.029 to -0.002) | -0.108 (-0.111 to -0.104) | -0.075 (-0.081 to -0.070) |
| CLIP-like | -0.103 (-0.115 to -0.090) | -0.232 (-0.245 to -0.220) | 1.227 (1.155 to 1.300) | -0.424 (-0.431 to -0.416) | -0.157 (-0.164 to -0.148) |
| CLM-like | -0.111 (-0.124 to -0.099) | -0.242 (-0.254 to -0.229) | 1.299 (1.229 to 1.383) | -0.404 (-0.412 to -0.397) | -0.150 (-0.158 to -0.142) |
| EBT-like | -0.139 (-0.153 to -0.124) | -0.251 (-0.262 to -0.239) | 1.459 (1.377 to 1.532) | -0.414 (-0.420 to -0.406) | -0.161 (-0.169 to -0.152) |
| JEPA-like | -0.122 (-0.138 to -0.105) | -0.274 (-0.288 to -0.259) | 1.658 (1.572 to 1.748) | -0.291 (-0.298 to -0.284) | -0.131 (-0.139 to -0.124) |
| program-only head (1-body) | 0.013 (0.004 to 0.022) | 0.001 (-0.003 to 0.005) | -0.006 (-0.028 to 0.017) | 0.016 (0.014 to 0.018) | 0.029 (0.026 to 0.032) |
| frozen Qwen-7B (no training) | -0.085 (-0.099 to -0.071) | -0.198 (-0.209 to -0.185) | 1.027 (0.954 to 1.097) | -0.287 (-0.295 to -0.279) | -0.128 (-0.136 to -0.119) |
| autoregressive reference, conditional likelihood | -0.036 (-0.054 to -0.020) | -0.265 (-0.281 to -0.250) | 2.389 (2.264 to 2.509) | -0.206 (-0.212 to -0.200) | -0.100 (-0.106 to -0.093) |
| autoregressive reference, log-likelihood ratio | -0.150 (-0.166 to -0.133) | -0.151 (-0.161 to -0.142) | 0.527 (0.477 to 0.580) | -0.391 (-0.398 to -0.385) | -0.157 (-0.167 to -0.147) |
| autoregressive reference, per-token | -0.041 (-0.058 to -0.024) | -0.232 (-0.246 to -0.218) | 1.374 (1.282 to 1.464) | -0.205 (-0.211 to -0.199) | -0.099 (-0.106 to -0.092) |

## Table S2C. Figures 4 and S4: the specification test (gates 12b and 13b), every arm and every band

Reverse target deconvolution: a program of a held-out target problem that passes every test of its problem is scored against the target problem A (the held-out problem it was generated for) and against a decoy problem B that it does not solve (spec_diff = score(A, p) - score(B, p), scripts/gate13/gate13b_analyse.py, lines 2 to 4). The statistic is the share of decoy pairs in which the program scores higher with its own problem than with the decoy (ties count one half; chance 0.5), averaged over the pairs of a program, then over programs, then over problems; 95% bootstrap intervals over problems. Epoch 3; mean of three seeds (one run for the frozen and autoregressive references). The band at cosine >= 0.8 has 7 problems (primary set) and 10 (secondary set) and is listed but not read as a result. The slot-swap column replaces the target problem by an unrelated problem; it lies below 0.5 for the trained arms because the decoy problems are closer to the program than a random problem is, so it is not a null. The program-only head (1-body) arm is 0.5 by construction (it never sees the problem). Source: source_data/supp/figS4_data.csv; Figure S4 draws the rows marked plotted there.

### 2C.1 Decoy problems that the program fails completely (primary)

| Arm | all 40 decoys (20 nearest + 20 random) | nearest, problem cosine < 0.6 | nearest, cosine 0.6 to 0.7 | nearest, cosine 0.7 to 0.8 | nearest, cosine >= 0.8 (not read) | 20 random problems | slot swap: unrelated problem in place of the target | decoy problem (held-out) | decoy problem (in training) |
|---|---:|---:|---:|---:|---:|---:|---:|---:|---:|
| *problems* | 1,150 | 1,142 | 418 | 52 | 7 | 1,150 | 1,150 | 1,150 | 1,150 |
| codeTLM (full) | 0.989 (0.988 to 0.990) | 0.980 (0.978 to 0.983) | 0.942 (0.927 to 0.956) | 0.937 (0.894 to 0.973) | 0.981 (0.943 to 1.000) | 0.999 (0.998 to 0.999) | 0.293 (0.286 to 0.300) | 0.991 (0.989 to 0.993) | 0.989 (0.987 to 0.990) |
| pointwise head | 0.982 (0.980 to 0.984) | 0.967 (0.963 to 0.971) | 0.918 (0.901 to 0.934) | 0.890 (0.835 to 0.940) | 0.784 (0.543 to 0.975) | 0.998 (0.998 to 0.999) | 0.293 (0.286 to 0.299) | 0.984 (0.982 to 0.987) | 0.982 (0.980 to 0.984) |
| no failing negatives | 0.989 (0.988 to 0.991) | 0.981 (0.978 to 0.983) | 0.944 (0.929 to 0.958) | 0.923 (0.863 to 0.970) | 1.000 (1.000 to 1.000) | 0.999 (0.998 to 0.999) | 0.294 (0.288 to 0.301) | 0.991 (0.989 to 0.993) | 0.989 (0.988 to 0.990) |

| Arm | all 40 decoys (20 nearest + 20 random) | nearest, problem cosine < 0.6 | nearest, cosine 0.6 to 0.7 | nearest, cosine 0.7 to 0.8 | nearest, cosine >= 0.8 (not read) | 20 random problems | slot swap: unrelated problem in place of the target | decoy problem (held-out) | decoy problem (in training) |
|---|---|---|---|---|---|---|---|---|---|
| one direction | 0.983 (0.981 to 0.984) | 0.969 (0.966 to 0.972) | 0.925 (0.911 to 0.940) | 0.917 (0.874 to 0.958) | 0.937 (0.867 to 0.990) | 0.997 (0.996 to 0.998) | 0.293 (0.287 to 0.300) | 0.985 (0.983 to 0.988) | 0.982 (0.980 to 0.984) |
| fixed temperature | 0.989 (0.988 to 0.990) | 0.980 (0.978 to 0.983) | 0.942 (0.927 to 0.957) | 0.938 (0.891 to 0.974) | 0.990 (0.971 to 1.000) | 0.999 (0.998 to 0.999) | 0.293 (0.287 to 0.300) | 0.991 (0.989 to 0.993) | 0.989 (0.988 to 0.990) |
| no basin | 0.986 (0.985 to 0.988) | 0.975 (0.973 to 0.978) | 0.934 (0.919 to 0.948) | 0.939 (0.905 to 0.965) | 0.971 (0.943 to 0.990) | 0.998 (0.998 to 0.999) | 0.294 (0.288 to 0.302) | 0.988 (0.986 to 0.990) | 0.986 (0.985 to 0.988) |
| no verifier labels | 0.990 (0.989 to 0.992) | 0.983 (0.980 to 0.985) | 0.949 (0.934 to 0.962) | 0.926 (0.865 to 0.972) | 0.981 (0.943 to 1.000) | 0.999 (0.999 to 0.999) | 0.294 (0.287 to 0.300) | 0.992 (0.990 to 0.994) | 0.990 (0.989 to 0.991) |
| no certified filter | 0.989 (0.988 to 0.990) | 0.980 (0.978 to 0.982) | 0.943 (0.929 to 0.956) | 0.940 (0.896 to 0.976) | 0.981 (0.952 to 1.000) | 0.999 (0.998 to 0.999) | 0.293 (0.286 to 0.299) | 0.991 (0.990 to 0.993) | 0.989 (0.987 to 0.990) |
| no variant positives | 0.988 (0.987 to 0.990) | 0.979 (0.976 to 0.981) | 0.941 (0.926 to 0.955) | 0.934 (0.889 to 0.972) | 0.943 (0.867 to 0.990) | 0.999 (0.998 to 0.999) | 0.294 (0.287 to 0.300) | 0.990 (0.988 to 0.992) | 0.988 (0.987 to 0.989) |
| CLIP-like | 0.986 (0.985 to 0.988) | 0.975 (0.972 to 0.977) | 0.936 (0.921 to 0.950) | 0.919 (0.867 to 0.958) | 1.000 (1.000 to 1.000) | 0.999 (0.998 to 0.999) | 0.298 (0.291 to 0.305) | 0.988 (0.986 to 0.990) | 0.986 (0.984 to 0.987) |
| CLM-like | 0.984 (0.982 to 0.985) | 0.971 (0.967 to 0.974) | 0.928 (0.912 to 0.943) | 0.882 (0.821 to 0.935) | 0.933 (0.800 to 1.000) | 0.998 (0.998 to 0.999) | 0.298 (0.291 to 0.305) | 0.984 (0.982 to 0.987) | 0.984 (0.982 to 0.986) |
| EBT-like | 0.959 (0.956 to 0.962) | 0.922 (0.916 to 0.928) | 0.819 (0.797 to 0.838) | 0.756 (0.693 to 0.822) | 0.660 (0.505 to 0.813) | 0.997 (0.996 to 0.997) | 0.293 (0.286 to 0.300) | 0.960 (0.956 to 0.964) | 0.959 (0.957 to 0.962) |
| JEPA-like | 0.963 (0.959 to 0.967) | 0.935 (0.929 to 0.941) | 0.882 (0.862 to 0.901) | 0.863 (0.796 to 0.921) | 0.975 (0.943 to 1.000) | 0.991 (0.989 to 0.993) | 0.304 (0.298 to 0.312) | 0.965 (0.961 to 0.969) | 0.963 (0.959 to 0.967) |
| program-only head (1-body) | 0.500 (0.500 to 0.500) | 0.500 (0.500 to 0.500) | 0.500 (0.500 to 0.500) | 0.500 (0.500 to 0.500) | 0.500 (0.500 to 0.500) | 0.500 (0.500 to 0.500) | 0.500 (0.500 to 0.500) | 0.500 (0.500 to 0.500) | 0.500 (0.500 to 0.500) |
| frozen Qwen-7B (no training) | 0.976 (0.974 to 0.979) | 0.960 (0.955 to 0.964) | 0.926 (0.910 to 0.942) | 0.877 (0.802 to 0.942) | 0.724 (0.438 to 0.952) | 0.994 (0.992 to 0.995) | 0.300 (0.288 to 0.311) | 0.978 (0.974 to 0.981) | 0.976 (0.973 to 0.979) |
| autoregressive reference, conditional likelihood | 1.000 (1.000 to 1.000) | 1.000 (1.000 to 1.000) | 0.999 (0.998 to 1.000) | 1.000 (1.000 to 1.000) | 1.000 (1.000 to 1.000) | 1.000 (1.000 to 1.000) | n/a | 1.000 (1.000 to 1.000) | 1.000 (1.000 to 1.000) |
| autoregressive reference, log-likelihood ratio | 1.000 (1.000 to 1.000) | 1.000 (1.000 to 1.000) | 0.999 (0.998 to 1.000) | 1.000 (1.000 to 1.000) | 1.000 (1.000 to 1.000) | 1.000 (1.000 to 1.000) | n/a | 1.000 (1.000 to 1.000) | 1.000 (1.000 to 1.000) |
| autoregressive reference, per-token | 1.000 (1.000 to 1.000) | 1.000 (1.000 to 1.000) | 0.999 (0.998 to 1.000) | 1.000 (1.000 to 1.000) | 1.000 (1.000 to 1.000) | 1.000 (1.000 to 1.000) | n/a | 1.000 (1.000 to 1.000) | 1.000 (1.000 to 1.000) |

### 2C.2 Decoy problems that the program partly passes (secondary)

| Arm | all 40 decoys (20 nearest + 20 random) | nearest, problem cosine < 0.6 | nearest, cosine 0.6 to 0.7 | nearest, cosine 0.7 to 0.8 | nearest, cosine >= 0.8 (not read) | 20 random problems | slot swap: unrelated problem in place of the target | decoy problem (held-out) | decoy problem (in training) |
|---|---|---|---|---|---|---|---|---|---|
| *problems* | 869 | 713 | 163 | 24 | 10 | 768 | 869 | 595 | 840 |
| codeTLM (full) | 0.961 (0.954 to 0.967) | 0.952 (0.943 to 0.961) | 0.937 (0.910 to 0.960) | 0.775 (0.643 to 0.885) | 0.542 (0.287 to 0.768) | 0.995 (0.992 to 0.998) | 0.182 (0.170 to 0.195) | 0.973 (0.964 to 0.981) | 0.965 (0.958 to 0.971) |
| pointwise head | 0.950 (0.943 to 0.958) | 0.933 (0.921 to 0.944) | 0.912 (0.882 to 0.939) | 0.741 (0.613 to 0.856) | 0.568 (0.300 to 0.827) | 0.995 (0.992 to 0.997) | 0.179 (0.166 to 0.193) | 0.967 (0.957 to 0.975) | 0.953 (0.946 to 0.960) |
| no failing negatives | 0.959 (0.951 to 0.966) | 0.948 (0.938 to 0.959) | 0.941 (0.917 to 0.964) | 0.839 (0.733 to 0.933) | 0.483 (0.247 to 0.720) | 0.995 (0.992 to 0.998) | 0.180 (0.167 to 0.193) | 0.972 (0.962 to 0.980) | 0.963 (0.956 to 0.970) |
| one direction | 0.947 (0.939 to 0.955) | 0.934 (0.923 to 0.945) | 0.916 (0.888 to 0.943) | 0.726 (0.589 to 0.842) | 0.502 (0.292 to 0.733) | 0.993 (0.990 to 0.996) | 0.184 (0.172 to 0.196) | 0.967 (0.958 to 0.976) | 0.951 (0.944 to 0.959) |
| fixed temperature | 0.961 (0.954 to 0.967) | 0.952 (0.942 to 0.962) | 0.938 (0.913 to 0.961) | 0.772 (0.633 to 0.895) | 0.535 (0.290 to 0.780) | 0.995 (0.992 to 0.998) | 0.182 (0.170 to 0.195) | 0.973 (0.964 to 0.981) | 0.965 (0.958 to 0.972) |

| Arm | all 40 decoys (20 nearest + 20 random) | nearest, problem cosine < 0.6 | nearest, cosine 0.6 to 0.7 | nearest, cosine 0.7 to 0.8 | nearest, cosine >= 0.8 (not read) | 20 random problems | slot swap: unrelated problem in place of the target | decoy problem (held-out) | decoy problem (in training) |
|---|---|---|---|---|---|---|---|---|---|
| no basin | 0.958 (0.950 to 0.965) | 0.947 (0.937 to 0.956) | 0.931 (0.906 to 0.956) | 0.763 (0.641 to 0.872) | 0.540 (0.307 to 0.753) | 0.995 (0.992 to 0.997) | 0.185 (0.172 to 0.198) | 0.969 (0.960 to 0.977) | 0.963 (0.956 to 0.969) |
| no verifier labels | 0.963 (0.955 to 0.969) | 0.955 (0.945 to 0.963) | 0.939 (0.913 to 0.960) | 0.816 (0.700 to 0.920) | 0.567 (0.327 to 0.793) | 0.996 (0.994 to 0.998) | 0.176 (0.163 to 0.188) | 0.974 (0.965 to 0.982) | 0.967 (0.961 to 0.973) |
| no certified filter | 0.961 (0.953 to 0.968) | 0.952 (0.942 to 0.961) | 0.934 (0.907 to 0.959) | 0.798 (0.674 to 0.924) | 0.508 (0.260 to 0.767) | 0.996 (0.993 to 0.998) | 0.181 (0.168 to 0.193) | 0.973 (0.964 to 0.982) | 0.965 (0.958 to 0.972) |
| no variant positives | 0.961 (0.953 to 0.968) | 0.951 (0.941 to 0.960) | 0.931 (0.903 to 0.957) | 0.780 (0.667 to 0.889) | 0.575 (0.360 to 0.793) | 0.995 (0.992 to 0.997) | 0.181 (0.169 to 0.193) | 0.975 (0.965 to 0.983) | 0.965 (0.958 to 0.972) |
| CLIP-like | 0.953 (0.945 to 0.961) | 0.942 (0.932 to 0.952) | 0.938 (0.915 to 0.957) | 0.801 (0.699 to 0.897) | 0.497 (0.273 to 0.730) | 0.994 (0.990 to 0.997) | 0.178 (0.166 to 0.190) | 0.969 (0.960 to 0.978) | 0.958 (0.951 to 0.965) |
| CLM-like | 0.948 (0.940 to 0.955) | 0.932 (0.921 to 0.941) | 0.915 (0.884 to 0.942) | 0.749 (0.643 to 0.850) | 0.535 (0.330 to 0.727) | 0.993 (0.988 to 0.996) | 0.181 (0.168 to 0.194) | 0.965 (0.956 to 0.974) | 0.952 (0.944 to 0.959) |
| EBT-like | 0.913 (0.904 to 0.923) | 0.886 (0.874 to 0.897) | 0.798 (0.758 to 0.836) | 0.601 (0.480 to 0.727) | 0.547 (0.313 to 0.767) | 0.988 (0.984 to 0.992) | 0.185 (0.172 to 0.199) | 0.932 (0.919 to 0.945) | 0.919 (0.910 to 0.928) |
| JEPA-like | 0.923 (0.914 to 0.933) | 0.900 (0.887 to 0.913) | 0.867 (0.827 to 0.904) | 0.728 (0.592 to 0.852) | 0.630 (0.413 to 0.840) | 0.977 (0.970 to 0.984) | 0.199 (0.186 to 0.211) | 0.946 (0.933 to 0.958) | 0.925 (0.914 to 0.935) |
| program-only head (1-body) | 0.500 (0.500 to 0.500) | 0.500 (0.500 to 0.500) | 0.500 (0.500 to 0.500) | 0.500 (0.500 to 0.500) | 0.500 (0.500 to 0.500) | 0.500 (0.500 to 0.500) | 0.500 (0.500 to 0.500) | 0.500 (0.500 to 0.500) | 0.500 (0.500 to 0.500) |
| frozen Qwen-7B (no training) | 0.949 (0.941 to 0.958) | 0.935 (0.922 to 0.946) | 0.908 (0.868 to 0.940) | 0.774 (0.636 to 0.892) | 0.700 (0.400 to 1.000) | 0.988 (0.982 to 0.993) | 0.199 (0.182 to 0.216) | 0.961 (0.947 to 0.973) | 0.952 (0.942 to 0.960) |
| autoregressive reference, conditional likelihood | 0.995 (0.992 to 0.998) | 0.999 (0.997 to 1.000) | 0.996 (0.990 to 1.000) | 0.975 (0.933 to 1.000) | 0.620 (0.340 to 0.880) | 1.000 (0.999 to 1.000) | n/a | 0.993 (0.987 to 0.998) | 0.999 (0.997 to 1.000) |
| autoregressive reference, log-likelihood ratio | 0.995 (0.991 to 0.998) | 0.999 (0.997 to 1.000) | 0.996 (0.990 to 1.000) | 0.975 (0.942 to 1.000) | 0.620 (0.360 to 0.900) | 1.000 (0.999 to 1.000) | n/a | 0.993 (0.987 to 0.998) | 0.999 (0.997 to 1.000) |
| autoregressive reference, per-token | 0.995 (0.991 to 0.998) | 0.999 (0.997 to 1.000) | 0.996 (0.991 to 1.000) | 0.975 (0.933 to 1.000) | 0.620 (0.360 to 0.880) | 1.000 (0.999 to 1.000) | n/a | 0.993 (0.987 to 0.998) | 0.999 (0.997 to 1.000) |

**Reconciliation.** Every one of the 148 rows of figS4_data.csv with plotted = ST2 is a cell of tables 2C.1 and 2C.2 (the script stops if a row is not consumed); the rows drawn in Figure S4 are in the same cells. All 12 rows of fig3_data.csv are in table 2A; all arms and the reference rows of gate13_tables.md epoch 3, 5 and 10 are in table 2B.

# Supplementary Table S3 | Ranker scaling grid, forms of the curve and diversity regression

Supports Figure 5 and Figure S5.

## Table S3A. Pass-vs-fail accuracy (lineage-matched) by number of training problems and cap of passing programs per problem (Figure 5a, b)

Mean of three seeds, 95% interval over the held-out problems (1,150; level 3 is defined for 1,135 of them), gradient-step-matched training; each cell lists the number of programs in the training table. Caps 2 and 8 are not drawn in Figure 5. Reference without training (frozen Qwen-7B): 0.568 (0.555 to 0.581). Source: source_data/P4/fig5_data.csv panels a and b (panel b repeats panel a against programs).

| Training problems | cap of 1 passing programs per problem | cap of 2 passing programs per problem | cap of 4 passing programs per problem | cap of 8 passing programs per problem | cap of 16 passing programs per problem |
|---|---|---|---|---|---|
| 251 | 0.6140 (0.6020 to 0.6260); 251 programs | 0.6230 (0.6100 to 0.6360); 470 programs | 0.6240 (0.6120 to 0.6360); 847 programs | 0.6320 (0.6190 to 0.6450); 1,486 programs | 0.6350 (0.6230 to 0.6470); 2,448 programs |
| 500 | 0.6240 (0.6120 to 0.6350); 500 programs | 0.6300 (0.6180 to 0.6410); 941 programs | 0.6340 (0.6220 to 0.6460); 1,717 programs | 0.6420 (0.6280 to 0.6530); 3,059 programs | 0.6420 (0.6310 to 0.6550); 5,095 programs |
| 1,000 | 0.6300 (0.6170 to 0.6410); 1,000 programs | 0.6440 (0.6310 to 0.6560); 1,904 programs | 0.6430 (0.6310 to 0.6550); 3,548 programs | 0.6500 (0.6370 to 0.6620); 6,483 programs | 0.6540 (0.6410 to 0.6660); 11,243 programs |
| 2,000 | 0.6420 (0.6300 to 0.6540); 2,000 programs | 0.6510 (0.6380 to 0.6620); 3,809 programs | 0.6490 (0.6360 to 0.6620); 7,121 programs | 0.6500 (0.6370 to 0.6630); 12,949 programs | 0.6510 (0.6380 to 0.6630); 22,001 programs |
| 4,000 | 0.6540 (0.6420 to 0.6650); 4,000 programs | 0.6550 (0.6430 to 0.6690); 7,614 programs | 0.6500 (0.6370 to 0.6630); 14,176 programs | 0.6530 (0.6410 to 0.6660); 25,608 programs | 0.6520 (0.6390 to 0.6650); 42,864 programs |
| 5,808 | 0.6540 (0.6430 to 0.6670); 5,808 programs | 0.6590 (0.6470 to 0.6720); 11,067 programs | 0.6520 (0.6400 to 0.6640); 20,586 programs | 0.6520 (0.6390 to 0.6650); 36,973 programs | 0.6510 (0.6380 to 0.6630); 61,514 programs |

## Table S3B. The three encoder sizes (Figure 5c)

| Encoder | Training problems | Pass-vs-fail accuracy (95% interval) | Drawn in Figure 5 |
|---|---|---|---|
| 1.5B | no training (frozen encoder) | 0.548 (no interval) | yes |
| 1.5B | 251 problems | 0.592 (0.581 to 0.604) | yes |
| 1.5B | 1,000 problems | 0.609 (0.597 to 0.621) | no (this table) |
| 1.5B | 4,000 problems | 0.621 (0.609 to 0.633) | no (this table) |
| 1.5B | 5,808 problems | 0.620 (0.608 to 0.633) | yes |
| 7B | no training (frozen encoder) | 0.568 (0.555 to 0.581) | yes |
| 7B | 251 problems | 0.624 (0.612 to 0.637) | yes |
| 7B | 1,000 problems | 0.643 (0.630 to 0.654) | no (this table) |
| 7B | 4,000 problems | 0.650 (0.637 to 0.662) | no (this table) |
| 7B | 5,808 problems | 0.652 (0.639 to 0.664) | yes |
| 32B | no training (frozen encoder) | 0.565 (no interval) | yes |
| 32B | 251 problems | 0.608 (0.596 to 0.620) | yes |
| 32B | 1,000 problems | 0.628 (0.616 to 0.640) | no (this table) |
| 32B | 4,000 problems | 0.638 (0.625 to 0.649) | no (this table) |
| 32B | 5,808 problems | 0.640 (0.628 to 0.652) | yes |

## Table S3C. All cells of gate 16

Endpoint against the arm no variant positives of gate 13 (level 3, per problem, epoch 3): largest absolute difference over seeds 0.000000, 0.000000, 0.000000

### Level 3 and the secondary metrics by cell, mode steps (mean of seeds; 95% interval over problems)

| Cell | problems | pairs | seeds | level 3 | solved at the first call | calls | spec 0.6 to 0.7 | spec 0.7 to 0.8 | ID, in the cell | ID, not in the cell | level 3 far | level 3 near | seconds per run |
|---|---|---|---|---|---|---|---|---|---|---|---|---|---|
| A250_K1 | 251 | 251 | 3 | 0.614 (0.602 to 0.626) | 0.461 | 1.981 | 0.687 | 0.663 | 0.835 | 0.757 | 0.606 | 0.627 | 6 |

| Cell | problems | pairs | seeds | level 3 | solved at the first call | calls | spec 0.6 to 0.7 | spec 0.7 to 0.8 | ID, in the cell | ID, not in the cell | level 3 far | level 3 near | seconds per run |
|---|---|---|---|---|---|---|---|---|---|---|---|---|---|
| A250_K2 | 251 | 470 | 3 | 0.623 (0.610 to 0.636) | 0.474 | 1.928 | 0.751 | 0.694 | 0.878 | 0.775 | 0.613 | 0.640 | 6 |
| A250_K4 | 251 | 847 | 3 | 0.624 (0.612 to 0.636) | 0.484 | 1.888 | 0.770 | 0.714 | 0.894 | 0.787 | 0.616 | 0.637 | 6 |
| A250_K8 | 251 | 1486 | 3 | 0.632 (0.619 to 0.645) | 0.479 | 1.909 | 0.793 | 0.754 | 0.906 | 0.788 | 0.624 | 0.647 | 6 |
| A250_K16 | 251 | 2448 | 3 | 0.635 (0.623 to 0.647) | 0.479 | 1.915 | 0.790 | 0.778 | 0.918 | 0.792 | 0.628 | 0.647 | 6 |
| A500_K1 | 500 | 500 | 3 | 0.624 (0.612 to 0.635) | 0.473 | 1.936 | 0.727 | 0.746 | 0.834 | 0.776 | 0.617 | 0.635 | 6 |
| A500_K2 | 500 | 941 | 3 | 0.630 (0.618 to 0.641) | 0.486 | 1.854 | 0.800 | 0.799 | 0.864 | 0.791 | 0.622 | 0.643 | 6 |
| A500_K4 | 500 | 1717 | 3 | 0.634 (0.622 to 0.646) | 0.494 | 1.827 | 0.823 | 0.779 | 0.877 | 0.799 | 0.625 | 0.649 | 6 |
| A500_K8 | 500 | 3059 | 3 | 0.642 (0.628 to 0.653) | 0.495 | 1.814 | 0.828 | 0.796 | 0.888 | 0.804 | 0.635 | 0.653 | 6 |
| A500_K16 | 500 | 5095 | 3 | 0.642 (0.631 to 0.655) | 0.492 | 1.827 | 0.833 | 0.813 | 0.892 | 0.804 | 0.636 | 0.653 | 6 |
| A1000_K1 | 1000 | 1000 | 3 | 0.630 (0.617 to 0.641) | 0.484 | 1.844 | 0.780 | 0.775 | 0.821 | 0.790 | 0.624 | 0.640 | 6 |
| A1000_K2 | 1000 | 1904 | 3 | 0.644 (0.631 to 0.656) | 0.498 | 1.789 | 0.834 | 0.828 | 0.847 | 0.805 | 0.638 | 0.654 | 6 |
| A1000_K4 | 1000 | 3548 | 3 | 0.643 (0.631 to 0.655) | 0.502 | 1.781 | 0.849 | 0.824 | 0.858 | 0.807 | 0.636 | 0.654 | 6 |
| A1000_K8 | 1000 | 6483 | 3 | 0.650 (0.637 to 0.662) | 0.501 | 1.789 | 0.850 | 0.808 | 0.868 | 0.810 | 0.643 | 0.663 | 6 |
| A1000_K16 | 1000 | 11243 | 3 | 0.654 (0.641 to 0.666) | 0.497 | 1.800 | 0.854 | 0.836 | 0.870 | 0.809 | 0.646 | 0.666 | 6 |
| A2000_K1 | 2000 | 2000 | 3 | 0.642 (0.630 to 0.654) | 0.496 | 1.769 | 0.852 | 0.807 | 0.848 | 0.808 | 0.636 | 0.653 | 6 |
| A2000_K2 | 2000 | 3809 | 3 | 0.651 (0.638 to 0.662) | 0.507 | 1.730 | 0.885 | 0.887 | 0.859 | 0.819 | 0.641 | 0.668 | 7 |
| A2000_K4 | 2000 | 7121 | 3 | 0.649 (0.636 to 0.662) | 0.512 | 1.716 | 0.894 | 0.893 | 0.862 | 0.822 | 0.639 | 0.667 | 7 |
| A2000_K8 | 2000 | 12949 | 3 | 0.650 (0.637 to 0.663) | 0.509 | 1.729 | 0.899 | 0.886 | 0.869 | 0.822 | 0.639 | 0.668 | 6 |
| A2000_K16 | 2000 | 22001 | 3 | 0.651 (0.638 to 0.663) | 0.508 | 1.735 | 0.902 | 0.896 | 0.872 | 0.823 | 0.640 | 0.669 | 7 |
| A4000_K1 | 4000 | 4000 | 3 | 0.654 (0.642 to 0.665) | 0.505 | 1.723 | 0.914 | 0.902 | 0.855 | 0.816 | 0.647 | 0.665 | 7 |
| A4000_K2 | 4000 | 7614 | 3 | 0.655 (0.643 to 0.669) | 0.513 | 1.692 | 0.927 | 0.932 | 0.860 | 0.825 | 0.648 | 0.668 | 6 |
| A4000_K4 | 4000 | 14176 | 3 | 0.650 (0.637 to 0.663) | 0.514 | 1.698 | 0.930 | 0.944 | 0.857 | 0.822 | 0.641 | 0.665 | 7 |
| A4000_K8 | 4000 | 25608 | 3 | 0.653 (0.641 to 0.666) | 0.515 | 1.693 | 0.933 | 0.938 | 0.859 | 0.822 | 0.644 | 0.669 | 6 |
| A4000_K16 | 4000 | 42864 | 3 | 0.652 (0.639 to 0.665) | 0.514 | 1.695 | 0.934 | 0.930 | 0.861 | 0.821 | 0.643 | 0.666 | 7 |
| Aall_K1 | 5808 | 5808 | 3 | 0.654 (0.643 to 0.667) | 0.506 | 1.708 | 0.929 | 0.933 | 0.852 | 0.850 | 0.647 | 0.666 | 7 |
| Aall_K2 | 5808 | 11067 | 3 | 0.659 (0.647 to 0.672) | 0.515 | 1.689 | 0.938 | 0.936 | 0.855 | 0.856 | 0.647 | 0.679 | 6 |
| Aall_K4 | 5808 | 20586 | 3 | 0.652 (0.640 to 0.664) | 0.516 | 1.680 | 0.936 | 0.943 | 0.851 | 0.856 | 0.641 | 0.670 | 7 |
| Aall_K8 | 5808 | 36973 | 3 | 0.652 (0.639 to 0.665) | 0.516 | 1.681 | 0.938 | 0.944 | 0.852 | 0.861 | 0.641 | 0.670 | 7 |
| Aall_K16 | 5808 | 61514 | 3 | 0.651 (0.638 to 0.663) | 0.516 | 1.687 | 0.943 | 0.940 | 0.853 | 0.857 | 0.641 | 0.669 | 6 |
| Call_C1 | 5808 | 132162 | 3 | 0.596 (0.584 to 0.608) | 0.440 | 1.986 | 0.940 | 0.937 | 0.815 | 0.778 | 0.592 | 0.603 | 6 |
| Call_C2 | 5808 | 132162 | 3 | 0.612 (0.600 to 0.624) | 0.472 | 1.850 | 0.944 | 0.944 | 0.832 | 0.814 | 0.607 | 0.622 | 6 |
| Call_C4 | 5808 | 132162 | 3 | 0.627 (0.615 to 0.640) | 0.492 | 1.769 | 0.945 | 0.937 | 0.842 | 0.836 | 0.621 | 0.638 | 6 |
| Call_C8 | 5808 | 132162 | 3 | 0.638 (0.626 to 0.651) | 0.509 | 1.711 | 0.939 | 0.941 | 0.849 | 0.850 | 0.627 | 0.657 | 6 |
| Call_C16 | 5808 | 132162 | 3 | 0.651 (0.638 to 0.664) | 0.517 | 1.679 | 0.938 | 0.945 | 0.852 | 0.860 | 0.641 | 0.668 | 7 |

| Cell | problems | pairs | seeds | level 3 | solved at the first call | calls | spec 0.6 to 0.7 | spec 0.7 to 0.8 | ID, in the cell | ID, not in the cell | level 3 far | level 3 near | seconds per run |
|---|---|---|---|---|---|---|---|---|---|---|---|---|---|
| endpoint | 5808 | 132162 | 3 | 0.651 (0.638 to 0.664) | 0.515 | 1.682 | 0.941 | 0.934 | 0.853 | 0.860 | 0.641 | 0.668 | 6 |

## Level 3 and the secondary metrics by cell, mode epochs (mean of seeds; 95% interval over problems)

| Cell | problems | pairs | seeds | level 3 | solved at the first call | calls | spec 0.6 to 0.7 | spec 0.7 to 0.8 | ID, in the cell | ID, not in the cell | level 3 far | level 3 near | seconds per run |
|---|---|---|---|---|---|---|---|---|---|---|---|---|---|
| A250_K1 | 251 | 251 | 3 | 0.568 (0.557 to 0.580) | 0.421 | 2.126 | 0.726 | 0.643 | 0.801 | 0.717 | 0.560 | 0.583 | 5 |
| A250_K2 | 251 | 470 | 3 | 0.566 (0.554 to 0.577) | 0.430 | 2.091 | 0.747 | 0.658 | 0.840 | 0.724 | 0.558 | 0.580 | 6 |
| A250_K4 | 251 | 847 | 3 | 0.564 (0.553 to 0.576) | 0.430 | 2.089 | 0.750 | 0.682 | 0.847 | 0.730 | 0.554 | 0.582 | 5 |
| A250_K8 | 251 | 1486 | 3 | 0.565 (0.553 to 0.577) | 0.425 | 2.107 | 0.756 | 0.681 | 0.853 | 0.727 | 0.554 | 0.586 | 6 |
| A250_K16 | 251 | 2448 | 3 | 0.562 (0.550 to 0.573) | 0.421 | 2.131 | 0.756 | 0.691 | 0.857 | 0.724 | 0.550 | 0.582 | 6 |
| A500_K1 | 500 | 500 | 3 | 0.589 (0.576 to 0.602) | 0.460 | 1.934 | 0.780 | 0.720 | 0.819 | 0.758 | 0.584 | 0.598 | 5 |
| A500_K2 | 500 | 941 | 3 | 0.593 (0.580 to 0.606) | 0.468 | 1.896 | 0.803 | 0.746 | 0.834 | 0.766 | 0.587 | 0.603 | 6 |
| A500_K4 | 500 | 1717 | 3 | 0.588 (0.575 to 0.599) | 0.465 | 1.906 | 0.814 | 0.773 | 0.835 | 0.764 | 0.578 | 0.604 | 5 |
| A500_K8 | 500 | 3059 | 3 | 0.590 (0.577 to 0.602) | 0.465 | 1.895 | 0.817 | 0.754 | 0.836 | 0.768 | 0.580 | 0.607 | 5 |
| A500_K16 | 500 | 5095 | 3 | 0.587 (0.576 to 0.599) | 0.463 | 1.906 | 0.814 | 0.765 | 0.839 | 0.767 | 0.578 | 0.604 | 5 |
| A1000_K1 | 1000 | 1000 | 3 | 0.601 (0.589 to 0.613) | 0.471 | 1.889 | 0.811 | 0.761 | 0.804 | 0.777 | 0.590 | 0.619 | 6 |
| A1000_K2 | 1000 | 1904 | 3 | 0.604 (0.593 to 0.617) | 0.478 | 1.867 | 0.826 | 0.768 | 0.811 | 0.782 | 0.595 | 0.619 | 6 |
| A1000_K4 | 1000 | 3548 | 3 | 0.596 (0.584 to 0.608) | 0.475 | 1.864 | 0.839 | 0.789 | 0.809 | 0.778 | 0.584 | 0.617 | 6 |
| A1000_K8 | 1000 | 6483 | 3 | 0.601 (0.589 to 0.613) | 0.474 | 1.866 | 0.839 | 0.761 | 0.811 | 0.778 | 0.590 | 0.620 | 6 |
| A1000_K16 | 1000 | 11243 | 3 | 0.598 (0.585 to 0.610) | 0.474 | 1.863 | 0.841 | 0.782 | 0.815 | 0.780 | 0.586 | 0.618 | 5 |
| A2000_K1 | 2000 | 2000 | 3 | 0.627 (0.614 to 0.639) | 0.486 | 1.792 | 0.870 | 0.840 | 0.828 | 0.798 | 0.619 | 0.640 | 6 |
| A2000_K2 | 2000 | 3809 | 3 | 0.628 (0.615 to 0.641) | 0.496 | 1.766 | 0.886 | 0.862 | 0.831 | 0.806 | 0.618 | 0.647 | 6 |
| A2000_K4 | 2000 | 7121 | 3 | 0.625 (0.612 to 0.637) | 0.494 | 1.772 | 0.891 | 0.877 | 0.827 | 0.804 | 0.612 | 0.647 | 6 |
| A2000_K8 | 2000 | 12949 | 3 | 0.624 (0.612 to 0.637) | 0.495 | 1.772 | 0.897 | 0.871 | 0.830 | 0.805 | 0.611 | 0.647 | 6 |
| A2000_K16 | 2000 | 22001 | 3 | 0.621 (0.608 to 0.633) | 0.494 | 1.777 | 0.896 | 0.878 | 0.829 | 0.805 | 0.609 | 0.643 | 6 |
| A4000_K1 | 4000 | 4000 | 3 | 0.646 (0.634 to 0.658) | 0.501 | 1.733 | 0.918 | 0.906 | 0.847 | 0.814 | 0.640 | 0.656 | 6 |
| A4000_K2 | 4000 | 7614 | 3 | 0.643 (0.631 to 0.656) | 0.509 | 1.708 | 0.924 | 0.924 | 0.851 | 0.820 | 0.636 | 0.655 | 6 |
| A4000_K4 | 4000 | 14176 | 3 | 0.641 (0.627 to 0.653) | 0.510 | 1.709 | 0.929 | 0.937 | 0.846 | 0.818 | 0.631 | 0.657 | 6 |
| A4000_K8 | 4000 | 25608 | 3 | 0.640 (0.627 to 0.652) | 0.510 | 1.707 | 0.930 | 0.939 | 0.847 | 0.816 | 0.631 | 0.656 | 6 |
| A4000_K16 | 4000 | 42864 | 3 | 0.638 (0.625 to 0.651) | 0.510 | 1.710 | 0.932 | 0.931 | 0.848 | 0.816 | 0.628 | 0.656 | 6 |
| Aall_K1 | 5808 | 5808 | 3 | 0.654 (0.642 to 0.666) | 0.506 | 1.708 | 0.929 | 0.933 | 0.852 | 0.850 | 0.647 | 0.666 | 7 |
| Aall_K2 | 5808 | 11067 | 3 | 0.659 (0.646 to 0.671) | 0.515 | 1.689 | 0.938 | 0.936 | 0.855 | 0.856 | 0.647 | 0.679 | 6 |
| Aall_K4 | 5808 | 20586 | 3 | 0.652 (0.639 to 0.664) | 0.516 | 1.680 | 0.936 | 0.943 | 0.851 | 0.856 | 0.641 | 0.670 | 7 |
| Aall_K8 | 5808 | 36973 | 3 | 0.652 (0.639 to 0.664) | 0.516 | 1.681 | 0.938 | 0.944 | 0.852 | 0.861 | 0.641 | 0.670 | 6 |
| Aall_K16 | 5808 | 61514 | 3 | 0.651 (0.638 to 0.663) | 0.516 | 1.687 | 0.943 | 0.940 | 0.853 | 0.857 | 0.641 | 0.669 | 6 |

## Table S3D. Joint diversity regression and the forms of the curve

Level 3 here is the pass-vs-fail accuracy (lineage-matched). In the regression, V is the training volume (programs times steps or epochs) and N the number of distinct problems; b is the volume coefficient and d the coefficient of the number of problems at matched volume, per natural-log unit. The per-doubling gains of Figure S5b are these slopes times 100 ln 2 and are derived, not separately audited. The leave-one-rung-out table is the audited error of each form that Figure S5a plots.

### Diversity at matched volume, mode steps: level 3 = a + b ln V + d ln N over 30 cells

b (volume) = 0.0042 (0.0023 to 0.0060); d (problems at matched volume) = 0.0046 (0.0016 to 0.0077); a = 0.574

### Diversity at matched volume, mode epochs: level 3 = a + b ln V + d ln N over 30 cells

b (volume) = -0.0022 (-0.0036 to -0.0007); d (problems at matched volume) = 0.0297 (0.0261 to 0.0334); a = 0.417

### The forms of the curve along the number of problems (steps mode): leave-one-rung-out absolute error of level 3 by cap of passing programs (bounded fits)

| Cap | log | saturating exponential | power law of the error |
| --- | --- | --- | --- |
| 1 | 0.0021 | 0.0023 | 0.0022 |
| 2 | 0.0031 | 0.0028 | 0.0046 |
| 4 | 0.0041 | 0.0012 | 0.0026 |
| 8 | 0.0043 | 0.0024 | 0.0034 |
| 16 | 0.0049 | 0.0158 | 0.0032 |
| mean over caps | 0.0037 (0.0027 to 0.0064) | 0.0049 (0.0025 to 0.0103) | 0.0032 (0.0024 to 0.0064) |

Mean error of log minus saturating: -0.0012 (-0.0061 to 0.0016)

Mean error of log minus power: 0.0005 (-0.0020 to 0.0026)

Mean error of saturating minus power: 0.0017 (-0.0017 to 0.0054)

## Table S3E. Encoder size, full tables of gate 17

Cap of 4 passing programs per problem except the endpoint (all). Mean of three seeds; level 3 with its 95% interval over the 1,150 held-out problems.

### Level 3, matched same-problem accuracy (chance 0.5)

| Encoder | no training | 251 problems | 1,000 | 4,000 | 5,808 | 5,808, all programs |
| --- | --- | --- | --- | --- | --- | --- |
| 1.5B (1,536, layer 18) | 0.548 | 0.592 (0.581 to 0.604; 3 seeds) | 0.609 (0.597 to 0.621; 3 seeds) | 0.621 (0.609 to 0.633; 3 seeds) | 0.620 (0.608 to 0.633; 3 seeds) | 0.622 (0.610 to 0.633; 3 seeds) |
| 7B (3,584, layer 18, locked encoder) | n/a | 0.624 (0.612 to 0.637; 3 seeds) | 0.643 (0.630 to 0.654; 3 seeds) | 0.650 (0.637 to 0.662; 3 seeds) | 0.652 (0.639 to 0.664; 3 seeds) | 0.651 (0.638 to 0.663; 3 seeds) |
| 32B (5,120, layer 41) | 0.565 | 0.608 (0.596 to 0.620; 3 seeds) | 0.628 (0.616 to 0.640; 3 seeds) | 0.638 (0.625 to 0.649; 3 seeds) | 0.640 (0.628 to 0.652; 3 seeds) | 0.642 (0.630 to 0.654; 3 seeds) |

### Specification test, problem cosine 0.6 to 0.7

| Encoder | no training | 251 problems | 1,000 | 4,000 | 5,808 | 5,808, all programs |
| --- | --- | --- | --- | --- | --- | --- |
| 1.5B (1,536, layer 18) | 0.819 | 0.728 | 0.809 | 0.900 | 0.908 | 0.910 |
| 7B (3,584, layer 18, locked encoder) | n/a | 0.770 | 0.849 | 0.930 | 0.936 | 0.941 |
| 32B (5,120, layer 41) | 0.941 | 0.819 | 0.884 | 0.952 | 0.956 | 0.956 |

### Specification test, problem cosine 0.7 to 0.8

| Encoder | no training | 251 problems | 1,000 | 4,000 | 5,808 | 5,808, all programs |
| --- | --- | --- | --- | --- | --- | --- |
| 1.5B (1,536, layer 18) | 0.818 | 0.712 | 0.757 | 0.855 | 0.864 | 0.853 |
| 7B (3,584, layer 18, locked encoder) | n/a | 0.714 | 0.824 | 0.944 | 0.943 | 0.934 |
| 32B (5,120, layer 41) | 0.923 | 0.763 | 0.863 | 0.910 | 0.931 | 0.945 |

### Solved at the first call

| Encoder | no training | 251 problems | 1,000 | 4,000 | 5,808 | 5,808, all programs |
| --- | --- | --- | --- | --- | --- | --- |
| 1.5B (1,536, layer 18) | 0.280 | 0.449 | 0.478 | 0.492 | 0.494 | 0.494 |
| 7B (3,584, layer 18, locked encoder) | n/a | 0.484 | 0.502 | 0.514 | 0.516 | 0.515 |
| 32B (5,120, layer 41) | 0.324 | 0.481 | 0.502 | 0.510 | 0.511 | 0.513 |

### Calls to the first correct program

| Encoder | no training | 251 problems | 1,000 | 4,000 | 5,808 | 5,808, all programs |
|---|---|---|---|---|---|---|
| 1.5B (1,536, layer 18) | 2.951 | 2.025 | 1.893 | 1.792 | 1.783 | 1.777 |
| 7B (3,584, layer 18, locked encoder) | n/a | 1.888 | 1.781 | 1.698 | 1.680 | 1.682 |
| 32B (5,120, layer 41) | 2.583 | 1.914 | 1.783 | 1.708 | 1.696 | 1.690 |

### In distribution, the pairwise accuracy of the withheld programs on problems in the cell

| Encoder | 251 problems | 1,000 | 4,000 | 5,808 | 5,808, all programs |
|---|---|---|---|---|---|
| 1.5B (1,536, layer 18) | 0.881 | 0.836 | 0.825 | 0.818 | 0.820 |
| 7B (3,584, layer 18, locked encoder) | 0.894 | 0.858 | 0.857 | 0.851 | 0.853 |
| 32B (5,120, layer 41) | 0.887 | 0.847 | 0.846 | 0.840 | 0.844 |

**Reconciliation.** All 76 rows of fig5_data.csv (45 plotted, 30 not plotted, 1 dotted reference line) are in tables 3A and 3B; the leave-one-rung-out errors and regression coefficients quoted in Figure S5 (0.37, 0.49, 0.32 percentage points; $b = 0.0042$, $d = 0.0046$ and -0.0022, 0.0297) are rows of table 3D.

# Supplementary Table S4 | Virtual screening, filter correlations, likelihood-ratio products and judge cascades

Supports Figures 6 and 7 and Figures S6 and S7.

## Table S4A. Figure 6a and Figure S6a: share of problems with a verified binder in the top k

Pool of 112 programs per problem (7 LLMs x 16), 1,150 held-out problems with at least one binder in the pool, conditional on a correct program in the pool (the ceiling against all 1,861 held-out problems is 1,150 / 1,861 = 0.618). Mean over problems with a 95% interval; no interval is stored for k = 16 and 32. visible examples rank the programs by the public sample tests; the + rows add execution agreement and then codeTLM. Source: source_data/P5/fig6_data.csv, panels a and S6-c.

| Ranking | k = 1 | k = 2 | k = 4 | k = 8 | k = 16 | k = 32 |
|---|---:|---:|---:|---:|---:|---:|
| random order | 0.2000 (0.1870 to 0.2130) | 0.3120 (0.2960 to 0.3290) | 0.4500 (0.4320 to 0.4690) | 0.5990 (0.5810 to 0.6200) | 0.7385 | 0.8505 |
| codeTLM, unrelated problem | 0.3450 (0.3180 to 0.3730) | 0.4910 (0.4630 to 0.5200) | 0.6430 (0.6160 to 0.6710) | 0.7640 (0.7420 to 0.7900) | 0.8652 | 0.9322 |
| codeTLM, target problem | 0.5620 (0.5330 to 0.5900) | 0.6760 (0.6470 to 0.7020) | 0.7830 (0.7570 to 0.8050) | 0.8660 (0.8470 to 0.8860) | 0.9391 | 0.9748 |
| visible examples | 0.7290 (0.7110 to 0.7450) | 0.8520 (0.8370 to 0.8660) | 0.9280 (0.9170 to 0.9380) | 0.9710 (0.9640 to 0.9770) | 0.9915 | 0.9980 |
| + execution agreement | 0.7930 (0.7750 to 0.8110) | 0.8670 (0.8510 to 0.8840) | 0.9120 (0.8970 to 0.9260) | 0.9500 (0.9380 to 0.9620) | 0.9757 | 0.9947 |
| + execution agreement + codeTLM | 0.8380 (0.8170 to 0.8600) | 0.8910 (0.8740 to 0.9100) | 0.9190 (0.9030 to 0.9340) | 0.9570 (0.9460 to 0.9690) | 0.9748 | 0.9948 |

Unconditional values (value times 1,150 / 1,861), derived:

| Ranking | k | Conditional | Unconditional (derived) |
|---|---:|---:|---:|
| random order | 1 | 0.2000 | 0.1236 |
| random order | 2 | 0.3120 | 0.1928 |
| random order | 4 | 0.4500 | 0.2781 |
| random order | 8 | 0.5990 | 0.3702 |
| random order | 16 | 0.7385 | 0.4564 |
| random order | 32 | 0.8505 | 0.5256 |
| codeTLM, unrelated problem | 1 | 0.3450 | 0.2132 |
| codeTLM, unrelated problem | 2 | 0.4910 | 0.3034 |
| codeTLM, unrelated problem | 4 | 0.6430 | 0.3973 |
| codeTLM, unrelated problem | 8 | 0.7640 | 0.4721 |
| codeTLM, unrelated problem | 16 | 0.8652 | 0.5346 |
| codeTLM, unrelated problem | 32 | 0.9322 | 0.5761 |
| codeTLM, target problem | 1 | 0.5620 | 0.3473 |
| codeTLM, target problem | 2 | 0.6760 | 0.4177 |
| codeTLM, target problem | 4 | 0.7830 | 0.4839 |
| codeTLM, target problem | 8 | 0.8660 | 0.5351 |
| codeTLM, target problem | 16 | 0.9391 | 0.5803 |
| codeTLM, target problem | 32 | 0.9748 | 0.6024 |

## Table S4B. Figure 6b: calls to the first correct program by pool size

Mean number of verifier calls over the problems with a correct program in a pool of the stated size (677, 838, 968, 1,070 and 1,150 problems for 8, 16, 32, 64 and 112 programs).

| Pool size (programs) | Random order (95% interval) | codeTLM, own problem (95% interval) |
|---|---|---|
| 8 | 3.073 (2.980 to 3.171) | 1.583 (1.484 to 1.687) |
| 16 | 4.756 (4.583 to 4.926) | 1.901 (1.777 to 2.024) |
| 32 | 7.066 (6.755 to 7.381) | 2.308 (2.124 to 2.511) |

| Pool size (programs) | Random order (95% interval) | codeTLM, own problem (95% interval) |
| --- | --- | --- |
| 64 | 10.804 (10.262 to 11.415) | 3.391 (3.021 to 3.778) |
| 112 | 15.465 (14.482 to 16.447) | 4.823 (4.237 to 5.424) |

### Table S4C. Figure 6c and 6d: solved at the first call and calls to the first correct program

Pool of 112; codeTLM seed 0 unless stated; 1,150 problems. The unconditional column is derived (value x 1,150 / 1,861); the three-seed column is the mean over three seeds of codeTLM on its own problem.

| Quantity | Method | Condition | Value (95% interval) | Unconditional (derived) | Three-seed mean |
| --- | --- | --- | ---: | ---: | ---: |
| Solved at the first call | random | without example tests | 0.200 (0.187 to 0.213) | 0.1236 | |
| Solved at the first call | execution agreement | without example tests | 0.505 (0.479 to 0.531) | 0.3121 | |
| Solved at the first call | codeTLM | without example tests | 0.562 (0.533 to 0.590) | 0.3473 | |
| Solved at the first call | examples only | after visible examples | 0.729 (0.711 to 0.745) | 0.4505 | |
| Solved at the first call | + agreement | after visible examples | 0.793 (0.775 to 0.811) | 0.4900 | |
| Solved at the first call | + agreement + codeTLM | after visible examples | 0.838 (0.817 to 0.860) | 0.5178 | |
| Calls to the first correct program | random | without example tests | 15.465 (14.482 to 16.447) | | |
| Calls to the first correct program | execution agreement | without example tests | 14.197 (13.027 to 15.430) | | |
| Calls to the first correct program | codeTLM | without example tests | 4.823 (4.237 to 5.424) | | |
| Calls to the first correct program | examples only | after visible examples | 1.958 (1.824 to 2.124) | | |
| Calls to the first correct program | + agreement | after visible examples | 2.319 (2.054 to 2.601) | | |
| Calls to the first correct program | + agreement + codeTLM | after visible examples | 2.178 (1.916 to 2.445) | | |

### Table S4D. Figure S6b: calls per correct program projected from the base rate

Closed form 1 / base rate for random order; for codeTLM at the top 5% the likelihood ratio 4.88 (true positive rate 0.147, false positive rate 0.030) is held constant. The base rate 0.2 is measured (pool of 112); the others are projections, an assumption.

| Method | Base rate | Calls per correct program | Provenance |
| --- | ---: | ---: | --- |
| random order | 0.2 | 5.0 | 0.2 = base rate of the pool of 112 (measured) |
| codeTLM, top 5% | 0.2 | 1.8 | 0.2 measured, others projected with constant LR (assumption) |
| random order | 0.05 | 20.0 | 0.2 = base rate of the pool of 112 (measured) |
| codeTLM, top 5% | 0.05 | 4.9 | 0.2 measured, others projected with constant LR (assumption) |
| random order | 0.01 | 100.0 | 0.2 = base rate of the pool of 112 (measured) |
| codeTLM, top 5% | 0.01 | 21.3 | 0.2 measured, others projected with constant LR (assumption) |
| random order | 0.001 | 1000.0 | 0.2 = base rate of the pool of 112 (measured) |
| codeTLM, top 5% | 0.001 | 206.0 | 0.2 measured, others projected with constant LR (assumption) |

### Table S4E. Figure 7a: the correlation of the filters (21 pairs), Spearman rank correlation among the failing programs of each problem

Median over problems of the Spearman rank correlation between two scores among the failing programs of each problem, with the interquartile range over problems and the bootstrap interval of the median. Seven scores give 21 pairs: codeTLM, Qwen-7B (1-body), execution agreement, visible examples, Sonnet 5.5, Opus 5.5 and Fable 5.2 (gate 23, 300-problem sample, problems with variation only). The six rows of the 1,150-problem pool of gate 22 are added for comparison. Source: source_data/P5/fig7_data.csv, panel a.

| Pair | Problems | Problems with variation | Median (IQR) | 95% interval of the median | Status |
|---|---|---:|---:|---:|---|
| codeTLM and Qwen-7B (1-body) | 300-problem sample (gate 23) | 299 | 0.3761 (IQR 0.2191 to 0.4800) | 0.3508 to 0.3932 | no (this table) |
| codeTLM and execution agreement | 300-problem sample (gate 23) | 299 | 0.2877 (IQR 0.1569 to 0.4035) | 0.2620 to 0.3113 | drawn (Fig. 7a) |
| codeTLM and visible examples | 300-problem sample (gate 23) | 226 | 0.1714 (IQR 0.0587 to 0.2863) | 0.1466 to 0.1876 | no (this table) |
| codeTLM and Sonnet 5.5 | 300-problem sample (gate 23) | 299 | 0.2985 (IQR 0.1672 to 0.4029) | 0.2759 to 0.3299 | drawn (Fig. 7a) |
| codeTLM and Opus 5.5 | 300-problem sample (gate 23) | 297 | 0.2247 (IQR 0.1011 to 0.3591) | 0.1988 to 0.2641 | drawn (Fig. 7a) |
| codeTLM and Fable 5.2 | 300-problem sample (gate 23) | 281 | 0.2022 (IQR 0.0787 to 0.3236) | 0.1750 to 0.2263 | drawn (Fig. 7a) |
| Qwen-7B (1-body) and execution agreement | 300-problem sample (gate 23) | 299 | 0.0727 (IQR -0.0497 to 0.1959) | 0.0470 to 0.0953 | no |
| Qwen-7B (1-body) and visible examples | 300-problem sample (gate 23) | 226 | 0.1003 (IQR 0.0223 to 0.1930) | 0.0821 to 0.1269 | no |
| Qwen-7B (1-body) and Sonnet 5.5 | 300-problem sample (gate 23) | 299 | 0.1897 (IQR 0.0849 to 0.2885) | 0.1743 to 0.1989 | no |
| Qwen-7B (1-body) and Opus 5.5 | 300-problem sample (gate 23) | 297 | 0.1610 (IQR 0.0473 to 0.2652) | 0.1355 to 0.1826 | no |
| Qwen-7B (1-body) and Fable 5.2 | 300-problem sample (gate 23) | 281 | 0.1552 (IQR 0.0536 to 0.2545) | 0.1345 to 0.1781 | no |
| execution agreement and visible examples | 300-problem sample (gate 23) | 226 | 0.1982 (IQR 0.0460 to 0.4540) | 0.1490 to 0.2386 | no |
| execution agreement and Sonnet 5.5 | 300-problem sample (gate 23) | 299 | 0.2595 (IQR 0.1378 to 0.4255) | 0.2369 to 0.3005 | no |
| execution agreement and Opus 5.5 | 300-problem sample (gate 23) | 297 | 0.1996 (IQR 0.0497 to 0.3987) | 0.1639 to 0.2344 | no |
| execution agreement and Fable 5.2 | 300-problem sample (gate 23) | 281 | 0.1651 (IQR 0.0321 to 0.3721) | 0.1329 to 0.2061 | no |
| visible examples and Sonnet 5.5 | 300-problem sample (gate 23) | 226 | 0.3449 (IQR 0.2276 to 0.5397) | 0.3041 to 0.3804 | no |
| visible examples and Opus 5.5 | 300-problem sample (gate 23) | 226 | 0.3962 (IQR 0.2525 to 0.6218) | 0.3672 to 0.4357 | no |
| visible examples and Fable 5.2 | 300-problem sample (gate 23) | 219 | 0.5152 (IQR 0.2994 to 0.7015) | 0.4582 to 0.5679 | no |
| Sonnet 5.5 and Opus 5.5 | 300-problem sample (gate 23) | 297 | 0.5141 (IQR 0.3426 to 0.6770) | 0.4729 to 0.5601 | drawn (Fig. 7a) |
| Sonnet 5.5 and Fable 5.2 | 300-problem sample (gate 23) | 281 | 0.4945 (IQR 0.3438 to 0.6878) | 0.4597 to 0.5313 | drawn (Fig. 7a) |
| Opus 5.5 and Fable 5.2 | 300-problem sample (gate 23) | 281 | 0.5699 (IQR 0.4164 to 0.7527) | 0.5227 to 0.6126 | drawn (Fig. 7a) |
| codeTLM and Qwen-7B (1-body) | 1,150-problem pool (gate 22) | 1,144 | 0.355 (IQR 0.201 to 0.476) | | no |
| codeTLM and execution agreement | 1,150-problem pool (gate 22) | 1,144 | 0.273 (IQR 0.143 to 0.395) | | no |
| codeTLM and visible examples | 1,150-problem pool (gate 22) | 831 | 0.162 (IQR 0.064 to 0.293) | | no |
| Qwen-7B (1-body) and execution agreement | 1,150-problem pool (gate 22) | 1,144 | 0.079 (IQR -0.041 to 0.184) | | no |
| Qwen-7B (1-body) and visible examples | 1,150-problem pool (gate 22) | 831 | 0.100 (IQR 0.005 to 0.192) | | no |
| execution agreement and visible examples | 1,150-problem pool (gate 22) | 831 | 0.193 (IQR 0.043 to 0.451) | | no |

### Table S4F. Figure 7b and Figure S7a: observed against independent-product likelihood ratio

Likelihood ratio (LR) of the filter pair against the base rate, at the top q of each score kept. Independent product is LR1 x LR2, what two independent assays would give; observed over predicted is the ratio of the observed to the product. Top 5% means q = 0.05 of each score kept. Interval: bootstrap 95%. Source: source_data/P5/fig7_data.csv, panel b, and source_data/supp/figS7_data.csv, rows ST4.

| Filter or pair | LR | 95% interval | Detail |
|---|---:|---|---|
| Qwen-7B (1-body) alone, top 5% | 1.53 | | |
| Qwen-7B (1-body) + codeTLM, top 5%, observed | 4.67 | 4.08 to 5.37 | observed over predicted 0.63; correct programs kept 595 |
| Qwen-7B (1-body) + codeTLM, top 5%, independent product | 7.47 | | |
| execution agreement alone, top 5% | 4.08 | | |
| execution agreement + codeTLM, top 5%, observed | 11.86 | 10.10 to 14.28 | observed over predicted 0.59; correct programs kept 587 |
| execution agreement + codeTLM, top 5%, independent product | 19.99 | | |
| visible examples alone, top 5% | 12.32 | | |
| visible examples + codeTLM, top 5%, observed | 23.98 | 21.04 to 27.65 | observed over predicted 0.40; correct programs kept 3543 |
| visible examples + codeTLM, top 5%, independent product | 60.34 | | |
| execution agreement + Qwen-7B (1-body), observed | 5.68 | 4.78 to 6.80 | product 6.22; observed over predicted 0.91 |
| codeTLM and execution agreement at q = 0.10, observed | 10.70 | 9.44 to 12.15 | product 17.66; observed over predicted 0.61 |
| codeTLM and execution agreement at q = 0.20, observed | 6.94 | 6.35 to 7.57 | product 10.25; observed over predicted 0.68 |
| codeTLM and execution agreement at q = 0.30, observed | 4.81 | 4.50 to 5.13 | product 6.48; observed over predicted 0.74 |
| codeTLM and execution agreement at q = 0.50, observed | 2.78 | 2.67 to 2.88 | product 3.37; observed over predicted 0.83 |
| codeTLM and Qwen-7B (1-body) at q = 0.10, observed | 4.32 | 3.94 to 4.78 | product 7.49; observed over predicted 0.58 |
| codeTLM and Qwen-7B (1-body) at q = 0.20, observed | 3.38 | 3.16 to 3.62 | product 5.03; observed over predicted 0.67 |
| codeTLM and Qwen-7B (1-body) at q = 0.30, observed | 2.69 | 2.55 to 2.84 | product 3.48; observed over predicted 0.77 |
| codeTLM and Qwen-7B (1-body) at q = 0.50, observed | 1.91 | 1.84 to 1.97 | product 2.23; observed over predicted 0.86 |
| execution agreement and Qwen-7B (1-body) at q = 0.10, observed | 6.41 | 5.55 to 7.39 | product 6.84; observed over predicted 0.94 |
| execution agreement and Qwen-7B (1-body) at q = 0.20, observed | 5.26 | 4.81 to 5.78 | product 5.74; observed over predicted 0.92 |
| execution agreement and Qwen-7B (1-body) at q = 0.30, observed | 4.08 | 3.83 to 4.35 | product 4.35; observed over predicted 0.94 |
| execution agreement and Qwen-7B (1-body) at q = 0.50, observed | 2.56 | 2.48 to 2.66 | product 2.68; observed over predicted 0.96 |

Rows of figS7_data.csv with plotted = ST4 (the product and top-50% rows of Figure S7a):

| Pair, fraction kept | LR | Provenance |
|---|---:|---|
| codeTLM + Qwen-7B, top 5%, independent-assay product (LR1 x LR2) | 7.47 | gate 22 |
| execution agreement + Qwen-7B, top 5%, independent-assay product (LR1 x LR2) | 6.22 | gate 22 |
| codeTLM + execution agreement, top 5%, independent-assay product (LR1 x LR2) | 19.99 | gate 22 |
| execution agreement + visible examples, top 5%, independent-assay product (LR1 x LR2) | 50.27 | gate 22 |

| Pair, fraction kept | LR | Provenance |
|---|---:|---|
| codeTLM + visible examples, top 5%, independent-assay product (LR1 x LR2) | 60.34 | gate 22 |
| codeTLM + Qwen-7B, top 50%, stronger screen alone | 1.67 | gate 22 (LR a 1.67, LR b 1.33) |
| codeTLM + Qwen-7B, top 50%, independent-assay product (LR1 x LR2) | 2.23 | gate 22 (LR a 1.67, LR b 1.33) |
| codeTLM + Qwen-7B, top 50%, both screens combined (95% interval 1.84 to 1.97) | 1.91 | gate 22 (LR a 1.67, LR b 1.33) |
| codeTLM + execution agreement, top 50%, stronger screen alone | 2.01 | gate 22 (LR a 1.67, LR b 2.01) |
| codeTLM + execution agreement, top 50%, independent-assay product (LR1 x LR2) | 3.37 | gate 22 (LR a 1.67, LR b 2.01) |
| codeTLM + execution agreement, top 50%, both screens combined (95% interval 2.67 to 2.88) | 2.78 | gate 22 (LR a 1.67, LR b 2.01) |
| execution agreement + Qwen-7B, top 50%, stronger screen alone | 2.01 | gate 22 (LR a 2.01, LR b 1.33) |
| execution agreement + Qwen-7B, top 50%, independent-assay product (LR1 x LR2) | 2.68 | gate 22 (LR a 2.01, LR b 1.33) |
| execution agreement + Qwen-7B, top 50%, both screens combined (95% interval 2.48 to 2.66) | 2.56 | gate 22 (LR a 2.01, LR b 1.33) |

### Table S4G. Figure 7c and 7d: judge cascades (300 problems, effort low)

codeTLM top k, then judge sends the k programs ranked highest by codeTLM to the judge; the baseline is the judge on all 112 programs. Paired changes are against that baseline with the paired 95% interval. The unrelated-problem controls use the first 100 problems. Source: source_data/P5/fig7_data.csv, panels c, d and the S7 rows.

| Panel | Row | Value | 95% interval | Detail |
|---|---|---:|---|---|
| c | codeTLM top 8, then Sonnet 5.5 | 0.7770 | | no interval of the absolute value in the tables; paired change -0.059 (-0.102 to -0.015) |
| c | codeTLM top 16, then Sonnet 5.5 | 0.8330 | | no interval of the absolute value in the tables; paired change -0.003 (-0.037 to +0.032) |
| c | codeTLM top 32, then Sonnet 5.5 | 0.8500 | | no interval of the absolute value in the tables; paired change +0.014 (-0.015 to +0.039) |
| c | codeTLM top 64, then Sonnet 5.5 | 0.8630 | | no interval of the absolute value in the tables; paired change +0.027 (+0.002 to +0.051) |
| c | Sonnet 5.5 with codeTLM breaking ties (112 programs) | 0.8630 | | paired change +0.027 (+0.012 to +0.045); in the caption |
| c | no pre-screen: Sonnet 5.5 on all 112 programs | 0.8360 | | gate23_tables.md |
| c | Sonnet 5.5, codeTLM alone (context) | 0.5670 | | stated in the caption |
| c (control) | Sonnet 5.5, unrelated-problem control (first 100 problems) | 0.179 | | gate23_tables.md |
| c | Opus 5.5, codeTLM alone (context) | 0.5670 | | stated in the caption |
| c (control) | Opus 5.5, unrelated-problem control (first 100 problems) | 0.192 | | gate23_tables.md |
| c | Opus 5.5 on all 112 programs | 0.8450 | | gate23_tables.md |
| c | Opus 5.5, codeTLM top 8 then judge | 0.7970 | | paired change -0.048 (-0.089 to -0.003) |
| c | Opus 5.5, codeTLM top 16 then judge | 0.8300 | | paired change -0.015 (-0.051 to +0.021) |
| c | Opus 5.5, codeTLM top 32 then judge | 0.8530 | | paired change +0.009 (-0.018 to +0.035) |
| c | Opus 5.5, codeTLM top 64 then judge | 0.8670 | | paired change +0.022 (-0.001 to +0.046) |
| c | Opus 5.5 with codeTLM breaking ties (112 programs) | 0.8530 | | paired change +0.009 (-0.007 to +0.023) |
| c | Fable 5.2, codeTLM alone (context) | 0.5670 | | stated in the caption |

| Panel | Row | Value | 95% interval | Detail |
| --- | --- | ---: | --- | --- |
| c (control) | Fable 5.2, unrelated-problem control (first 100 problems) | 0.189 | | gate23_tables.md |
| c | Fable 5.2 on all 112 programs | 0.8720 | | gate23_tables.md |
| c | Fable 5.2, codeTLM top 8 then judge | 0.7700 | | paired change -0.102 (-0.142 to -0.064) |
| c | Fable 5.2, codeTLM top 16 then judge | 0.8230 | | paired change -0.049 (-0.082 to -0.018) |
| c | Fable 5.2, codeTLM top 32 then judge | 0.8500 | | paired change -0.022 (-0.049 to +0.000) |
| c | Fable 5.2, codeTLM top 64 then judge | 0.8670 | | paired change -0.006 (-0.028 to +0.013) |
| c | Fable 5.2 with codeTLM breaking ties (112 programs) | 0.8730 | | paired change +0.001 (-0.017 to +0.018) |
| d | Sonnet 5.5, codeTLM top 64 then judge (43% fewer judge calls) | +0.027 | +0.002 to +0.051 | solved at the first call 0.863 |
| d | Sonnet 5.5, codeTLM top 32 then judge (71% fewer judge calls) | +0.014 | -0.015 to +0.039 | solved at the first call 0.850 |
| d | Opus 5.5, codeTLM top 64 then judge (43% fewer judge calls) | +0.022 | -0.001 to +0.046 | solved at the first call 0.867 |
| d | Opus 5.5, codeTLM top 32 then judge (71% fewer judge calls) | +0.009 | -0.018 to +0.035 | solved at the first call 0.853 |
| d | Fable 5.2, codeTLM top 64 then judge (43% fewer judge calls) | -0.006 | -0.028 to +0.013 | solved at the first call 0.867 |
| d | Fable 5.2, codeTLM top 32 then judge (71% fewer judge calls) | -0.022 | -0.049 to +0.000 | solved at the first call 0.850 |

**Reconciliation.** The two ST4 rows of fig7_data.csv (codeTLM with Qwen-7B (1-body) and codeTLM with visible examples) are rows of table 4E; the 14 ST4 rows of figS7_data.csv are rows of table 4F; every row of fig6_data.csv and fig7_data.csv is in tables 4A to 4G.

# Supplementary Table S5 | Mutational tolerance, per-test failure and neighbour cross-reactivity: baselines and all selectors

Supports Figure 8.

## Table S5A. The four baseline sub-components (rows `ST5` of `fig8_data.csv`)

Each baseline is one ingredient of a drawn baseline in Figure 8 and is reported alone.

| Baseline | AUC (95% interval) |
| --- | ---: |
| Qwen-7B token rank of the replacement (single-token edits) | 0.571 (0.566 to 0.576) |
| Test structure (position and size of the test) | 0.686 (0.673 to 0.699) |
| Failure history (failure rate of the test on the same parent) | 0.703 (0.690 to 0.716) |
| Target prior (neighbour problems; 3,273 held-out parents, targets with problem cosine below 0.8; over all 3,662 parents it is 0.701) | 0.750 (0.744 to 0.756) |

## Table S5B.a. Figure 8a: single-token edits (gate 4b): every row of the figure's source file

| Selector | AUC | 95% interval | Regime | Drawn in Figure 8 |
| --- | ---: | ---: | --- | --- |
| Qwen-7B (1-body) | 0.508 | 0.503 to 0.513 | without codeTLM | drawn |
| edit-site metadata | 0.594 | 0.589 to 0.599 | without codeTLM | drawn |
| unrelated problem | 0.879 | 0.875 to 0.884 | codeTLM | drawn |
| target problem | 0.896 | 0.892 to 0.900 | codeTLM | drawn |
| Random order | 0.497 | 0.494 to 0.501 | | no |
| Qwen-7B token rank of the replacement | 0.571 | 0.566 to 0.576 | | no (table 5A) |
| codeTLM, seed 1 | 0.898 | 0.894 to 0.902 | | no |
| codeTLM, seed 2 | 0.898 | 0.893 to 0.902 | | no |
| Practice, cross-validated on held-out parents | 0.596 | 0.591 to 0.601 | | no |
| Practice, features centred within the parent, cross-validated on held-out parents | 0.599 | 0.594 to 0.603 | | no |
| Practice with the Qwen-7B (1-body), cross-validated | 0.598 | 0.593 to 0.602 | | no |
| Practice with the Qwen-7B (1-body), features centred within the parent, cross-validated | 0.599 | 0.594 to 0.603 | | no |
| Practice with codeTLM, cross-validated | 0.838 | 0.834 to 0.843 | | no |
| Practice with codeTLM, features centred within the parent, cross-validated | 0.895 | 0.891 to 0.898 | | no |
| Practice with the Qwen-7B (1-body) and codeTLM, cross-validated | 0.844 | 0.839 to 0.848 | | no |
| Practice with the Qwen-7B (1-body) and codeTLM, features centred within the parent, cross-validated | 0.895 | 0.890 to 0.898 | | no |
| Practice with a parse check, cross-validated | 0.596 | 0.591 to 0.601 | | no |
| Practice with a parse check, features centred within the parent, cross-validated | 0.599 | 0.594 to 0.603 | | no |
| Practice with a parse check and the Qwen-7B (1-body), cross-validated | 0.598 | 0.593 to 0.602 | | no |
| Practice with a parse check and the Qwen-7B (1-body), features centred within the parent, cross-validated | 0.599 | 0.594 to 0.603 | | no |
| Practice with a parse check and codeTLM, cross-validated | 0.838 | 0.834 to 0.843 | | no |
| Practice with a parse check and codeTLM, features centred within the parent, cross-validated | 0.895 | 0.891 to 0.898 | | no |
| Practice with a parse check, the Qwen-7B (1-body) and codeTLM, cross-validated | 0.844 | 0.839 to 0.848 | | no |

| Selector | AUC | 95% interval | Regime | Drawn in Figure 8 |
|---|---:|---:|---|---|
| Practice with a parse check, the Qwen-7B (1-body) and codeTLM, features centred within the parent, cross-validated | 0.895 | 0.890 to 0.898 | | no |

**Table S5B.b. Figure 8b: the DMS-guided library: every row of the figure's source file**

| Selector | AUC | 95% interval | Regime | Drawn in Figure 8 |
|---|---:|---:|---|---|
| Qwen-7B (1-body) | 0.498 | 0.492 to 0.504 | sequence only | drawn |
| codeTLM, unrelated | 0.761 | 0.755 to 0.767 | sequence only | drawn |
| codeTLM, target | 0.806 | 0.801 to 0.809 | sequence only | drawn |
| metadata only | 0.844 | 0.840 to 0.847 | with library metadata | drawn |
| metadata + codeTLM | 0.860 | 0.856 to 0.863 | with library metadata | drawn |
| Random order | 0.502 | 0.499 to 0.504 | | no |
| Practice (fitted on training parents) as pre-registered, with the similarity j (j exists only for surviving variants: label leak, artifact) | 1.000 | 1.000 to 1.000 | | no |
| codeTLM, seed 1 | 0.805 | 0.800 to 0.809 | | no |
| codeTLM, seed 2 | 0.803 | 0.798 to 0.807 | | no |
| Practice, cross-validated on held-out parents | 0.844 | 0.840 to 0.847 | | no |
| Practice, features centred within the parent, cross-validated on held-out parents | 0.842 | 0.839 to 0.846 | | no |
| Practice with the Qwen-7B (1-body), cross-validated | 0.845 | 0.841 to 0.848 | | no |
| Practice with the Qwen-7B (1-body), features centred within the parent, cross-validated | 0.844 | 0.840 to 0.847 | | no |
| Practice with codeTLM, features centred within the parent, cross-validated | 0.858 | 0.855 to 0.862 | | no |
| Practice with the Qwen-7B (1-body) and codeTLM, cross-validated | 0.860 | 0.857 to 0.863 | | no |
| Practice with the Qwen-7B (1-body) and codeTLM, features centred within the parent, cross-validated | 0.859 | 0.855 to 0.862 | | no |
| Practice with a parse check, cross-validated | 0.864 | 0.861 to 0.868 | | no |
| Practice with a parse check, features centred within the parent, cross-validated | 0.863 | 0.860 to 0.867 | | no |
| Practice with a parse check and the Qwen-7B (1-body), cross-validated | 0.866 | 0.862 to 0.869 | | no |
| Practice with a parse check and the Qwen-7B (1-body), features centred within the parent, cross-validated | 0.865 | 0.861 to 0.868 | | no |
| Practice with a parse check and codeTLM, cross-validated | 0.877 | 0.874 to 0.880 | | no |
| Practice with a parse check and codeTLM, features centred within the parent, cross-validated | 0.875 | 0.871 to 0.878 | | no |
| Practice with a parse check, the Qwen-7B (1-body) and codeTLM, cross-validated | 0.877 | 0.874 to 0.880 | | no |
| Practice with a parse check, the Qwen-7B (1-body) and codeTLM, features centred within the parent, cross-validated | 0.875 | 0.872 to 0.878 | | no |

### Table S5B.c. Figure 8c: per-test failure: every row of the figure's source file

| Selector | AUC | 95% interval | Regime | Drawn in Figure 8 |
| --- | ---: | ---: | --- | --- |
| unrelated tests | 0.499 | 0.490 to 0.509 | sequence & test text only | drawn |
| codeTLM per-test head | 0.773 | 0.758 to 0.787 | sequence & test text only | drawn |
| history & structure | 0.761 | 0.747 to 0.775 | with history & test structure | drawn |
| + codeTLM per-test head | 0.797 | 0.783 to 0.810 | with history & test structure | drawn |
| Random order | 0.498 | 0.494 to 0.503 | | no |
| Structure (position and size of the test) | 0.686 | 0.673 to 0.699 | | no (table 5A) |
| History (failure rate of the test on the same parent) | 0.703 | 0.690 to 0.716 | | no (table 5A) |
| Head, seed 1 | 0.774 | 0.760 to 0.787 | | no |
| Head, seed 2 | 0.775 | 0.762 to 0.789 | | no |
| Practice, cross-validated on held-out parents | 0.761 | 0.747 to 0.775 | | no |

### Table S5B.d. Figure 8d: neighbour cross-reactivity: every row of the figure's source file

| Selector | AUC | 95% interval | Regime | Drawn in Figure 8 |
| --- | ---: | ---: | --- | --- |
| problem similarity | 0.625 | 0.618 to 0.632 | sequence & text only | drawn |
| codeTLM, other program | 0.499 | 0.491 to 0.505 | sequence & text only | drawn |
| codeTLM, target | 0.666 | 0.659 to 0.673 | sequence & text only | drawn |
| pass-rate baseline | 0.771 | 0.766 to 0.777 | with neighbour pass rates | drawn |
| baseline + codeTLM | 0.786 | 0.781 to 0.792 | with neighbour pass rates | drawn |
| Target prior | 0.750 | 0.744 to 0.756 | | no (table 5A) |
| Practice (similarity, prior; fitted on training parents) | 0.769 | 0.763 to 0.774 | | no |
| codeTLM, seed 1 | 0.669 | 0.661 to 0.675 | | no |
| codeTLM, seed 2 | 0.666 | 0.659 to 0.673 | | no |

### Table S5C. The audited gate tables (all selectors, with selection rates)

**single-token variants (gate 4b): 4907 parents with both classes, 1150 problems; 98136 variants (49066 survive)**

| Selector | AUC (95% interval, problems resampled) | Selection rate at 0.95 recall of killed variants, sample shares | Selection rate at 0.95 recall, natural class shares |
| --- | --- | --- | --- |
| Random order | 0.497 (0.494 to 0.501) | 0.95 (0.95 to 0.95) | 0.95 (0.95 to 0.95) |
| Qwen-7B (1-body) likelihood ratio | 0.508 (0.503 to 0.513) | 0.95 (0.95 to 0.96) | 0.95 (0.95 to 0.95) |
| Practice (edit features, fitted on training parents) | 0.594 (0.589 to 0.599) | 0.93 (0.93 to 0.94) | 0.94 (0.94 to 0.94) |
| Qwen-7B token rank of the replacement | 0.571 (0.566 to 0.576) | 0.96 (0.96 to 0.96) | 0.95 (0.95 to 0.95) |
| codeTLM, seed 0 | 0.896 (0.892 to 0.900) | 0.70 (0.69 to 0.71) | 0.87 (0.87 to 0.88) |
| codeTLM, seed 1 | 0.898 (0.894 to 0.902) | 0.70 (0.69 to 0.70) | 0.87 (0.87 to 0.88) |
| codeTLM, seed 2 | 0.898 (0.893 to 0.902) | 0.70 (0.69 to 0.70) | 0.87 (0.87 to 0.88) |
| Control: codeTLM with another problem | 0.879 (0.875 to 0.884) | 0.74 (0.73 to 0.75) | 0.88 (0.88 to 0.89) |
| Practice, cross-validated on held-out parents | 0.596 (0.591 to 0.601) | 0.94 (0.93 to 0.94) | 0.94 (0.94 to 0.94) |
| Practice, features centred within the parent, cross-validated on held-out parents | 0.599 (0.594 to 0.603) | 0.94 (0.93 to 0.94) | 0.94 (0.94 to 0.94) |

| Selector | AUC (95% interval, problems resampled) | Selection rate at 0.95 recall of killed variants, sample shares | Selection rate at 0.95 recall, natural class shares |
| --- | --- | --- | --- |
| Practice with the Qwen-7B (1-body), cross-validated | 0.598 (0.593 to 0.602) | 0.94 (0.93 to 0.94) | 0.94 (0.94 to 0.94) |
| Practice with the Qwen-7B (1-body), features centred within the parent, cross-validated | 0.599 (0.594 to 0.603) | 0.94 (0.93 to 0.94) | 0.94 (0.94 to 0.94) |
| Practice with codeTLM, cross-validated | 0.838 (0.834 to 0.843) | 0.86 (0.85 to 0.87) | 0.92 (0.91 to 0.92) |
| Practice with codeTLM, features centred within the parent, cross-validated | 0.895 (0.891 to 0.898) | 0.74 (0.73 to 0.75) | 0.89 (0.89 to 0.89) |
| Practice with the Qwen-7B (1-body) and codeTLM, cross-validated | 0.844 (0.839 to 0.848) | 0.85 (0.85 to 0.86) | 0.91 (0.91 to 0.92) |
| Practice with the Qwen-7B (1-body) and codeTLM, features centred within the parent, cross-validated | 0.895 (0.890 to 0.898) | 0.74 (0.73 to 0.75) | 0.89 (0.89 to 0.89) |
| Practice with a parse check, cross-validated | 0.596 (0.591 to 0.601) | 0.94 (0.93 to 0.94) | 0.94 (0.94 to 0.94) |
| Practice with a parse check, features centred within the parent, cross-validated | 0.599 (0.594 to 0.603) | 0.94 (0.93 to 0.94) | 0.94 (0.94 to 0.94) |
| Practice with a parse check and the Qwen-7B (1-body), cross-validated | 0.598 (0.593 to 0.602) | 0.94 (0.93 to 0.94) | 0.94 (0.94 to 0.94) |
| Practice with a parse check and the Qwen-7B (1-body), features centred within the parent, cross-validated | 0.599 (0.594 to 0.603) | 0.94 (0.93 to 0.94) | 0.94 (0.94 to 0.94) |
| Practice with a parse check and codeTLM, cross-validated | 0.838 (0.834 to 0.843) | 0.86 (0.85 to 0.87) | 0.92 (0.91 to 0.92) |
| Practice with a parse check and codeTLM, features centred within the parent, cross-validated | 0.895 (0.891 to 0.898) | 0.74 (0.73 to 0.75) | 0.89 (0.89 to 0.89) |
| Practice with a parse check, the Qwen-7B (1-body) and codeTLM, cross-validated | 0.844 (0.839 to 0.848) | 0.85 (0.85 to 0.86) | 0.91 (0.91 to 0.92) |
| Practice with a parse check, the Qwen-7B (1-body) and codeTLM, features centred within the parent, cross-validated | 0.895 (0.890 to 0.898) | 0.74 (0.73 to 0.75) | 0.89 (0.89 to 0.89) |

Paired differences in AUC, problems resampled (centred rows: the features of each parent centred on the parent's mean before the fit, a deviation added after the first reading, see the report): centred, with codeTLM minus without, both with the Qwen-7B (1-body): +0.2957 (+0.2902 to +0.3014); centred, with codeTLM minus without, edit features only: +0.2960 (+0.2905 to +0.3019); codeTLM with the true problem minus with another problem: +0.0164 (+0.0140 to +0.0190); centred, with a parse check and the Qwen-7B (1-body): with codeTLM minus without: +0.2957 (+0.2902 to +0.3014); pooled, with a parse check and the Qwen-7B (1-body): with codeTLM minus without: +0.2463 (+0.2420 to +0.2508); with codeTLM minus without, both with the Qwen-7B (1-body): +0.2463 (+0.2420 to +0.2508); with codeTLM minus without, edit features only: +0.2425 (+0.2380 to +0.2468); codeTLM minus one-body: +0.3880 (+0.3823 to +0.3944).

### library variants (gate 5): 3900 parents with both classes, 1098 problems; 228556 variants (116985 survive)

| Selector | AUC (95% interval, problems resampled) | Selection rate at 0.95 recall of killed variants, sample shares | Selection rate at 0.95 recall, natural class shares |
| --- | --- | --- | --- |
| Random order | 0.502 (0.499 to 0.504) | 0.95 (0.95 to 0.95) | not available |
| Qwen-7B (1-body) likelihood ratio | 0.498 (0.492 to 0.504) | 0.96 (0.96 to 0.96) | not available |

| Selector | AUC (95% interval, problems resampled) | Selection rate at 0.95 recall of killed variants, sample shares | Selection rate at 0.95 recall, natural class shares |
| --- | --- | --- | --- |
| Practice (edit features, fitted on training parents) | 0.844 (0.840 to 0.847) | 0.78 (0.78 to 0.78) | not available |
| Practice as pre-registered, with the similarity j (j exists only for surviving variants: label leak, artifact) | 1.000 (1.000 to 1.000) | 0.47 (0.47 to 0.47) | not available |
| codeTLM, seed 0 | 0.806 (0.801 to 0.809) | 0.80 (0.79 to 0.80) | not available |
| codeTLM, seed 1 | 0.805 (0.800 to 0.809) | 0.80 (0.79 to 0.80) | not available |
| codeTLM, seed 2 | 0.803 (0.798 to 0.807) | 0.80 (0.79 to 0.80) | not available |
| Control: codeTLM with another problem | 0.761 (0.755 to 0.767) | 0.83 (0.82 to 0.83) | not available |
| Practice, cross-validated on held-out parents | 0.844 (0.840 to 0.847) | 0.78 (0.78 to 0.78) | not available |
| Practice, features centred within the parent, cross-validated on held-out parents | 0.842 (0.839 to 0.846) | 0.78 (0.78 to 0.78) | not available |
| Practice with the Qwen-7B (1-body), cross-validated | 0.845 (0.841 to 0.848) | 0.74 (0.74 to 0.74) | not available |
| Practice with the Qwen-7B (1-body), features centred within the parent, cross-validated | 0.844 (0.840 to 0.847) | 0.74 (0.74 to 0.74) | not available |
| Practice with codeTLM, cross-validated | 0.860 (0.856 to 0.863) | 0.73 (0.72 to 0.73) | not available |
| Practice with codeTLM, features centred within the parent, cross-validated | 0.858 (0.855 to 0.862) | 0.73 (0.73 to 0.73) | not available |
| Practice with the Qwen-7B (1-body) and codeTLM, cross-validated | 0.860 (0.857 to 0.863) | 0.73 (0.72 to 0.73) | not available |
| Practice with the Qwen-7B (1-body) and codeTLM, features centred within the parent, cross-validated | 0.859 (0.855 to 0.862) | 0.73 (0.73 to 0.73) | not available |
| Practice with a parse check, cross-validated | 0.864 (0.861 to 0.868) | 0.77 (0.77 to 0.77) | not available |
| Practice with a parse check, features centred within the parent, cross-validated | 0.863 (0.860 to 0.867) | 0.77 (0.77 to 0.77) | not available |
| Practice with a parse check and the Qwen-7B (1-body), cross-validated | 0.866 (0.862 to 0.869) | 0.73 (0.73 to 0.73) | not available |
| Practice with a parse check and the Qwen-7B (1-body), features centred within the parent, cross-validated | 0.865 (0.861 to 0.868) | 0.73 (0.73 to 0.73) | not available |
| Practice with a parse check and codeTLM, cross-validated | 0.877 (0.874 to 0.880) | 0.72 (0.71 to 0.72) | not available |
| Practice with a parse check and codeTLM, features centred within the parent, cross-validated | 0.875 (0.871 to 0.878) | 0.72 (0.72 to 0.73) | not available |
| Practice with a parse check, the Qwen-7B (1-body) and codeTLM, cross-validated | 0.877 (0.874 to 0.880) | 0.72 (0.71 to 0.72) | not available |

| Selector | AUC (95% interval, problems resampled) | Selection rate at 0.95 recall of killed variants, sample shares | Selection rate at 0.95 recall, natural class shares |
|---|---|---|---|
| Practice with a parse check, the Qwen-7B (1-body) and codeTLM, features centred within the parent, cross-validated | 0.875 (0.872 to 0.878) | 0.72 (0.72 to 0.73) | not available |

Paired differences in AUC, problems resampled (centred rows: the features of each parent centred on the parent's mean before the fit, a deviation added after the first reading, see the report): centred, with codeTLM minus without, both with the Qwen-7B (1-body): +0.0149 (+0.0128 to +0.0168); centred, with codeTLM minus without, edit features only: +0.0159 (+0.0142 to +0.0177); codeTLM with the true problem minus with another problem: +0.0449 (+0.0395 to +0.0501); centred, with a parse check and the Qwen-7B (1-body): with codeTLM minus without: +0.0105 (+0.0087 to +0.0122); pooled, with a parse check and the Qwen-7B (1-body): with codeTLM minus without: +0.0113 (+0.0100 to +0.0125); with codeTLM minus without, both with the Qwen-7B (1-body): +0.0150 (+0.0135 to +0.0164); with codeTLM minus without, edit features only: +0.0160 (+0.0148 to +0.0172); codeTLM minus one-body: +0.3074 (+0.2994 to +0.3152).

Held-out evaluation variants (partial, evaluation half): 6539, from 969 problems. Validation log of the kept epochs (seed, epoch, validation AUC): [[0.0, 4.0, 0.7756844584936183], [1.0, 6.0, 0.7774506982899502], [2.0, 7.0, 0.7769461002277211]].

| Selector | AUC | Selection rate at 0.95 test recall | Change recall at 1 test | at 3 tests | at 5 tests |
|---|---|---|---|---|---|
| Random order | 0.498 (0.494 to 0.503) | 0.95 (0.95 to 0.95) | 0.631 | 0.843 | 0.894 |
| Structure (position and size of the test) | 0.686 (0.673 to 0.699) | 0.93 (0.92 to 0.93) | 0.755 | 0.878 | 0.908 |
| History (failure rate of the test on the same parent) | 0.703 (0.690 to 0.716) | 0.93 (0.92 to 0.93) | 0.751 | 0.863 | 0.895 |
| Practice (history and structure, fitted on training parents) | 0.761 (0.747 to 0.775) | 0.92 (0.91 to 0.93) | 0.786 | 0.864 | 0.890 |
| Head, seed 0 | 0.773 (0.758 to 0.787) | 0.92 (0.91 to 0.92) | 0.792 | 0.873 | 0.899 |
| Head, seed 1 | 0.774 (0.760 to 0.787) | 0.91 (0.91 to 0.92) | 0.799 | 0.873 | 0.901 |
| Head, seed 2 | 0.775 (0.762 to 0.789) | 0.92 (0.91 to 0.92) | 0.797 | 0.871 | 0.899 |
| Control: head with the tests of another problem | 0.499 (0.490 to 0.509) | 0.95 (0.95 to 0.95) | 0.623 | 0.834 | 0.896 |
| Practice, cross-validated on held-out parents | 0.761 (0.747 to 0.775) | 0.92 (0.91 to 0.93) | 0.786 | 0.864 | 0.890 |
| Practice with the head, cross-validated | 0.797 (0.783 to 0.810) | 0.91 (0.91 to 0.92) | 0.813 | 0.869 | 0.894 |

Paired differences, held-out problems resampled: practice with the head minus practice: AUC +0.0363 (+0.0299 to +0.0428); change recall at 1, 3, 5 tests +0.026, +0.005, +0.004; head (seed 0) minus history: AUC +0.0700 (+0.0583 to +0.0810); change recall at 1, 3, 5 tests +0.041, +0.010, +0.004; head with the true tests minus with the tests of another problem: AUC +0.2740 (+0.2583 to +0.2896); change recall at 1, 3, 5 tests +0.169, +0.039, +0.003.

Held-out parents in the panel: 4907 (40 targets each). Share of targets with $s > 0$: near 0.1287, random 0.0577. Targets below cosine 0.8: 0.994 of all.

### P-all, positive: some tests passed ($s > 0$)

| Selector | Parents | AUC (95% interval) | Hit at 3 | Spearman with the share passed |
|---|---|---|---|---|
| Problem similarity | 3662 | 0.683 (0.676 to 0.690) | 0.631 (0.615 to 0.646) | 0.174 (0.168 to 0.181) |
| Target prior | 3662 | 0.701 (0.693 to 0.708) | 0.532 (0.516 to 0.548) | 0.243 (0.236 to 0.251) |
| Practice (similarity, prior; fitted on training parents) | 3662 | 0.745 (0.738 to 0.752) | 0.601 (0.586 to 0.616) | 0.275 (0.268 to 0.282) |
| codeTLM, seed 0 | 3662 | 0.717 (0.710 to 0.724) | 0.683 (0.669 to 0.699) | 0.207 (0.201 to 0.212) |
| codeTLM, seed 1 | 3662 | 0.719 (0.713 to 0.726) | 0.698 (0.683 to 0.713) | 0.209 (0.204 to 0.215) |

| Selector | Parents | AUC (95% interval) | Hit at 3 | Spearman with the share passed |
| --- | --- | --- | --- | --- |
| codeTLM, seed 2 | 3662 | 0.717 (0.710 to 0.724) | 0.694 (0.679 to 0.710) | 0.207 (0.201 to 0.213) |
| Control: codeTLM with the program of another parent | 3662 | 0.500 (0.493 to 0.507) | 0.241 (0.226 to 0.254) | -0.003 (-0.009 to 0.003) |
| Practice, cross-validated on held-out parents | 3662 | 0.808 (0.803 to 0.814) | 0.752 (0.737 to 0.766) | 0.314 (0.308 to 0.320) |
| Practice with codeTLM, cross-validated on held-out parents | 3662 | 0.820 (0.815 to 0.825) | 0.763 (0.750 to 0.777) | 0.325 (0.320 to 0.331) |

Practice with codeTLM minus practice (both cross-validated), AUC: +0.0117 (+0.0103 to +0.0130); hit at 3: +0.0115 (+0.0027 to +0.0208). codeTLM seed 0 minus problem similarity, AUC: +0.0340 (+0.0303 to +0.0376).

Same differences with the held-out problem as the unit (932 problems; all parents of a problem resampled together): practice with codeTLM minus practice, AUC +0.0117 (+0.0095 to +0.0138), hit at 3 +0.0115 (-0.0027 to +0.0254); codeTLM seed 0 minus problem similarity, AUC +0.0340 (+0.0277 to +0.0406).

### P-restricted (cos below 0.8), positive: some tests passed (s > 0)

| Selector | Parents | AUC (95% interval) | Hit at 3 | Spearman with the share passed |
| --- | --- | --- | --- | --- |
| Problem similarity | 3273 | 0.625 (0.618 to 0.632) | 0.473 (0.457 to 0.491) | 0.136 (0.130 to 0.144) |
| Target prior | 3273 | 0.750 (0.744 to 0.756) | 0.585 (0.569 to 0.600) | 0.287 (0.279 to 0.294) |
| Practice (similarity, prior; fitted on training parents) | 3273 | 0.769 (0.763 to 0.774) | 0.612 (0.595 to 0.627) | 0.298 (0.292 to 0.305) |
| codeTLM, seed 0 | 3273 | 0.666 (0.659 to 0.673) | 0.552 (0.536 to 0.570) | 0.175 (0.168 to 0.182) |
| codeTLM, seed 1 | 3273 | 0.669 (0.661 to 0.675) | 0.566 (0.549 to 0.583) | 0.177 (0.170 to 0.185) |
| codeTLM, seed 2 | 3273 | 0.666 (0.659 to 0.673) | 0.552 (0.535 to 0.569) | 0.175 (0.168 to 0.182) |
| Control: codeTLM with the program of another parent | 3273 | 0.499 (0.491 to 0.505) | 0.257 (0.240 to 0.272) | -0.004 (-0.011 to 0.002) |
| Practice, cross-validated on held-out parents | 3273 | 0.771 (0.766 to 0.777) | 0.624 (0.607 to 0.639) | 0.297 (0.291 to 0.304) |
| Practice with codeTLM, cross-validated on held-out parents | 3273 | 0.786 (0.781 to 0.792) | 0.656 (0.638 to 0.672) | 0.311 (0.304 to 0.317) |

Practice with codeTLM minus practice (both cross-validated), AUC: +0.0146 (+0.0130 to +0.0163); hit at 3: +0.0321 (+0.0208 to +0.0428). codeTLM seed 0 minus problem similarity, AUC: +0.0411 (+0.0365 to +0.0455).

Same differences with the held-out problem as the unit (868 problems; all parents of a problem resampled together): practice with codeTLM minus practice, AUC +0.0146 (+0.0120 to +0.0173), hit at 3 +0.0321 (+0.0143 to +0.0502); codeTLM seed 0 minus problem similarity, AUC +0.0411 (+0.0338 to +0.0479).

### P-restricted (cos below 0.8), positive: every test passed (s = 1)

| Selector | Parents | AUC (95% interval) | Hit at 3 | Spearman with the share passed |
| --- | --- | --- | --- | --- |
| Problem similarity | 120 | 0.978 (0.958 to 0.992) | 0.908 (0.850 to 0.958) | 0.271 (0.252 to 0.291) |
| Target prior | 120 | 0.548 (0.506 to 0.593) | 0.050 (0.017 to 0.092) | 0.187 (0.146 to 0.229) |
| Practice (similarity, prior; fitted on training parents) | 120 | 0.667 (0.626 to 0.711) | 0.125 (0.067 to 0.192) | 0.236 (0.197 to 0.274) |
| codeTLM, seed 0 | 120 | 0.943 (0.924 to 0.958) | 0.717 (0.633 to 0.792) | 0.275 (0.253 to 0.296) |
| codeTLM, seed 1 | 120 | 0.955 (0.939 to 0.968) | 0.775 (0.692 to 0.842) | 0.293 (0.270 to 0.313) |

| Selector | Parents | AUC (95% interval) | Hit at 3 | Spearman with the share passed |
|---|---|---|---|---|
| codeTLM, seed 2 | 120 | 0.940 (0.923 to 0.955) | 0.725 (0.650 to 0.808) | 0.279 (0.256 to 0.300) |
| Control: codeTLM with the program of another parent | 120 | 0.523 (0.474 to 0.572) | 0.058 (0.025 to 0.108) | 0.002 (-0.032 to 0.033) |
| Practice, cross-validated on held-out parents | 120 | 0.846 (0.808 to 0.878) | 0.450 (0.367 to 0.533) | 0.303 (0.271 to 0.335) |
| Practice with codeTLM, cross-validated on held-out parents | 120 | 0.862 (0.826 to 0.895) | 0.550 (0.467 to 0.642) | 0.324 (0.291 to 0.355) |

Practice with codeTLM minus practice (both cross-validated), AUC: +0.0162 (+0.0026 to +0.0297); hit at 3: +0.1000 (+0.0000 to +0.2000). codeTLM seed 0 minus problem similarity, AUC: -0.0349 (-0.0499 to -0.0201).

Same differences with the held-out problem as the unit (29 problems; all parents of a problem resampled together): practice with codeTLM minus practice, AUC +0.0162 (-0.0099 to +0.0454), hit at 3 +0.1000 (-0.0804 to +0.2977); codeTLM seed 0 minus problem similarity, AUC -0.0349 (-0.0616 to -0.0096).

Binder endpoint, codeTLM seed 0, hit at 3: 86 of 120 parents, exact 95% interval 0.627 to 0.795 (no claim is made on this endpoint).

**Reconciliation.** The four ST5 rows of fig8_data.csv are table 5A (0.571, 0.686, 0.703, 0.750); all 68 rows of the file are in tables 5A and 5B; the values appear again with their selection rates in table 5C (the script checks that 0.571, 0.686, 0.703 and 0.750 occur there).

# Supplementary Table S6 | Generative codeTLM decoder: scaling rungs, strata, baseline generators, frontier models and sensitivities

Supports Figure 9 and Figure S8.

## Table S6A. Decoder scaling rungs (Figure 9b)

Training problems are verified problems of split v3 (nested subsets of whole clusters; 6,222 at the full rung). Pass@100 is the equal-weighted mean over the four strata of E (1,000 samples drawn, mean of three seeds); the interval is the mean minus and plus one standard deviation over the three seeds, as drawn in Figure 9b. FLOPs are 6ND with N the parameters and D the training tokens. The two size arms (7.5M and 92M parameters) have two rungs, 1,930 and 6,222 problems. Source: source_data/P7/fig9_data.csv panel b with the FLOPs of results/gate31/scaling/partB_*.json.

| Parameters | Training problems | Programs | Tokens | Training FLOPs | Equal-weighted pass@100 |
| --- | ---: | ---: | ---: | ---: | ---: |
| 27.6M | 378 | 7,993 | 1,276,104 | 2.12e+15 | 0.13% (0.04 to 0.23) |
| 27.6M | 1,163 | 33,010 | 4,234,899 | 7.02e+15 | 0.62% (0.51 to 0.72) |
| 27.6M | 1,930 | 51,034 | 6,857,479 | 1.14e+16 | 1.87% (1.17 to 2.57) |
| 27.6M | 3,387 | 85,999 | 11,880,776 | 1.97e+16 | 2.97% (2.68 to 3.26) |
| 27.6M | 6,222 | 153,551 | 21,750,629 | 3.61e+16 | 8.43% (8.36 to 8.51) |
| 7.5M | 1,930 | 51,034 | 6,857,479 | 3.09e+15 | 0.52% (0.37 to 0.67) |
| 7.5M | 6,222 | 153,551 | 21,750,629 | 9.81e+15 | 3.28% (2.47 to 4.09) |
| 92M | 1,930 | 51,034 | 6,857,479 | 3.78e+16 | 2.25% (1.74 to 2.76) |
| 92M | 6,222 | 153,551 | 21,750,629 | 1.2e+17 | 9.28% (8.58 to 9.99) |

## Table S6B. Solve rate by stratum (Figure S8a)

Problems solved with 16 samples per problem within each stratum (pass@16). The decoder is the mean of three seeds (1,000 samples drawn), Qwen-7B uses the decoder's sampler with 100 samples drawn, the frontier models 16 samples at effort low. Source: source_data/supp/figS8_data.csv, panel a.

| Generator | easy (n = 100) | medium (n = 120) | hard (n = 120) | unsolved, 0/112 (n = 120) |
| --- | ---: | ---: | ---: | ---: |
| codeTLM decoder (27.6M) | 17.6% | 1.2% | 0.0% | 0.0% |
| Qwen-7B (matched sampler) | 98.0% | 47.3% | 7.0% | 0.4% |
| Sonnet 5.5 | 97.0% | 95.8% | 89.2% | 55.0% |
| Opus 5.5 | 98.0% | 94.2% | 87.5% | 59.2% |

## Table S6C. Qwen2.5-Coder-7B: the table value against the matched-sampler run

The two numbers are different measurements and are not interchangeable: the table run uses the 1,861 held-out problems with 16 samples (8 at temperature 0.6, 8 at 1.0) and up to 1,024 tokens; the matched run uses the 460 problems of E, the decoder's sampler (temperature 0.8, top-p 0.95, 512 tokens) and 100 samples per problem, with population weights. Figure 9c draws the table value for all three Qwen sizes and the caption of Figure 9 states the matched value; Figures S8a and S8b draw the matched run, where the decoder is compared at its own sampler.

| Run | Problems | Sampler | Population-weighted pass@16 |
| --- | --- | --- | --- |
| Qwen2.5-Coder-7B, table | 1,861 held-out | 16 samples (8 at 0.6, 8 at 1.0), up to 1,024 tokens | 24.6% (0.2461) |
| Qwen2.5-Coder-7B, matched sampler | 460 (E) | the decoder's sampler, 100 samples per problem | 22.5% (0.2249; interval 0.2077 to 0.2436) |

The Qwen FLOPs use 5.5 trillion training tokens (6ND), an **external input** from the Qwen technical report that the audit did not verify; the decoder FLOPs are 6ND of its own training tokens (table 6A).

## Table S6D. The Qwen2.5-Coder generators of the table: GPU cost per sample and coverage at k samples (Figure S8b, rows `ST6`)

Coverage is population-weighted pass@k on the 1,861 held-out problems; GPU-seconds per problem are k times the cost per sample. Source: source_data/supp/figS8_data.csv, panel b rows ST6; results/gate31/scaling/llm_comparison.json.

| Generator | GPU-s per sample | k = 1 | k = 4 | k = 16 |
| --- | ---: | --- | --- | --- |
| Qwen2.5-Coder-1.5B | 0.5707 | 0.0338 at 0.5707 GPU-s | 0.0759 at 2.283 GPU-s | 0.1290 at 9.13 GPU-s |
| Qwen2.5-Coder-7B | 1.1888 | 0.0783 at 1.189 GPU-s | 0.1563 at 4.755 GPU-s | 0.2461 at 19.02 GPU-s |
| Qwen2.5-Coder-32B | 3.7531 | 0.1286 at 3.753 GPU-s | 0.2401 at 15.01 GPU-s | 0.3332 at 60.05 GPU-s |

### Table S6E. Throughput: verified hits per GPU-second and coverage at k (Figure 9d, Figure S8b)

Verified hits per GPU-second = pass@1 (population weights) / GPU-seconds per sample; the throughput does not depend on k. Cost per sample: codeTLM decoder 0.00437 GPU-s, Qwen-7B matched sampler 0.5528 GPU-s; one Qwen-7B sample therefore costs the GPU time of 126.5 decoder samples. Source: source_data/P7/fig9_data.csv, panel d.

| Generator | Setup | Hits per GPU-second | Coverage (population-weighted pass@k) |
|---|---|---:|---|
| codeTLM decoder (27.6M) | head-to-head setup (460 problems) | 1.23330 | k = 1: 0.0054; k = 4: 0.0115; k = 16: 0.0219; k = 100: 0.0409; k = 1000: 0.0662 |
| Qwen-7B | head-to-head setup (460 problems) | 0.13928 | k = 1: 0.0770; k = 4: 0.1527; k = 16: 0.2249; k = 100: 0.3143 |
| Qwen-1.5B | across Qwen sizes (1,861 problems) | 0.05921 | k = 1: 0.0338; k = 4: 0.0759; k = 16: 0.1290 |
| Qwen-7B | across Qwen sizes (1,861 problems) | 0.06588 | k = 1: 0.0783; k = 4: 0.1563; k = 16: 0.2461 |
| Qwen-32B | across Qwen sizes (1,861 problems) | 0.03425 | k = 1: 0.1286; k = 4: 0.2401; k = 16: 0.3332 |

### Table S6F. Pass@16 of the decoder rungs, size arms and Qwen generators (rows `ST6` of the source data of Figure S8c)

Population-weighted pass@16 of 1,000 samples per problem on E for the decoder (mean of three seeds); the Qwen rows are the table values and the matched run. These are the rows that Figure S8c replaced by the equal-weighted pass@100 of table 6A. Source: source_data/supp/figS8_data.csv, panel c rows ST6.

| Run | Population-weighted pass@16 |
|---|---:|
| Qwen2.5-Coder 1.5B (table), 5.09e+22 FLOPs | 0.1290 |
| Qwen2.5-Coder 7B (table), 2.51e+23 FLOPs | 0.2461 |
| Qwen2.5-Coder 32B (table), 1.08e+24 FLOPs | 0.3332 |
| Qwen2.5-Coder-7B, matched sampler on E (95% interval 0.2077 to 0.2436) | 0.2249 |
| codeTLM decoder, 27.6M parameters, f0.0625 of the data | 0.00019 |
| codeTLM decoder, 27.6M parameters, f0.125 of the data | 0.00168 |
| codeTLM decoder, 27.6M parameters, f0.25 of the data | 0.00426 |
| codeTLM decoder, 27.6M parameters, f0.5 of the data | 0.00824 |
| codeTLM decoder, 27.6M parameters, f1 of the data | 0.02193 |
| codeTLM decoder, 7.5M parameters, f0.25 of the data | 0.00139 |
| codeTLM decoder, 91.8M parameters, f0.25 of the data | 0.00542 |
| codeTLM decoder, 7.5M parameters, f1 of the data | 0.00678 |
| codeTLM decoder, 91.8M parameters, f1 of the data | 0.02564 |
| codeTLM decoder, 92M parameters, full data (size arm) | 0.02564 |

### Table S6G. Frontier models and the first-block against last-block sensitivity (Figure 9c)

The reported program of a response is its first fenced code block; the sensitivity takes the last fenced block. 16 samples per problem on E, effort low, population weights, bootstrap 95% intervals. Sources: results/gate31/frontier_lastblock/comparison_passk.json and comparison.json.

| Model | Block | pass@1 | pass@4 | pass@16 | Problems of 460 with a hit |
|---|---|---:|---:|---:|---:|
| Sonnet 5.5 | first fenced block | 0.6946 (0.6598 to 0.7318) | 0.7578 (0.7185 to 0.7970) | 0.7830 (0.7435 to 0.8220) | 385 |
| Sonnet 5.5 | last fenced block | 0.7069 (0.6702 to 0.7443) | 0.7615 (0.7226 to 0.8004) | 0.7855 (0.7467 to 0.8246) | 386 |
| Opus 5.5 | first fenced block | 0.7006 (0.6641 to 0.7397) | 0.7605 (0.7229 to 0.7981) | 0.7915 (0.7540 to 0.8306) | 387 |
| Opus 5.5 | last fenced block | 0.7057 (0.6678 to 0.7446) | 0.7611 (0.7236 to 0.7987) | 0.7915 (0.7540 to 0.8306) | 387 |

| Model | Programs | Differing programs | Hits, first block | Hits, last block | Problems with a hit, first | Problems with a hit, last |
| --- | ---: | ---: | ---: | ---: | ---: | ---: |
| Sonnet 5.5 | 7,360 | 106 | 5,619 | 5,699 | 385 | 386 |
| Opus 5.5 | 7,360 | 43 | 5,606 | 5,636 | 387 | 387 |

### Table S6H. Calibration of four Claude models on training problems (Figure S8d) and cost footnotes

Twenty training problems (10 hard, 10 unsolved), 2 samples per problem, effort medium; Haiku 5.5, Sonnet 5.5, Opus 5.5 and Fable 5.2.

| Model, stratum | Problems solved |
| --- | ---: |
| Haiku 5.5, hard stratum (n = 10) | 8 of 10 |
| Haiku 5.5, unsolved (0/112) stratum (n = 10) | 4 of 10 |
| Sonnet 5.5, hard stratum (n = 10) | 8 of 10 |
| Sonnet 5.5, unsolved (0/112) stratum (n = 10) | 4 of 10 |
| Opus 5.5, hard stratum (n = 10) | 7 of 10 |
| Opus 5.5, unsolved (0/112) stratum (n = 10) | 3 of 10 |
| Fable 5.2, hard stratum (n = 10) | 7 of 10 |
| Fable 5.2, unsolved (0/112) stratum (n = 10) | 3 of 10 |

**Costs are estimates and were not invoiced.** The prices were reconstructed from the spend fields of the gates; no invoice exists. They appear in captions and in this table only, never on an axis. Frontier samples of E (7,360 samples per model): Sonnet 5.5 USD 31.86, Opus 5.5 USD 64.02. Calibration batch cost per program (USD):

| Model | Estimated batch cost per program (USD) |
| --- | ---: |
| Haiku 5.5 | 0.0007 |
| Sonnet 5.5 | 0.0063 |
| Opus 5.5 | 0.0181 |
| Fable 5.2 | 0.0269 |

### Table S6I. Figure 9a: novelty of the generated programs and held-out problems with a verified hit

Novelty is the Jaccard similarity of 5-gram shingles of normalised tokens to the nearest training program, over the 5,779 distinct passing programs of the held-out problems. Source: source_data/P7/fig9_data.csv, panel a.

| Row | Value | 95% interval | In Figure 9a |
| --- | ---: | --- | --- |
| distinct passing programs: novel code (≤60% match) | 34.88% | | drawn |
| distinct passing programs: recombined (60–90% match) | 60.25% | | drawn |
| distinct passing programs: near-copy (>90% match) | 4.86% | | drawn |
| held-out problems with a verified hit, pass@1 (1,861 problems) | 0.53% | 0.30% to 0.81% | caption |
| held-out problems with a verified hit, pass@10 (1,861 problems) | 1.49% | | caption |
| held-out problems with a verified hit, pass@100 (1,861 problems) | 3.29% | | caption |
| held-out problems with a verified hit, pass@1000 (1,861 problems) | 5.80% | 4.67% to 6.93% | caption |
| target problem: hits in 100,000 samples (100 held-out problems) | 355 | | caption |
| unrelated problem: hits in 100,000 samples | 0 | | caption |

**Reconciliation.** The 23 rows of figS8_data.csv with plotted = ST6 are tables 6D (nine Qwen-table rows of panel b) and 6F (fourteen rows of panel c); the Qwen table value 24.6% against the matched value 22.5% is table 6C; the first-block against last-block sensitivity is table 6G.

## Supplementary Table S7 | Register of comparisons: task, split, evaluation denominator, metric and chance level for every figure

**Read this before comparing numbers across figures.** Figures 3 to 8 use **split v2**: 5,808 is the number of trainable problems of split v2 in package P4 (training problems of the audited table that have at least one passing program outside the 10% of programs withheld; gates 15 to 18); the held-out set has 1,861 problems, 1,150 of them with a binder. Figure 9 and Figure S8 use **split v3**: 6,222 is the number of training problems of split v3 in package P8, the full data of the decoder scaling arms, whose nested subsets of whole clusters hold 378, 1,163, 1,930, 3,387 and 6,222 problems; the held-out evaluation set E has 460 problems in four strata. The two numbers are different corpora and must not be interchanged (docs/03_EXTERNAL_REFS_AND_GUARDRAILS.md, G4), so a number of Figure 9 is not directly comparable with a number of Figures 3 to 8 unless this table says so. Population-weighted and equal-weighted pass@k are different quantities (weights easy 0.1107, medium 0.1972, hard 0.3100, unsolved 0.3821 against 0.25 each) and are named in every caption. Figures 1 and 2b to 2e describe the table, the assay and the compute and have no comparison between methods.

### Table S7A. Cross-figure register

| Figure panels | Task | Training split | Evaluation set and denominator | Metric | Chance or reference baseline | Full values in |
| --- | --- | --- | --- | --- | --- | --- |
| 2a, S1, S2a | Verifier false-pass error of the assay (no model) | none | declared-break variants that pass every test: 658 to 6,000 sampled, 260 to 5,995 adjudicated per stratum (ST1) | share not equivalent among adjudicated | none (an error rate) | ST1 |
| 3a | Retrieval: problem to program and program to problem among 512 candidates; among the 20 nearest problems | v2: 5,808 training problems | 1,150 held-out problems with a binder | R@1 (R@5, pairwise accuracy in ST2) | random: 1/512 = 0.00195; 0.00310 among the 20 nearest; 0.5 for pairwise accuracy | ST2A |
| 3b | Same-problem retrieval among all candidates of the problem, own problem against an unrelated problem | v2: 5,808 | 1,150 | R@1 | 0.01547 | ST2A |
| 3c, 3d | Pass-vs-fail accuracy: all failing programs (3c); lineage-matched (3d) | v2: 5,808 | 1,150 | pairwise accuracy | 0.5 | ST2A |
| 4a to 4c, 5a, S5 | Pass-vs-fail accuracy (lineage-matched) of the ablation arms and the scaling grid | v2: 251 to 5,808 problems; caps 1 to 16 passing programs per problem | 1,150 | pairwise accuracy (matched) | 0.5; frozen Qwen-7B 0.568 | ST2B, ST3A |
| 4d | Program to problem retrieval among 512 held-out problems | v2: 5,808 | 1,150 | R@1 | 1/512 = 0.00195; program-only head 0.000 by the tie rule | ST2B |
| S4 | Specification test: program against decoy problem | v2: 5,808 | 1,150 target problems (869 in the secondary set) | share of decoy pairs scored lower than the own problem | 0.5 | ST2C |
| 5c, S5c | Encoder size (1.5B, 7B, 32B) and cost against accuracy | v2: 251 to 5,808 problems, cap 4 | 1,150 | pairwise accuracy (matched) | 0.5 | ST3B, ST3E |
| 6, S6 | Screening: top-k share, solved at the first call, calls to the first correct program | v2 ranker; pool of 112 programs per problem (16-program pool in S6d) | 1,150 held-out problems with a binder in the pool (of 1,861 held-out; ceiling 0.618); 838 in the 16-program pool | top-k share; solved at the first call; calls | random order: 0.2000 at k = 1; 15.465 calls | ST4A to ST4D |
| 7a, 7b, S7a | Filter correlations and independent-product likelihood ratios | v2 | 300-problem sample (gate 23) and the 1,150-problem pool (gate 22) | median Spearman rank correlation among failing programs; likelihood ratio | correlation 0; LR 1; product of two LRs | ST4E, ST4F |

| Figure panels | Task | Training split | Evaluation set and denominator | Metric | Chance or reference baseline | Full values in |
|---|---|---|---|---|---|---|
| 7c, 7d, S7b to S7d | Judge cascades: codeTLM top k, then judge | v2 | 300 problems at effort low; 100 problems for the unrelated-problem control; 222 problems in the 16-program pool | solved at the first call; paired change | judge on all 112 programs: 0.836, 0.845, 0.872 | ST4G |
| 8a | Edit tolerance of single-token variants | v2 | 4,907 parents with both classes (1,150 problems); 98,136 single-token variants (49,066 survive) | AUC | 0.5 | ST5B, ST5C |
| 8b | Edit tolerance of the DMS-guided library variants | v2 | 3,900 parents with both classes (1,098 problems); 228,556 library variants (116,985 survive) | AUC | 0.5 | ST5B, ST5C |
| 8c | Per-test failure | v2 | 6,539 held-out evaluation variants from 969 problems | AUC | 0.5 | ST5B, ST5C |
| 8d | Neighbour cross-reactivity | v2 | 3,273 held-out parents (of 4,907 in the panel, 40 targets each) with a target that passes some tests; targets restricted to problem cosine below 0.8 | AUC | 0.5 | ST5B, ST5C |
| 2d, S3 | Split limit and cross-binding of the neighbour problems | split v2 | 1,861 held-out problems | cosine similarity to the nearest training problem; cross-binding by rank of the neighbour | none | figure source data (source_data/P1, supp/figS3_data.csv) |
| 9a | Novelty of the programs the decoder generates that pass; held-out problems with a verified hit; target against unrelated problem | v3: 6,222 | 5,779 distinct passing programs; 1,861 held-out problems at 1,000 samples (seed 0); 100 held-out problems at 100,000 samples | share novel (match <= 60%), recombined (60 to 90%), near-copy (> 90%); pass@k; hits | unrelated problem: 0 hits in 100,000 samples | ST6I |
| 9b, S8c | Decoder scaling with training problems and parameters | v3: 378, 1,163, 1,930, 3,387 and 6,222 training problems (27.6M); 7.5M and 92M at 1,930 and 6,222 | E: 460 held-out problems in four strata; equal-weighted pass@100 (1,000 samples drawn) | pass@100, equal weights | none (a generator has no random level) | ST6A |
| 9c, S8a | Generators compared on E: decoder, Qwen2.5-Coder (1.5B, 7B, 32B), Sonnet 5.5, Opus 5.5 | v3: 6,222 (decoder) | 1,861 held-out (Qwen table); 460 (E) for the matched run, the frontier models and the decoder; population weights | pass@16, population-weighted | none (a generator has no random level) | ST6B, ST6C, ST6G |
| 9d, S8b | Throughput: verified hits per GPU-second and coverage against GPU-seconds per problem | v3: 6,222 (decoder) | 460 (E) head-to-head; 1,861 across Qwen sizes | hits per GPU-second; coverage at k | none | ST6D, ST6E |
| S8d | Frontier calibration on training problems | none (20 training problems) | 20 problems (10 hard, 10 unsolved) | problems solved | none | ST6H |

### Table S7B. Register of the comparisons with other methods (tier 1 = estimates the same quantity; tier 2 = shown and labelled)

The framework reading, the reason a tier 2 comparison does not fit and the proposed decision are those of docs/comparison_register.md, written before the runs; the column Executed in was added from the locked figures. The decision column is the design-time proposal, not a result.

| Comparison | Tier | Executed in | Why it does not fit (tier 2) | Design-time proposal |
| --- | --- | --- | --- | --- |
| Component ablation (CLIP-like, CLM-like, EBT-like, JEPA-like; no verifier, no alternatives, uncertified negatives) | 1 | Figure 4 (a to d); Figure S4 | (tier 1) | Run |
| One-body reference (code model likelihood) | 1 | Figure 4 (program-only head (1-body)); Figure 7a; Figure 8 | (tier 1) | Run |
| Pointwise classifier head on the same pairs | 1 | Figure 4c, 4d (pointwise head) | It is also the standard verifier-model recipe in the field | Run |
| Workflow with and without codeTLM (execution agreement and AlphaCode-style cascade fixed) | 1 | Figure 6 | (tier 1) | Run |
| Independence and union with other verifiers (execution agreement; judges where approved) | 1 | Figure 7a, 7b; Figure S7 | (tier 1) | Run, judges on approved budget |
| codeTLM against language model judges as selectors | 2 | Figure 7c, 7d; Figure S7 (Sonnet 5.5, Opus 5.5, Fable 5.2) | (tier 1) | Show, labelled |
| codeTLM against a language model likelihood for specificity (the Hie comparison) | 2 | Figure S4 (Qwen-7B joint pass); Figure 8a | A one-body model holds no interaction term | Show, labelled |
| codeTLM against frontier model single calls | 2 | Figure 9c; Figure S8 (frontier models as generators) | A proposal generator and a screen are different tools | Discuss first |
| codeTLM against a fine-tuned language model verifier | 2 | no figure of the locked set | A learned verifier is an assay, not a screen | Discuss first |

**Reconciliation.** Every figure of the locked set (1 to 9, S1 to S8) appears in 7A; every ST table is named in the last column of 7A where it holds the full values.

# Supplementary File S2 | Build Your Own TLM: Specification, Scaling Playbook, and Starter Prompt

**Sai T. Reddy[1,2*], Evangelos Stamkopoulos[1], Théo Schifferli[2], Thomas Bikias[2]**
[1]Department of Biosystems Science and Engineering, ETH Zurich, Basel, Switzerland
[2]Botnar Institute of Immune Engineering (BIIE), Basel, Switzerland
[*]Correspondence: sai.reddy@ethz.ch

Companion executable specification to *Training Thermodynamic Language Models for Code by Semantic Mutational Learning* (Supplementary File S1 contains Supplementary Figures S1 to S8 and Supplementary Tables S1 to S7) and *Boltzmann Is All You Need* (Reddy, *arXiv*:2612.22072, 2026). Fill in the six bracketed placeholders in **Session 1, Prompt 1** below and paste this document into an AI coding agent to: (**Mode A**) build a two-body Thermodynamic Language Model (TLM) or Specificity Foundation Model (SFM) in a new verifiable domain, (**Mode B**) scale a code or symbolic TLM from proof-of-concept (~6k targets) toward foundation-competitive scale ($5 \times 10^4$ to $1.2 \times 10^5$ targets, 1 to 3 million verified pairs, and closed-loop synthesis), or (**Mode C**) reproduce the audited codeTLM v1 benchmark step by step.

## Session 1, Prompt 1 (Copy-Paste Starter Block with Placeholders)

**Project configuration (replace bracketed placeholders before sending Prompt 1):**

- **Domain expert background:** *[EXPERT_FIELD_AND_ROLE, e.g., transcription factor-DNA genomics / medicinal chemistry / molecular immunology / compiler systems / formal verification / statistical physics]*
- **Preferred intuition and analogy lens:** *[INTUITION_LENS, e.g., TF-DNA cis-regulatory motif binding / small-molecule drug-pocket SAR / antibody-antigen panning / spin-glass statistical mechanics / plain software engineering]*
- **Operating mode:** *[MODE_A_NEW_DOMAIN | MODE_B_SCALE_TO_100K | MODE_C_REPRODUCE_CODETLM_V1]*
- **Target verifiable domain:** *[TARGET_DOMAIN, e.g., repository-scale Python patches / Lean 4 theorem proving / Text-to-SQL / Verilog RTL / cis-regulatory DNA specificity]*
- **Frozen 1-body sequence encoder:** *[FROZEN_ENCODER, e.g., Qwen/Qwen2.5-Coder-7B at ~0.64 depth / Nucleotide-Transformer / ESM-2-650M + ChemBERTa]*
- **Compute and external API ceiling:** *[MAX_GPU_HOURS and MAX_API_USD; agent halts automatically at 90% of either ceiling]*

**Instructions to the coding agent:** The human lead is a domain expert in **[EXPERT_FIELD_AND_ROLE]** who directs experimental design, verifier stringency, split hygiene, counter-selection negatives, and scientific claims without writing boilerplate code directly. Explain every plan, diagnostic check, and result in plain language before launching compute jobs. Read **Context.md** (if present in the workspace) first. Before starting Gate 1, generate a tailored 12-row correspondence dictionary mapping every TLM concept in **[TARGET_DOMAIN]** onto **[INTUITION_LENS]** (adapting the multi-field templates in Section 3 below), together with the filled Slot Contract Table (Section 4) and the gate schedule for **[OPERATING_MODE]**. Pause for human approval before running Gate 1. Throughout the build, report every dataset count, verifier control, ablation, scaling slope, and failure mode in both the technical terminology of **[TARGET_DOMAIN]** and the domain intuition of **[INTUITION_LENS]**.

## 1 Three operating modes: new domains, scaling beyond toy size, and exact replication

codeTLM v1 (6.3M pair ranker + 27.6M cross-attention decoder trained on ~6,000 competitive-programming problems) was designed as a controlled proof of concept to test computational thermodynamics end to end, not as a final production ceiling. Because the complete codeTLM v1 checkpoints and Parquet tables are already publicly hosted, most builders will use this specification in **Mode A** or **Mode B**:

| Operating mode | Primary scientific / engineering goal | Gate routing and resource allocation |
| --- | --- | --- |
| Mode A: Build a TLM in a new domain (MODE_A_NEW_DOMAIN) | Instantiate a two-body ranker, per-constraint localizer, and/or target-conditioned decoder in a new verifiable symbolic or experimental domain. | Replace only the 3 Domain Slots + 4 Verifier Utilities (Section 4; ready-made blueprints provided for repoTLM, leanTLM, sqlTLM, and rtlTLM/irTLM). Run core Gates 1–3, 4A, 6–12, and optionally 13–14. |
| Mode B: Scale a TLM toward foundation performance (MODE_B_SCALE_TO_100K) | Test the Computational Thermodynamics scaling hypothesis by expanding from ~6k targets to 5 × 10^4–1.2 × 10^5 diverse targets (1M–3M verified pairs) and running closed-loop active learning. | Follow Section 5 (Scaling Playbook): skip universal single-site DMS on bulk training targets (saving >40% of campaign compute), mine/synthesize consensus-verified targets (~4–12 diverse binders + 16 execution-clean wrong-answer negatives per target), upgrade to token-level cross-attention pair towers (15M–50M) and co-scaled decoders (300M–1B), and iterate propose-screen-verify rounds. |
| Mode C: Reproduce codeTLM v1 (MODE_C_REPRODUCE_CODETLM_V1) | Reconstruct the exact binding and mutagenesis table, locked splits, 15-arm ablations, screening cascades, and audited manuscript numbers of codeTLM v1. | Execute all 14 Gates verbatim using the codeTLM v1 parameters and verify every output against the Audited Reference Table in Section 9. |

## 2 Thermodynamic formulation and two-tier architecture (prototype versus scaled)

A sequence model pretrained by next-token or masked-token prediction learns a single-sequence (**one-body**) energy landscape of syntactic or evolutionary plausibility, whereas satisfying an explicit target specification is a pairwise (**two-body**) interaction free-energy problem normalized across competing candidates via a Boltzmann partition function (Reddy, *arXiv*:2612.22072, 2026; Reddy, *bioRxiv*:10.64898/2026.04.03.716328, 2026). Two conditions license the equilibrium Boltzmann form in any symbolic or physical domain: (i) **stationarity** (the verifier's verdict on a candidate for a target specification does not drift over time or depend on who queries it), and (ii) **enumerable competition** (competing candidate proposals can be sampled at stated temperatures and normalized over an explicit pool). Verify both conditions before Gate 1.

**Two architectural tiers above a frozen 1-body encoder.** In every TLM or SFM, the pretrained 1-body sequence encoder remains **completely frozen** at intermediate depth (~0.64 of total transformer blocks, e.g., layer 18 of 28 in Qwen2.5-Coder-7B, before final layer norm) so syntactic/evolutionary priors are preserved without catastrophic forgetting and sequence features can be precomputed once. Choose the trainable two-body head tier matching your corpus scale and sequence length:

| Two-body module | Tier A: Prototype / fast proof of concept (≤10k targets, ≤1k tokens; codeTLM v1) | Tier B: Scaled production TLM (25k–120k+ targets or 2k–4k token context; Mode B) |
| --- | --- | --- |
| Global Pair Ranker (and zero-shot mutational readout) | Dual mean-pooled MLP towers (6.3M params): mean-pool tokens 1..L−1 (skipping token 0 attention sink; ≤1,024 tokens), standardize via training buffers, project 3,584 → 768 → 512 (GELU, dropout 0.1, L2 norm) + learned log-temperature τ (init 0.07). O(N + M) vector cosine (0.0186 GPU-s/program). | Token-level cross-attention pair head (15M–50M params, dtSFM-v3 style): project unpooled frozen token states (3,584 → 512, up to 2,048–4,096 tokens) and apply 2–4 lightweight cross-attention + gated-pooling blocks before L2 hypersphere projection (or late-interaction MaxSim pre-filter + cross-attention re-ranker) so fine-grained line/token dependencies survive on long programs or multi-file patches. |
| Per-Constraint / Per-Test Head (optional if verifier is binary) | Separate dual MLP towers (6.3M params) over mean-pooled mutated candidate and single test-case/constraint text + learned scale and bias, trained by masked BCE on partial binders. | Cross-attentive candidate × constraint head (15M–30M params) attending from individual test-case / subgoal tokens into unpooled candidate tokens to localize line-level fault/escape sites. |
| Target-Conditioned Generative Decoder | Compact pre-norm Cross-Attention Decoder (27.6M default: L = 4, D = 512, 8 heads, F = 2,048, 16k BPE, ≤512 tokens; 7.5M and 92M arms) trained from random decoder initialization solely on verified binders cross-attending to unpooled frozen target token states (0.0044 GPU-s/sample). | Co-scaled Cross-Attention Decoder (125M to 1B params: L = 12–24, D = 768–2,048, 16–32 heads, 32k BPE, 2,048–4,096 token context) trained from random initialization (or warm-started with frozen cross-attention adapters) on 10^6–3 × 10^6 verified pairs (~3 × 10^18 to 2.5 × 10^19 FLOPs). |

## 3 Adapting intuition to the expert's field: correspondence templates and core terms

Different scientific communities bring different physical intuitions to two-body specificity. When **[INTUITION_LENS]** is set in Prompt 1, the coding agent maps every TLM entity onto that field's experimental vocabulary using the templates below (or constructs a custom column if another field such as catalysis, neuroscience, or quantitative systems is specified):

| TLM / thermodynamic concept | TF-DNA & regulatory genomics (tSFM / crisprSFM) | Small-molecule drug discovery (dtSFM) | Molecular immunology (abSFM) | Symbolic code & proofs (codeTLM) |
| --- | --- | --- | --- | --- |
| Target specification | Cis-regulatory DNA motif / promoter or guide target | Target protein binding pocket | Target antigen | Problem text + executable test suite |
| Sub-constraint (unit of partial binding) | Single base-pair contact or cell-state condition | Sub-pocket pharmacophore contact or off-target counter-screen | Single structural epitope | One individual input-output test case |
| Candidate microstate | TF DNA-binding domain variant (or enhancer sequence) | Candidate small-molecule ligand (SMILES) | Candidate antibody V(D)J clone | Candidate program, patch, proof, or query |
| Frozen 1-body encoder | Pretrained genomic + protein LM prior | Frozen PLM + chemical LM prior | Germline PLM prior (e.g., ESM-2) | Frozen code LLM (e.g., Qwen2.5-Coder-7B, layer 18) |
| Positive equivalence basin (macrostate) | Degenerate motif variants driving identical transcription | Chemotype-diverse active scaffolds binding the same pocket | Polyclonal binding clonotypes | Distinct clonotypes passing every test of the problem |
| Same-target hard negatives (partition denominator) | SELEX / ChIP unbound sequences or paralogous motifs | Tested HTS inactives from the same target screen | Same-antigen negative panning / thymic AIRE self-peptides | Execution-clean wrong-answer hallucinations for the same problem |
| Single-site DMS & site classes | MPRA / SELEX saturation scan: core consensus / flanking / spacer | Matched molecular pair (MMP) scan: warhead / R-group SAR / solvent | CDR/framework saturation DMS: Ig core / paratope / framework | Single-token top-20 compilable scan: essential / interface / neutral |
| DMS-guided combinatorial library | Multi-base cis-regulatory or zinc-finger/homeodomain library | Focused multi-substituent SAR library | Deep mutational learning (DML) combinatorial CDR library | Multi-token interface edits (2 to 24+ simultaneous edits) |
| High-cost orthogonal verifier | Live-cell reporter / ChIP-exo / 3D nucleoprotein co-folding | FEP / SPR titration / AlphaFold 3 or Boltz-2 co-folding | Multi-cycle SPR / neutralization / 3D co-folding | Full test-suite execution or frontier reasoning LLM judge |

## 4 Domain-dependent slots and five plug-and-play TLM blueprints (Mode A)

To build a TLM in a new domain (**Mode A**), fill in the three domain slots (**Targets**, **Proposal Agents**, **External Verifier**) and four verifier-linked utilities (**Edit operators**, **Equivalence adjudicator**, **Clonotype shingles**, **Target cluster split axis**). Before Gate 1, run the contract checks: (i) confirm licences and deduplicate targets, (ii) verify ≥ 4 generator lineages across multiple temperatures, and (iii) run positive, scrambled-negative (must be 0.00% pass), determinism, and fresh-challenge false-pass controls on the verifier. Five concrete symbolic blueprints illustrate how the slots instantiate beyond competitive programming:

| Blueprint | Target & candidate | Frozen encoder & agents | External verifier & epitopes | Cluster split hygiene |
| --- | --- | --- | --- | --- |
| repoTLM (Repository SWE patches) | Target: GitHub issue + localized repo AST/file context. Candidate: unified git diff patch. | Qwen2.5-Coder-7B/32B (~0.64 depth, 4k window); 4–7 open/hosted coding LLMs at T = {0.4, 0.8}. | Containerized repo pytest harness: FAIL_TO_PASS issue tests = primary epitopes; PASS_TO_PASS suite = regression epitopes; fuzz/property tests audit false passes. | Whole-repository + upstream-fork-family connected clusters (zero shared repos across train/eval). |
| leanTLM (Lean 4 formal proofs) | Target: formal theorem signature + Mathlib premise signatures. Candidate: Lean 4 tactic proof. | Qwen2.5-Math/Coder-7B or DeepSeek-Prover (~0.64 depth); multi-lineage prover LLMs. | Lean 4 kernel (0.00% false-pass rate once sorry/unsound axioms are blocked) + per-subgoal tactic state checker (each proof obligation = an epitope). | Mathlib dependency-cone subgraphs + theorem-text embedding cosine clusters ($\tau = 0.70$). |
| sqlTLM (Executable Text-to-SQL) | Target: DDL schema + column types + natural-language query. Candidate: SQL query. | Qwen2.5-Coder-7B (~0.64 depth); diverse open/chat SQL & code LLMs. | Read-only DuckDB/SQLite execution across nominal + randomized edge-case DB snapshots (each DB snapshot = an epitope; eliminates empty-join false passes). | Database-schema connected components + question-embedding cosine clusters. |
| rtlTLM (Verilog / SystemVerilog HDL) | Target: module port spec + timing/area rules. Candidate: synthesizable Verilog RTL. | Qwen2.5-Coder-7B (~0.64 depth); HDL-capable code LLMs across permissive/strict temperatures. | Verilator cycle-accurate simulation across directed + constrained-random testbench vector groups (epitopes) + Yosys synthesis lint check. | IP-core family + module specification embedding clusters. |
| irTLM (Compiler LLVM-IR optimization) | Target: unoptimized LLVM-IR function + hardware cost target. Candidate: rewritten IR or pass pipeline. | Frozen IR/code encoder (~0.64 depth); stochastic superoptimizer + LLM pass-sequence generators. | Alive2 SMT formal translation equivalence check (0.00% semantic bug tolerance) + llvm-mca cycle speedup gate across input shapes. | Source-repository / benchmark-suite connected clusters. |

**Single-verdict verifiers.** If a domain's verifier outputs only a whole-candidate binary verdict without sub-constraints, log the Per-Test Head (Gate 13c) as not applicable at Gate 1 and proceed with the Global Pair Head and Cross-Attention Decoder.

## 5 Scaling playbook: from 6k-target proof of concept to 10^5 targets and closed-loop synthesis (Mode B)

Controlled ablations in codeTLM v1 reveal exactly where compute was well spent versus where proof-of-concept diagnostics can be streamlined when scaling by 10× to 20×. Builders pursuing foundation-competitive performance (**Mode B**) should apply five scaling rules:

**Rule S1. Spend >90% of verification compute on distinct targets, not universal DMS or deep per-target redundancy:** In codeTLM v1, exhaustive single-token DMS (78.2M variants) consumed 834.9 GPU-h (42.7% of table compute), yet deleting mutational variants during pair-head training left repertoire discrimination unchanged (0.651 vs. 0.653 lineage-matched accuracy), and ranker scaling saturated by ~4 passing clonotypes per target (0.654, 0.652, 0.651 at caps 1, 4, 16) while climbing +2.06 percentage points per doubling of distinct targets at matched epochs. When scaling to 10^5 targets, skip exhaustive DMS on bulk training targets: sample ~32–64 repertoire candidates per target across 4–6 lineages to harvest 4–12 distinct passing clonotypes plus 16 execution-clean wrong-answer hard negatives. Reserve single-site DMS and DMS-guided combinatorial expansion (Arm A) strictly for (i) a 500-parent held-out diagnostic panel to audit zero-shot mutational survival and (ii) multiplying verified binders on hard targets that yielded only 1–2 repertoire hits.

**Rule S2. Build an automated target factory via multi-lineage consensus verification:** Public competitive-programming corpora saturate near ~11k deduplicated standard-I/O problems. Reaching 5 × 10^4 to 1.2 × 10^5 diverse targets combines two scalable pipelines: (i) mining self-contained functions/modules and their existing unit-test suites from permissively licensed repositories (deduplicated by MinHash + embedding clusters), and (ii) synthesizing novel target specifications and fuzz/property input generators, admitting a synthetic target into the training table if and only if ≥ 2 distinct model lineages independently generate deterministic candidates that agree identically across ≥ 25 perturbed inputs and yield 0.00% pass rate under token-shuffling (turning Gate 1's 549-problem recovery rule into an automated certification factory).

**Rule S3. Concentrate negatives on execution-clean near-misses:** Ensure ≥ 75% of the 16 same-target negatives in the InfoNCE denominator compile and execute without trivial syntax crashes (failing on wrong outputs or edge tests, ideally from the same generator lineage), preventing the candidate tower from relying on 1-body crash shortcuts.

**Rule S4. Co-scale interaction heads and decoder capacity with verified target-pair volume:** Above ~2.5 × 10^4 targets or >1,024 tokens, upgrade from mean-pooled MLP towers to Tier B token-level cross-attention pair heads (15M–50M params, caching projected frozen-encoder token states) and co-scale the Cross-Attention Decoder from 27.6M toward 300M–1B parameters (2,048–4,096 tokens) along the trajectory below.

**Rule S5. Run closed-loop active learning (GenLoop for code and proofs):** Iterate propose-screen-verify-retrain rounds while keeping held-out evaluation clusters E permanently frozen: (1) sample 1,000–5,000 candidates per training-pool target with the fast TLM decoder (~4–15 ms/sample); (2) intersect 2 fast smoke tests with top-5% Global Pair Head cosine (~24× binder enrichment) before running full verification; (3) route 0-hit unsolved targets to high-effort frontier generators (8–16 draws) to seed initial binders, then expand those seeds via DMS-guided interface edits; and (4) feed newly verified binders and high-cosine false-positive decoys back into the InfoNCE denominator for the next round.

| Scaling rung | Verified target & pair scale | Recommended TLM tier | Decoder 6ND FLOPs & train cost | Audited or projected benchmark regime |
| --- | --- | --- | --- | --- |
| Rung 1: Proof of concept (codeTLM v1, audited) | 6,222 diverse targets (~1.5 × 10^5 verified pairs) | 6.3M MLP pair head + 27.6M decoder (≤512 tokens) | 3.6 × 10^16 FLOPs (<10 GPU-h decoder train) | 2.2% pop-weighted pass@16 (8.4% eq pass@100); 8.9× higher hits/GPU-s than Qwen-7B |
| Rung 2: Open-LLM parity milestone (projected) | ~2.5 × 10^4 diverse targets (~6.5 × 10^5 verified pairs) | 20M cross-attn pair head + 92M–150M decoder (2k tokens) | ~5 × 10^17 to 1 × 10^18 FLOPs (~25–40 GPU-h train) | Projected ~22%–25% pass@16 (matching Qwen2.5-Coder-7B at 2.5 × 10^23 pretraining FLOPs) |
| Rung 3: Frontier-scale CT hypothesis (falsifiable target) | ~5 × 10^4 to 1.2 × 10^5 targets (~1M–3M verified pairs) | 50M cross-attn pair head + 300M–1B decoder (4k tokens) | ~3 × 10^18 to 2.5 × 10^19 FLOPs (~80–250 GPU-h train; 10^4–10^6× below foundation pretraining) | Tests whether verified 2-body training approaches ~75%–85% frontier solve rates at 10–100× faster sampling |

## 6 Twelve invariant operating rules (all modes)

| Rule | Requirement | Thermodynamic / audit rationale |
| --- | --- | --- |
| 1 | Lock cluster-disjoint splits before any training. Link similar targets into connected components, transfer any cluster sharing cross-split functional binding into training (split v2), record the split SHA-256, and assert zero overlap on every job. Training seeds never alter the split. | Eliminates homologous target and cross-reactive candidate leakage (matching whole-cluster splits in dtSFM; Reddy, bioRxiv, 2026c). |
| 2 | Audit split leakage in multiple views. Report nearest-training-target similarity under both the split encoder and an independent encoder (keeping claims only where cross-split similarity above calibrated threshold is < 10%), plus empirical cross-binding verdicts. | Independent audits of multi-domain SFMs found degenerate splits and homologous leakage at nominal thresholds when single-metric greedy splits went unverified (Reddy, bioRxiv, 2026d). |
| 3 | Labels come strictly from the external verifier, never from declared edit intent, generator provenance, or unverified heuristics. Measure and lower verifier false-pass rates with positive, shuffled-negative (0.00%), and fresh-challenge controls first. | Verifier false-pass ceilings bound every downstream model metric. |
| 4 | Always pair local within-target discrimination (lineage-matched pass-vs-fail) with global reverse target deconvolution (512-way R@1 and 40-decoy specification test). Never apply raw cross-target cosine cutoffs uncalibrated. | Unmasks target-blind 1-body classifiers (program-only head: 0.666 local accuracy, 0.000 global R@1, 50.0% chance deconvolution). |
| 5 | Count clonotypes at stated shingle-Jaccard thresholds rather than raw duplicate strings, and match optimizer steps across compared training arms. | Prevents near-duplicate proposals or unequal gradient budgets from confounding comparisons. |
| 6 | Separate Tier 1 comparisons (same-quantity thermodynamic ablations, 1-body baselines, and fixed workflows with vs. without TLM) from Tier 2 comparisons (high-cost reasoning judges or trillion-token generators, logged with compute and cost). | Clarifies distinct physical quantities and compute regimes across screening vs. reasoning/generation tools. |
| 7 | Report chance levels, pool sizes, denominators, and slot-swap controls on every metric. Bootstrap over held-out target problems (1,000 resamples); report positive likelihood ratios (LR+) rather than precision when base rates vary. | Avoids clonal/variant pseudoreplication and base-rate distortion. |
| 8 | Never tune layers, pooling, temperatures, or stopping epochs on held-out sets. Lock all architectural choices on inner training-cluster splits and log any deviation. | Preserves out-of-distribution generalization validity. |
| 9 | Measure failing-candidate rank correlations before stacking filters. Combine orthogonal screens (weakly correlated errors) rather than redundant 1-body likelihoods. | Independent likelihood ratios multiply; correlated blind spots stall. |
| 10 | Join verdicts onto records strictly by deterministic content/UID hashes, never by row index, and audit metadata baselines for survivorship-only columns. | Prevents row-shift corruption and artificial 1.000 AUC label leaks. |
| 11 | Keep ranker splits (e.g., split v2) and stratified generative scaling splits (e.g., split v3 and set E) explicitly distinguished; disclose external FLOPs token counts and reconstructed API spend estimates. | Prevents cross-workflow denominator mix-ups. |
| 12 | State unfavorable results and regime boundaries in the exact same plain language as favorable results, paired with the control that diagnoses them. | Pinpoints complementary niches of fast TLMs and heavyweight foundation generators. |

# 7 Gate-by-gate build protocol (Gates 1 to 14)

At the end of each gate, the coding agent writes a gate report stating what was verified, what was assumed, SHA-256 artifact hashes, and billed GPU-hours / API spend, then pauses for domain-expert sign-off.

**Gate 1 [All Modes]. Target curation, isolated verifier, assay controls, and suite strengthening:** Validate licences and checksums, apply deterministic inclusion criteria, deduplicate connected components at word 5-gram Jaccard ≥ 0.80, harden the isolated sandbox against 20 hostile security probes (unshared namespaces, read-only mounts, purged tmpfs, file-backed stdin, pidfd SIGKILL), run positive, determinism, shuffled-negative (0.00%), and mutant controls, recover falsely pattern-excluded multi-reference targets, and strengthen suites via consensus-verified perturbed inputs.

**Gate 2 [All Modes]. Polyclonal repertoire generation and full-suite verification:** Sample candidate repertoires across ≥ 4–7 generator lineages and ≥ 2 temperatures (recording lineage, temperature, draw index, tokens, and GPU-s). Verify completeness, then execute every candidate across every test case without short-circuiting to record full per-test verdict strings over {p, w, r, t, f} (binders, partial binders, strict non-binders).

**Gate 3 [All Modes]. Multi-level clonotype clustering, counter-selection pools, and reference binders:** Cluster candidates per target using 3-gram shingles at Jaccard {0.50, 0.70, 0.80} across lexical, identifier-normalized, and structural/AST levels; stratify failing pools by failure mode and pass fraction; select top passing clonotype leaders (up to 5/target) as reference binders.

**Gate 4 [4A All Modes; 4B Mode C + Diagnostic Subset in Modes A/B]. Verifier false-pass adjudication and single-token DMS:** (4A) Adjudicate suite-passing declared-break operator mutants against parents on ≥ 20 fresh perturbed inputs to quantify residual false-pass ceilings (Eq. 1). (4B) Run single-pass frozen-encoder logit scans (top-20 compilable replacements/site) across all reference binders in Mode C (or a 500–1,000 parent diagnostic + sparse-hit panel in Modes A/B) to classify essential, mutable interface, and neutral sites.

**Gate 5 [Mode C + Sparse-Hit Expansion / Diagnostic Panel in Modes A/B]. DMS-guided combinatorial library:** Construct Arm A (DMS-guided tolerated interface combinations across $k = 2..24$ and full interface) alongside control Arms B (interface, any replacement), C (random sites), and D (DMS-guided + 1 dead essential edit) on 10% control parents; solve algebraic top-ups $(P + p \cdot x)/(N + x) = 0.30$ for ≥ 30% minority-class balance at each $k$; measure < 0.80 Jaccard basin divergence and fresh-input equivalence.

**Gate 6 [All Modes]. Cluster-disjoint split construction and multi-encoder leakage audit (split v2 and split v3):** Link targets by frozen encoder cosine (layer 14, $\tau = 0.70$ so max cluster ≤ 5%) or 3-gram Jaccard ≥ 0.30; hold out 20% whole clusters, run Gate 7 cross-binding, and transfer any held-out cluster with cross-split passing pairs to training until functional cross-split leakage is 0 (locking split v2; verify with an independent text/sequence encoder). Construct difficulty-stratified frozen evaluation set E from split v2 held-out clusters and assign remaining non-overlapping clusters to training for generative scaling (split v3).

**Gate 7 [All Modes]. Neighbor cross-binding panel and false-negative training mask:** Evaluate reference binders against their 20 nearest neighbor targets and 20 random targets; record cross-binding decay with target cosine and export all ordered cross-passing target pairs as the InfoNCE false-negative mask $M_i$.

**Gate 8 [All Modes]. Frozen encoder depth/pooling lock and 1-body baselines:** Verify layer depth (~0.64 relative depth) and initial-token exclusion (token 0 attention sink) on inner training clusters; precompute target, candidate, variant, and per-test representations; evaluate untrained frozen cosine and 1-body autoregressive LLR/likelihood baselines.

**Gate 9 [All Modes]. Global Pair Head training, partner retrieval diagnostic, and lineage-matched accuracy:** Train the Global Pair Head across ≥ 3 seeds with symmetric macrostate InfoNCE (~4 binders + surviving variants vs. ~16 same-target failing candidates + killed variants in distinct-cluster batches, masking $M_i$). Report held-out 512-way bidirectional R@1, within-target R@1, all-failing pass-vs-fail, and primary lineage-matched pass-vs-fail accuracy, each paired with an unrelated-target slot-swap control.

**Gate 10 [All Modes]. Controlled thermodynamic ablations and 40-decoy target deconvolution:** At matched features, batches, and optimizer steps, benchmark full TLM against unverified objectives (CLIP-like, CLM-like, JEPA-like, EBT-like), data deletions (no failing negatives, no verifier labels, no certified filter, no variant positives), and component deletions (no basin, fixed $\tau$, unidirectional, pointwise BCE, and 1-body candidate-only head) across both local lineage-matched accuracy and global 40-decoy target deconvolution.

**Gate 11 [All Modes]. Target-diversity × binder-depth scaling grid and germline encoder sweep:** Cross nested whole-cluster target rungs with per-target binder caps (1 to 16) at matched steps and matched epochs; fit logarithmic, saturating-exponential, and power-law forms; regress accuracy jointly on ln(volume) and ln(targets); and sweep frozen encoder parameter sizes at matched ~0.64 depth.

**Gate 12 [All Modes]. Virtual screening, orthogonal filter cascades, and high-cost judge pre-filtering:** Evaluate top-k solve rates, mean verifier calls to first binder across pool sizes, Bayes rare-binder projections, 21-pair failing-candidate Spearman correlations, observed vs. independent-product LRs with primary assays (execution agreement, visible examples), and TLM top-k pre-filtering ahead of high-cost reasoning/structural judges.

**Gate 13 [All Modes with Mutational/Multi-Test Data]. Zero-shot mutational survival, Per-Test Head, and cross-reactivity:** Score held-out single-site and multi-site variants zero-shot with Global Pair Head cosine (auditing

metadata baselines for survivorship leaks), train and evaluate the separate Per-Test Head on partial-binder test failures, and benchmark neighbor cross-reactivity prediction.

**Gate 14 [All Modes]. Target-conditioned Cross-Attention Decoder synthesis, novelty, FLOPs scaling, and closed loop:** Train the BPE-tokenized Cross-Attention Decoder on verified binders conditioned on unpooled frozen target token states; measure 5-gram shingle novelty, 100k-sample unrelated-target specificity (must be ~0 hits), scaling across nested target rungs and decoder sizes on E, 6ND FLOPs vs. foundation generators, and verified hits per GPU-second (continuing into iterative closed-loop rounds in Mode B).

## 8 Roles, orthogonal AI audit, and 17 pitfalls caught in the reference build

**Thermodynamic division of labor and blind orthogonal audit.** The coding agent acts as a one-body proposal generator writing code and analyses; the domain expert, the executable sandbox controls, and a second AI model from an independent model family act as orthogonal verifiers. Once a build freezes, the orthogonal AI auditor inspects the committed scripts, split files, and raw outputs in a clean session with zero access to development chats, re-running leakage checks, verifying every table/figure number (PASS / PARTIAL / FAIL), and reporting leakage-adjusted sensitivity $R_filtered = (R_raw - \lambda)/(1 - \lambda)$ wherever $\lambda > 0$.

| Failure mode encountered in practice | Mandatory preventative check |
| --- | --- |
| fstat() stdin readers received empty input on pipes; per-test interpreter startup caused false timeouts | Use file-backed stdin and fork() from a pre-initialized worker; verify agreement against subprocess runner |
| Scratch /tmp overflowed; 28-program batches stalled nodes; 5,898-digit integers hung regexes | Purge dedicated tmpfs per test, dispatch 8–10 candidates/message, and bound integer token digit lengths |
| Pattern-based special-judge filter fired falsely on 13/24 sampled targets; test count hid weak suites | Audit pattern exclusions manually, recover multi-reference deterministic targets, and stratify by mutant survival |
| Multi-edit variants ran 2.4× slower; naive minority-class top-ups missed 30% balance; index joins shifted rows | Benchmark runtime per variant type, solve $(P + p \cdot x)/(N + x) = 0.30$, and join strictly by content/UID hashes |
| 25 held-out split v1 targets were solved by training binders; token 0 carried extreme attention-sink norm | Transfer cross-passing clusters to training (split v2 = 0 crossing pairs) and drop token 0 in mean pooling |
| 1-body candidate-only head won locally (0.666) while blind to target; tie rules & survivorship columns leaked | Pair local metrics with 512-way R@1 (0.000) & 40-decoy deconvolution (0.500), use strict '>', and drop survivor-only columns |
| Mixing split v2 ranker counts (5,808) with split v3 decoder counts (6,222) or population vs. equal weights | Maintain a cross-figure comparison register (Table S7) naming split, denominator, and stratum weights per panel |

## 9 Audited reference values of codeTLM v1 (Mode C calibration anchor)

Every number below is orthogonally audited against the locked codeTLM v1 repository and Supplementary File S1 (Tables S1 to S7).

| Gates | Audited codeTLM v1 benchmark summary |
| --- | --- |
| Corpus & assay (Gates 1–3) | 50,053 raw → 11,065 problems (7,510 ref-certified + 1,351 repertoire-certified); +122,148 strengthened tests (suite error 0.70%–0.93%; shuffled 0.00%); 1,239,280 programs (172,619 binders, 13.9%; 49.7% partial among failing; 30,294 reference binders) |
| DMS & library (Gates 4–5) | 4,969,097 sites, 78,184,337 DMS variants (24.9% binder, 21.7% partial, 53.4% non-binder); 4,171,438 classified sites (59.1% essential, 21.2% interface [median 23], 19.7% neutral); 12,923,568 library variants (Arm A: 99.2% at 2 edits → 36.6% at 24 edits; 3.94M binders <0.80 Jaccard) |
| Splits & leakage (Gates 6–7) | Split v2 ($\tau = 0.70$, 8,602 clusters, 0 cross-split passing pairs): 1,861 held-out (1,150 with binder), 5,808 trainable (BGE ≥0.90: 1.61%); neighbor cross-binding 27.7% rank-1 vs. 0.0033% random; Split v3: E = 460 stratified held-out, 6,222 decoder training problems |
| Retrieval & ablations (Gates 8–10) | Lineage-matched accuracy: codeTLM 0.652/0.653 vs. frozen Qwen-7B 0.568, Qwen-7B (1-body) 0.503, CLIP 0.550, CLM 0.542, JEPA 0.531, EBT 0.514, no failing negs 0.574, no verifier 0.585; 512-way prog→prob R@1 0.854/0.868 (1-body head 0.000); 40-decoy deconvolution 98.9% (94.2% at cos 0.60–0.70) |
| Scaling & screening (Gates 11–12) | Ranker 251 → 5,808 problems: 0.624 → 0.652 (saturates by cap 4; 7B 0.652 > 32B 0.640 > 1.5B 0.620). Virtual screen (pool 112, 0 runs): first-call 0.200 → 0.562, calls 15.47 → 4.82 (0.838 after visible examples + agreement); top-5% LR 4.90 → 23.98 (+examples); top-64 before Sonnet/Opus/Fable (−43% calls): 0.863, 0.867, 0.867 |
| Tolerance & synthesis (Gates 13–14) | Zero-shot survival AUC: single-token 0.896 (vs. 1-body 0.508), multi-token 0.806 (vs. 0.498; 0.860 + metadata); Per-Test Head 0.773 (0.797 + history/structure); neighbor <0.80 cos 0.666 (0.786 + prior). Decoder (27.6M): 95.1% non-copied (34.9% ≤60% match), 355 vs. 0 unrelated hits, eq pass@100 0.13% → 8.43% (92M: 9.28%), 3.61e16 FLOPs, 1.23 vs. 0.139 hits/GPU-s (8.9×); 1,954.8 GPU-h table vs. 99.8 GPU-h TLM workflows |